\documentclass[10pt,twocolumn,letterpaper]{article}

\PassOptionsToPackage{table}{xcolor}
\usepackage{templates/arxiv/arxiv}

\ifdefined\pdfsuppressptexinfo\pdfsuppressptexinfo=-1\fi

\newlength{\pmlw}\newlength{\pmrw}
\newcommand{\pmcol}[4]{%
  \settowidth{\pmlw}{#1}\settowidth{\pmrw}{{\scriptsize$\pm$#2}}%
  \makebox[\pmlw][r]{#3}\,\makebox[\pmrw][l]{{\scriptsize$\pm$#4}}%
}
\newcommand{\pmcolmath}[4]{%
  \settowidth{\pmlw}{$#1$}\settowidth{\pmrw}{${}\pm#2$}%
  \makebox[\pmlw][r]{$#3$}\makebox[\pmrw][l]{${}\pm#4$}%
}
\newcommand{\APU}{MI300A}

\usepackage{iftex}
\usepackage{twemojis}
\usepackage{graphicx}
\usepackage{trimclip}
\usepackage{amsmath}
\usepackage{amssymb}
\usepackage{amsfonts}
\usepackage{mathtools}
\usepackage{booktabs}
\usepackage{multirow}
\usepackage{tabularx}
\usepackage{ragged2e}
\usepackage{placeins}
\usepackage{tikz}
\usepackage{balance}
\usepackage{pgfplots}
\pgfplotsset{compat=1.18}
\usepackage{varwidth}
\usepgfplotslibrary{fillbetween}
\definecolor{cOurs}{HTML}{0072B2}\definecolor{cICN}{HTML}{E69F00}\definecolor{cFDL}{HTML}{009E73}\definecolor{cCCIC}{HTML}{CC79A7}
\definecolor{cinception}{HTML}{6A3D9A}\definecolor{cmae}{HTML}{E66100}\definecolor{cgrey}{HTML}{52514e}\definecolor{cgrid}{HTML}{e4e3df}
\usepackage{styles}
\usepackage{microtype}
\usepackage{float}
\usepackage{bm}
\usepackage{bbm}
\usepackage[hang,flushmargin]{footmisc}

\usetikzlibrary{
  arrows, calc, shapes, positioning, arrows.meta,
  3d, intersections, decorations.markings, bending, fit
}
\usepackage{tikz-utils}

\definecolor{mikadored}{RGB}{190,30,45}
\definecolor{mikadoblue}{RGB}{30,90,180}

\definecolor{linkblue}{rgb}{0.21,0.49,0.74}
\PassOptionsToPackage{hyphens}{url}
\usepackage[pagebackref,breaklinks,colorlinks,allcolors=linkblue]{hyperref}

\ifpdftex
  \usepackage[accsupp]{axessibility}
\fi

\usepackage[skip=3pt]{caption}
\usepackage{dblfloatfix}
\begin{document}

\title{\vspace*{-9mm}\texttwemoji{thread} CloudWeaver: \\
Generative 3D Cloud Reconstruction from a Single Satellite Image}
\renewcommand{\thetitle}{\texttwemoji{thread} CloudWeaver: \\
Generative 3D Cloud Reconstruction from a Single Satellite Image}

\author{%
    Paul Borne Pons\textsuperscript{1} \quad
    Kara D. Lamb\textsuperscript{3} \quad
    Mikolaj Czerkawski\textsuperscript{4} \quad
    Odran Sourdeval\textsuperscript{2} \quad
    Loic Landrieu\textsuperscript{1}\\
    \textsuperscript{1} LIGM, ENPC, IP Paris, Université Gustave Eiffel, CNRS \qquad \textsuperscript{2} LOA, Université de Lille, CNRS\\
    \textsuperscript{3} Department of Earth and Environmental Engineering, Columbia University \qquad
    \textsuperscript{4} Asterisk Labs
}

\twocolumn[{%
\renewcommand\twocolumn[1][]{#1}%
\maketitle
\vspace{-4mm}
\begin{center}
    \centering
    \resizebox{\linewidth}{!}{
      \def\teaserImgSize{2.9}%
\def\teaserCubeSide{2.35}%
\def\teaserCubeHeight{0.72}%
\def\teaserCloudWidth{3.6}%
\def\teaserGapInput{1.00}%
\def\teaserGapStages{0.75}%
\def\teaserGapOutput{0.95}%
\def\teaserLabelGap{0.18}%
\def\teaserPanelPad{0.20}%
\definecolor{SATCOLOR}{RGB}{0,150,136}%
\definecolor{ROWONE}{RGB}{66,133,244}%
\definecolor{ROWTWO}{RGB}{99,195,69}%
\definecolor{ROWTHREE}{RGB}{220,68,55}%
\def\teaserCurtainOpacity{0.75}%
\def\teaserCurtainBottom{0}%
\def\teaserIntersectionLineWidth{0.8pt}%

\newcommand{\teaserCurtainSegment}[5]{%
    \begin{scope}
        \clip (#1*\teaserCubeSide,\teaserCurtainBottom,#2*\teaserCubeSide)
            -- (#1*\teaserCubeSide,\teaserCubeHeight,#2*\teaserCubeSide)
            -- (#3*\teaserCubeSide,\teaserCubeHeight,#4*\teaserCubeSide)
            -- (#3*\teaserCubeSide,\teaserCurtainBottom,#4*\teaserCubeSide) -- cycle;
        #5
    \end{scope}%
}
\newcommand{\teaserCurtainOutline}[5]{%
    \draw[#5, very thick]
        (#1*\teaserCubeSide,\teaserCubeHeight,#2*\teaserCubeSide)
        -- (#3*\teaserCubeSide,\teaserCubeHeight,#4*\teaserCubeSide)
        -- (#3*\teaserCubeSide,\teaserCurtainBottom,#4*\teaserCubeSide)
        -- (#1*\teaserCubeSide,\teaserCurtainBottom,#2*\teaserCubeSide) -- cycle;
}
\newcommand{\teaserIntersectionLine}[2]{%
    \draw[black, line width=\teaserIntersectionLineWidth]
        (#1*\teaserCubeSide,\teaserCurtainBottom,#2*\teaserCubeSide)
        -- (#1*\teaserCubeSide,\teaserCubeHeight,#2*\teaserCubeSide);
}

\pgfdeclareimage[width=1cm,height=1cm]{teasercurtainimgone}{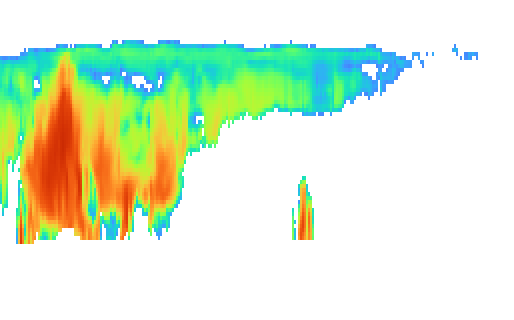}%
\newcommand{\teaserCurtainOneImage}{%
    \begin{scope}[
        canvas is plane={O(0.3215*\teaserCubeSide,0,0.0018*\teaserCubeSide)x(0.0629*\teaserCubeSide,0,0.9976*\teaserCubeSide)y(0.3215*\teaserCubeSide,\teaserCubeHeight,0.0018*\teaserCubeSide)},
        transform shape]
        \clip (0,0) rectangle (1,1);
        \node[inner sep=0pt, anchor=south west, opacity=\teaserCurtainOpacity] at (0,0)
            {\pgfuseimage{teasercurtainimgone}};
    \end{scope}%
}
\pgfdeclareimage[width=1cm,height=1cm]{teasercurtainimgtwo}{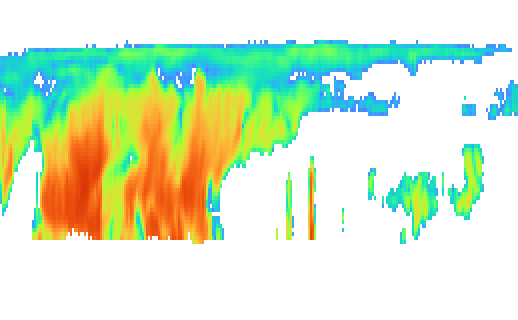}%
\newcommand{\teaserCurtainTwoImage}{%
    \begin{scope}[
        canvas is plane={O(0.0021*\teaserCubeSide,0,0.0641*\teaserCubeSide)x(0.9978*\teaserCubeSide,0,0.3933*\teaserCubeSide)y(0.0021*\teaserCubeSide,\teaserCubeHeight,0.0641*\teaserCubeSide)},
        transform shape]
        \clip (0,0) rectangle (1,1);
        \node[inner sep=0pt, anchor=south west, opacity=\teaserCurtainOpacity] at (0,0)
            {\pgfuseimage{teasercurtainimgtwo}};
    \end{scope}%
}
\pgfdeclareimage[width=1cm,height=1cm]{teasercurtainimgthree}{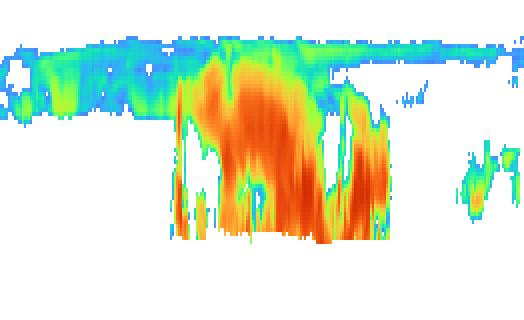}%
\newcommand{\teaserCurtainThreeImage}{%
    \begin{scope}[
        canvas is plane={O(0.0023*\teaserCubeSide,0,0.6864*\teaserCubeSide)x(0.9974*\teaserCubeSide,0,0.3050*\teaserCubeSide)y(0.0023*\teaserCubeSide,\teaserCubeHeight,0.6864*\teaserCubeSide)},
        transform shape]
        \clip (0,0) rectangle (1,1);
        \node[inner sep=0pt, anchor=south west, opacity=\teaserCurtainOpacity] at (0,0)
            {\pgfuseimage{teasercurtainimgthree}};
    \end{scope}%
}
\pgfdeclareimage[width=1cm,height=1cm]{teaserfloorimg}{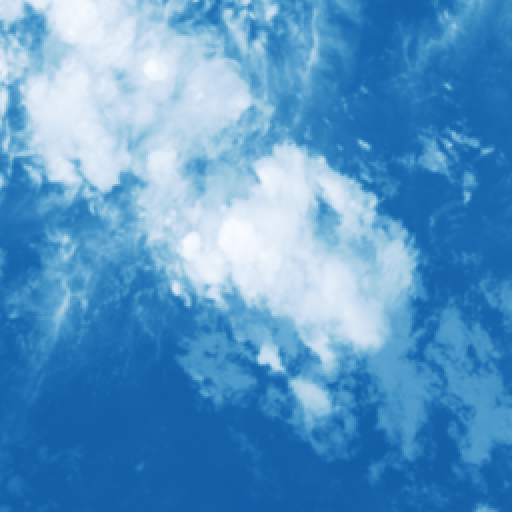}%
\newcommand{\teaserFloor}{%
    \begin{scope}[canvas is plane={O(0,0,\teaserCubeSide)x(\teaserCubeSide,0,\teaserCubeSide)y(0,0,0)}, transform shape]
        \node[inner sep=0pt, anchor=south west] at (0,0) {\pgfuseimage{teaserfloorimg}};
    \end{scope}%
}
\newcommand{\teaserStageOne}{%
    \teaserCurtainSegment{0.3215}{0.0018}{0.0629}{0.9976}{\teaserCurtainOneImage}
    \teaserCurtainOutline{0.3215}{0.0018}{0.0629}{0.9976}{ROWONE}
}
\newcommand{\teaserStageTwo}{%
    \teaserCurtainSegment{0.3215}{0.0018}{0.2814}{0.1564}{\teaserCurtainOneImage}
    \teaserCurtainSegment{0.0021}{0.0641}{0.2814}{0.1564}{\teaserCurtainTwoImage}
    \teaserCurtainSegment{0.2814}{0.1564}{0.9978}{0.3933}{\teaserCurtainTwoImage}
    \teaserCurtainSegment{0.2814}{0.1564}{0.0629}{0.9976}{\teaserCurtainOneImage}
    \teaserCurtainOutline{0.3215}{0.0018}{0.0629}{0.9976}{ROWONE}
    \teaserCurtainOutline{0.0021}{0.0641}{0.9978}{0.3933}{ROWTWO}
    \teaserIntersectionLine{0.2814}{0.1564}
}
\newcommand{\teaserStageThree}{%
    \teaserCurtainSegment{0.3215}{0.0018}{0.2814}{0.1564}{\teaserCurtainOneImage}
    \teaserCurtainSegment{0.0021}{0.0641}{0.2814}{0.1564}{\teaserCurtainTwoImage}
    \teaserCurtainSegment{0.2814}{0.1564}{0.8739}{0.3524}{\teaserCurtainTwoImage}
    \teaserCurtainSegment{0.8739}{0.3524}{0.9974}{0.3050}{\teaserCurtainThreeImage}
    \teaserCurtainSegment{0.8739}{0.3524}{0.9978}{0.3933}{\teaserCurtainTwoImage}
    \teaserCurtainSegment{0.2814}{0.1564}{0.1593}{0.6262}{\teaserCurtainOneImage}
    \teaserCurtainSegment{0.1593}{0.6262}{0.8739}{0.3524}{\teaserCurtainThreeImage}
    \teaserCurtainSegment{0.0023}{0.6864}{0.1593}{0.6262}{\teaserCurtainThreeImage}
    \teaserCurtainSegment{0.1593}{0.6262}{0.0629}{0.9976}{\teaserCurtainOneImage}
    \teaserCurtainOutline{0.3215}{0.0018}{0.0629}{0.9976}{ROWONE}
    \teaserCurtainOutline{0.0021}{0.0641}{0.9978}{0.3933}{ROWTWO}
    \teaserCurtainOutline{0.0023}{0.6864}{0.9974}{0.3050}{ROWTHREE}
    \teaserIntersectionLine{0.2814}{0.1564}
    \teaserIntersectionLine{0.1593}{0.6262}
    \teaserIntersectionLine{0.8739}{0.3524}
}
\newcommand{\teaserVolumeRender}{%
    \node[inner sep=0pt, anchor=south west] at (-0.9048,-0.9048)
        {\includegraphics[width=3.2548cm,height=1.6248cm]{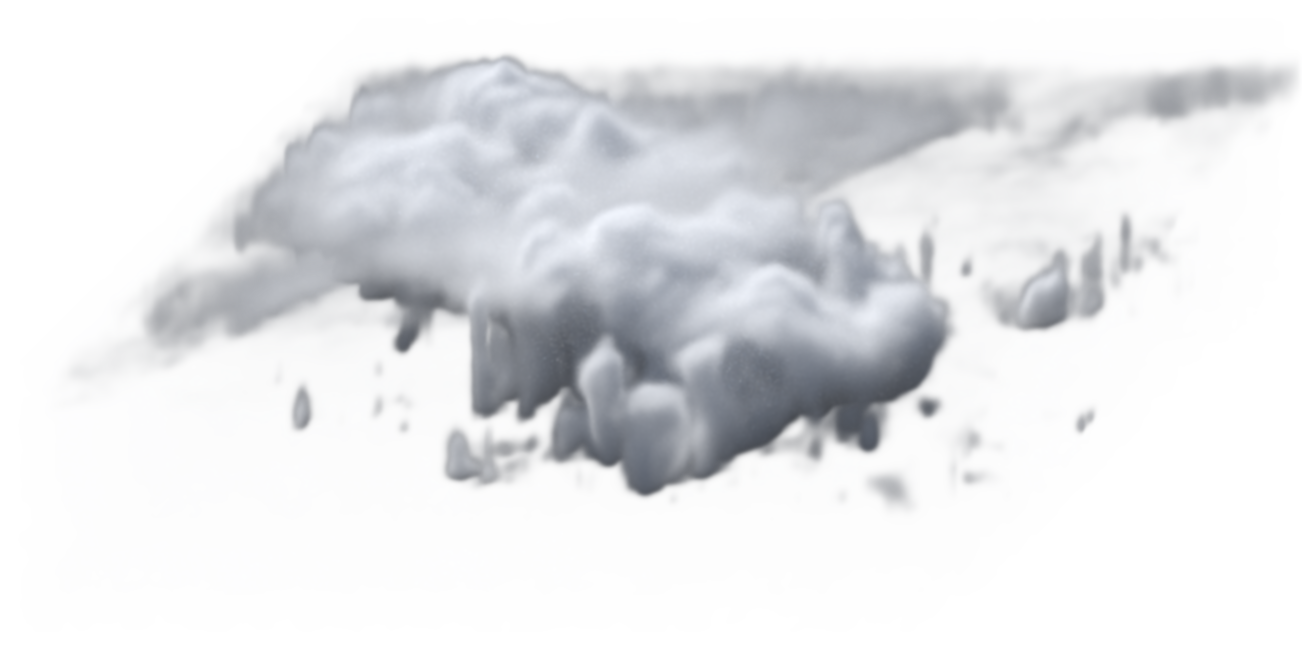}};
}
\def\teaserPanelFloor{\teaserFloor}%
\newcommand{\teaserCubeBack}{%
    \draw (0,0,0) -- (\teaserCubeSide,0,0) -- (\teaserCubeSide,\teaserCubeHeight,0)
        -- (0,\teaserCubeHeight,0) -- cycle;
}
\newcommand{\teaserCubeFront}{%
    \draw (0,0,\teaserCubeSide) -- (\teaserCubeSide,0,\teaserCubeSide)
        -- (\teaserCubeSide,\teaserCubeHeight,\teaserCubeSide)
        -- (0,\teaserCubeHeight,\teaserCubeSide) -- cycle
        (0,0,0) -- (0,0,\teaserCubeSide)
        (\teaserCubeSide,0,0) -- (\teaserCubeSide,0,\teaserCubeSide)
        (\teaserCubeSide,\teaserCubeHeight,0) -- (\teaserCubeSide,\teaserCubeHeight,\teaserCubeSide)
        (0,\teaserCubeHeight,0) -- (0,\teaserCubeHeight,\teaserCubeSide);
}

\newcommand{\teaservolume}[1]{%
    \begin{tikzpicture}
        \teaserPanelFloor
        \teaserCubeBack
        
        #1

        \teaserCubeFront

        \pgfresetboundingbox
        \path
            (0,0,0)
            (\teaserCubeSide,\teaserCubeHeight,0)
            (0,0,\teaserCubeSide)
            (\teaserCubeSide,\teaserCubeHeight,\teaserCubeSide);
            
    \end{tikzpicture}%
    
}

\begin{tikzpicture}[
    >= {Stealth[scale=0.8]},
    very thick,
    node distance = 0cm,
    lbl/.style = {font=\small, inner sep=2pt},
    title/.style = {font=\bfseries\large, inner sep=2pt},
    stage/.style = {font=\bfseries, inner sep=2pt},
    edges/.style = {very thick, -{Stealth[scale=0.8]}},
]

\node[inner sep=0pt, outer sep=0pt] (inputimg)
    at (0,0)
    {\includegraphics[width=\teaserImgSize cm,height=\teaserImgSize cm]{images/teaser/topview.png}};
\draw[very thick, SATCOLOR] (inputimg.south west) rectangle (inputimg.north east);

\node[title, anchor=south] (inputtitle)
    at ($(inputimg.north)+(0,\teaserLabelGap)$)
    {Top-view image};

\node[lbl, anchor=north] at ($(inputimg.south)+(0,0.02)$) {$\cI$};

\node[inner sep=0pt, outer sep=0pt, anchor=west]
    (volone)
    at ($(inputimg.east)+(\teaserGapInput,0)$)
    {\teaservolume{\teaserStageOne}};

\node[inner sep=0pt, outer sep=0pt, anchor=west]
    (voltwo)
    at ($(volone.east)+(\teaserGapStages,0)$)
    {\teaservolume{\teaserStageTwo}};

\node[inner sep=0pt, outer sep=0pt, anchor=west]
    (volthree)
    at ($(voltwo.east)+(\teaserGapStages,0)$)
    {\teaservolume{\teaserStageThree}};

\node[title, anchor=base] (midtitle)
    at (voltwo.center |- inputtitle.base)
    {Sequential generation of vertical curtains};

\node[inner sep=0pt, outer sep=0pt, anchor=west]
    (cloud)
    at ($(volthree.east)+(\teaserGapOutput,0)$)
    {\def\teaserPanelFloor{\teaserFloor}\teaservolume{\teaserVolumeRender}};

\node[title, anchor=base] (cloudtitle)
    at (cloud.center |- inputtitle.base)
    {Generated 3D cloud field};

\node[lbl, anchor=north] at ($(cloud.south)+(0,0.02)$) {$\cV = \text{Nearest neighbour}(\cC_{1:N})$};

\draw[edges] (inputimg.east) -- (volone.west);
\draw[edges] (volone.east) -- (voltwo.west);
\draw[edges] (voltwo.east) -- (volthree.west);
\draw[edges] (volthree.east) -- (cloud.west);

\node[lbl, anchor=north] at ($(volone.south)+(0,-0.06)$) {$\textcolor{ROWONE}{\cC_1} \sim p_\theta(\cdot \mid \cI)$};
\node[lbl, anchor=north] at ($(voltwo.south)+(0,-0.06)$) {$\textcolor{ROWTWO}{\cC_2} \sim p_\theta(\cdot \mid \cI, \textcolor{ROWONE}{\cC_1})$};
\node[lbl, anchor=north] at ($(volthree.south)+(0,-0.06)$) {$\textcolor{ROWTHREE}{\cC_3} \sim p_\theta(\cdot \mid \cI, \textcolor{ROWONE}{\cC_{1}},\textcolor{ROWTWO}{\cC_{2}})$};

\end{tikzpicture}
    }
    \vspace{-3mm}
    
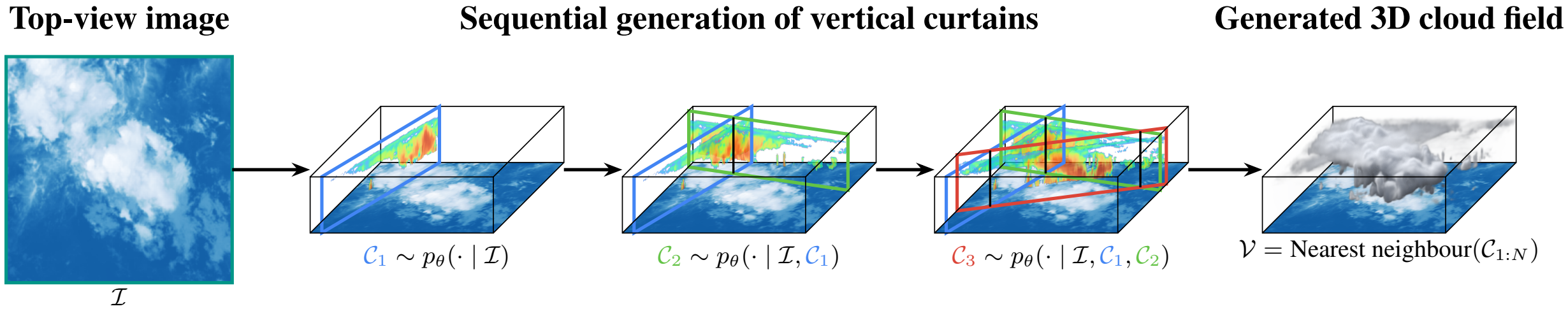
\captionof{figure}{
      \textbf{From a top-view image to a dense 3D cloud field.}
      Starting from a single top-view satellite image $\cI$, we
      sequentially generate consistent vertical curtains
      $\cC_{1:N}$ to progressively populate the volume.
      The remaining gaps are then completed by interpolation to predict the final dense 3D cloud field $\cV$.
    }
    \label{fig:teaser}
\end{center}
}]

\begin{abstract}
Understanding clouds and their radiative effects requires knowing their three-dimensional structure, which remains largely unobserved.
Passive satellite imagers provide abundant top-view images, while radar and LiDAR sensors reveal cloud properties only along a 1-pixel wide 2D vertical curtain.
Reconstructing dense 3D cloud fields from a single top-view image is under-constrained, leading deterministic models to produce overly smooth, unrealistic predictions.
We introduce CloudWeaver, a generative approach that produces diverse, plausible 3D cloud fields from a single satellite image.
To overcome the lack of dense 3D ground truth, we train a conditional flow-matching model to generate vertical cloud curtains at arbitrary positions and orientations, supervised by observed radar and LiDAR curtains.
At inference, we assemble a full volume by sampling intersecting curtains, enforcing consistency at their intersections, and interpolating the remaining gaps.
Experiments on two datasets demonstrate substantial improvements in distributional realism while maintaining competitive pointwise accuracy and strong probabilistic performance.
\href{https://github.com/PaulBorneP/CloudWeaver}{Code} and \href{https://huggingface.co/NewtNewt/CloudWeaver}{model weights} are available.
\end{abstract}

\section{Introduction}

Clouds remain one of the largest sources of uncertainty in climate projections~\cite{bonyCloudsCirculationClimate2015c,IPCCclouds}.
They simultaneously reflect incoming sunlight and trap outgoing thermal radiation, exerting competing effects on the Earth's energy budget~\cite{CERES}.
Modeling these effects is challenging because cloud processes are nonlinear, stochastic, and span scales from microscopic particles to weather systems extending over thousands of kilometres.
Moreover, cloud radiative effects depend critically on their 3D structure: the vertical distribution of particles determines where radiation is absorbed, emitted, and scattered, while local geometry gives rise to shadowing, side illumination, and horizontal photon transport~\cite{powell_cloud_2026,Davis_2010}.

\medskip

Satellite observations play a central role in understanding these processes, providing frequent measurements over much of the globe.
However, passive satellite imagers primarily provide 2D top-view images. Their spectral bands probe different cloud depths, offering indirect information about internal structure that is difficult to disentangle.
Active radar and LiDAR instruments, in contrast, provide vertically resolved observations, but only along narrow satellite tracks, yielding sparse 2D ``curtains'' through the atmosphere.
We therefore have dense horizontal observations and sparse vertical profiles, yet no corresponding dense 3D ground truth.
This observational gap limits our ability to evaluate simulated cloud structures and hinders the joint exploitation of complementary satellite measurements, as different wavelengths probe different cloud depths.
Reconstructing plausible 3D cloud fields from these observations could help bridge this gap, facilitating the integration of complementary measurements and the study of 3D radiative effects. 3D structure is all the more critical as 2D imagers move to sub-km resolution, where 3D effects such as shadowing and horizontal photon transport  should not be ignored \citep{Davis1997,Fauchez2018}.

\medskip

In this paper, we consider the problem of inferring dense 3D cloud fields from a top-view satellite image.
Our goal is to reconstruct physical cloud properties, such as ice water content (IWC, in $\mathrm{mg/m^3}$) and ice-crystal number concentration ($N_{\mathrm{ice}}$, in {\scriptsize\#} particles $\mathrm{/m^3}$), on a 3D voxel grid.
This problem is fundamentally ill-posed: many different 3D cloud fields are compatible with the same observation.
Deterministic regression models tend to implicitly average over these possibilities, producing overly smooth structures, blurring physically important cloud boundaries~\cite{kumar_entrainment_2013,jaeminyeomentrainment}, and predicting intermediate ice water content values that can be physically implausible at the corresponding temperatures~\cite[Sec.~6.a]{jeggleIceCloudNet3DReconstruction2025}.
We instead formulate the task as conditional generation, seeking to sample multiple realistic cloud structures rather than averaging them into a single estimate, while remaining consistent with the observed top-view image.

\medskip

Training such a generative model presents a further challenge: standard diffusion and flow-matching methods require complete target samples to construct their intermediate states, whereas our supervision consists only of sparse vertical curtains.
We address this difficulty with a three-stage approach.
First, we train a conditional flow-matching model to generate vertical cloud curtains at arbitrary positions and orientations, using observed curtains as supervision.
Second, we progressively assemble a 3D volume by sampling intersecting curtains, enforcing consistency with previously generated values at their intersections.
Finally, we fill the remaining gaps through nearest-neighbor interpolation.

We evaluate CloudWeaver on two existing 3D cloud datasets, IceCloudNet (ICN)~\cite{jeggleIceCloudNet3DReconstruction2025} and Frontier Development Lab (FDL)~\cite{ermis2025global}.
We establish a common evaluation protocol, comparing against three competing methods across both datasets for the first time in terms of accuracy, realism, and calibration.
CloudWeaver substantially improves distributional realism while achieving competitive pointwise and state-of-the-art probabilistic accuracy, alongside improved cloud geometry and large-scale spatial consistency.
\paragraph{Contributions.}
\begin{enumerate}
    \itemsep0.2em

    \item We introduce CloudWeaver, to our knowledge, the first generative model capable of sampling different realistic 3D cloud fields conditioned on a single satellite image, trained using only sparse vertical supervision.

    \item We establish a shared evaluation protocol across two datasets and three competing methods, assessing prediction accuracy, generative realism, and calibration. CloudWeaver demonstrates substantial improvements in distributional realism and probabilistic accuracy while maintaining competitive pointwise accuracy.
\end{enumerate}

\section{Related Work}
\label{sec:related}

In this section we present recent ML-based and classical approaches for 3D cloud reconstruction. See the Appendix for more background on this task.

\paragraph{3D cloud reconstruction.}
Passive and active satellite observations can be combined to infer cloud vertical structure beyond the narrow tracks observed by radar and LiDAR.
Early approaches transfer observed profiles to neighboring pixels with similar radiometric signatures~\cite{barker3DCloudconstructionAlgorithm2011,amt-16-quAcrosstrackExtensionRetrieved2023a-2023}, while recent methods learn this mapping directly from co-located top-view imagery and radar and LiDAR curtains~\cite{bruningArtificialIntelligenceAIderived2024,ccic,ermis2025global,girtsou3DCloudReconstruction2025a,jeggleIceCloudNet3DReconstruction2025,yangCNNBasedRetrieval3D2026,qinResearchThreeDimensionalCloud2024,wangPhysicsInformedNeuralNetworks2023,linCLANNCloudAmount2025,yangSGMAGNetBaselineModel2025}.
A complementary line of work reconstructs cloud volumes from multiple simultaneous views~\cite{levis_airborne_2015,levis_multiple-scattering_2017}, either through physics-based inversion of 3D radiative transfer~\cite{loeub_monotonicity_2020,ronen_4d_2021,loveridge_retrieving_2023,levis2020} or learned reconstruction models such as 3DeepCT~\cite{sde-chen_3d_2021,forster_hybridct_2026,ronen_variable_2025,betzer_nemf_2025,ronen_3d_2025}.
These multi-view approaches typically rely on airborne or spaceborne observations, although ground-based camera networks have also been explored~\cite{lin_cloud4d_2025}.
However, simultaneous observations of the same clouds from multiple viewpoints are difficult to acquire.
In contrast, our approach requires only a single top-view image at inference, using sparse radar and LiDAR curtains during training.
This makes it compatible with the image stream of geostationary satellites, opening the possibility of time-resolved 3D cloud reconstruction without requiring multi-view observations.

\paragraph{Probabilistic and generative cloud modeling.}
The ambiguity of inferring vertical cloud structure from passive observations has motivated uncertainty-aware approaches based on quantile regression~\cite{ccic} and parametric predictive distributions~\cite{dejongCERBERUSThreeHeadedDecoder2026}.
Other works use adversarial objectives to produce sharper reconstructions, but remain deterministic or limited to 2D generation~\cite{leinonenReconstructionCloudVertical2019,jeggleIceCloudNet3DReconstruction2025}.
More recently, conditional diffusion has been used to generate plausible vertical cloud curtains~\cite{guoNovelConditionalDiffusionBased2026}, while CloudFlow uses flow matching to generate high-resolution 2D cloud scenes from coarse atmospheric states~\cite{reicheltCloudFlowFlowMatching2026}.
To our knowledge, no prior method can generate diverse, dense 3D cloud fields conditioned on a single top-view image using only sparse vertical supervision.

\section{Method}
\label{sec:method}

Our goal is to generate realistic 3D cloud fields from a top-view satellite image.
Given an image $\cI \in \bR^{H\times W\times C}$, we seek to generate a dense volume $\cV \in \bR_+^{H\times W\times Z\times K}$ containing $K$ physical cloud variables, such as ice water content or ice-crystal number concentration, over $Z$ vertical levels.
The central difficulty is that, while the desired output is a dense 3D volume, training data provide only sparse vertical curtains acquired by active sensors along satellite tracks.
We therefore first learn to generate vertical curtains along arbitrary lines of the top-view image from these sparse observations (Sec.~\ref{sec:training}).
At inference, we extend this generator to 3D by progressively sampling mutually consistent curtains throughout the volume, before filling the remaining gaps through nearest-neighbor interpolation (Sec.~\ref{sec:inference}).

\begin{figure}[t]
    \centering
    \resizebox{\linewidth}{!}{
        \input{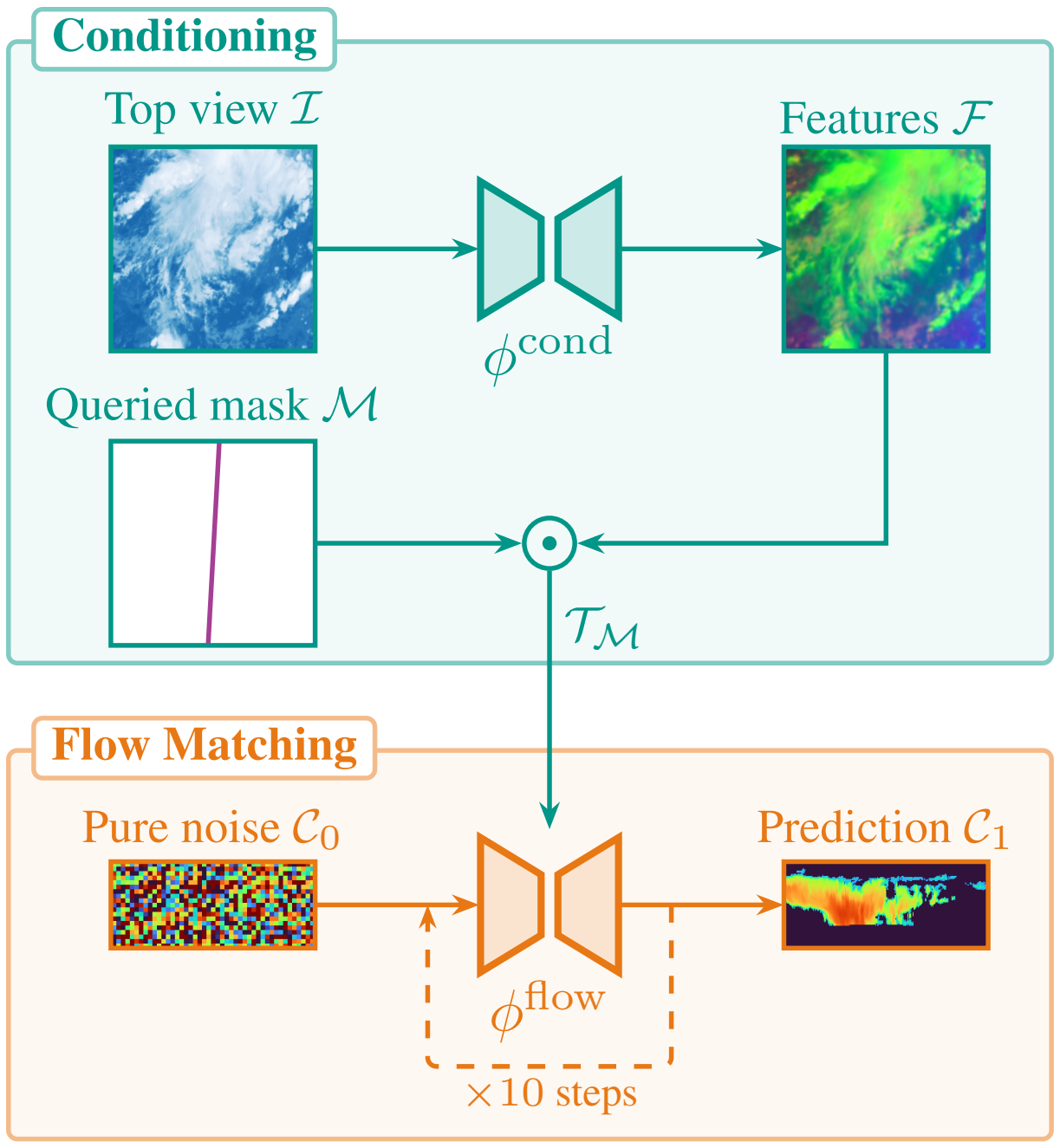}
    }
    \caption{\textbf{Conditional curtain generation.}
    A conditioning network $\phi^{\mathrm{cond}}$ encodes the top-view $\cI$ into a dense map $\cF$, from which the features $\cT_{\cM}$ are extracted along a specified satellite track $\cM$.
    Conditioned on {these features}, a flow-matching model $\phi^{\mathrm{flow}}$ transforms noise into a vertical curtain {in $10$ Euler steps}.}
    \label{fig:curtain}
\end{figure}

\subsection{Learning Conditional Curtain Distributions}
\label{sec:training}

\paragraph{Setting.}
For each training scene, we observe a top-view image $\cI \in \bR^{H\times W\times C}$ from a passive sensor and a vertical curtain $\cC \in \bR_+^{L\times Z\times K}$ acquired by an active sensor along its nadir track.
We represent this track by an ordered sequence of $L$ image pixel coordinates, $\cM=(m_1,\ldots,m_L)$, corresponding to the columns of $\cC$.
Our objective is to learn the conditional distribution
\begin{align}
    p\left(\cC \mid \cI,\cM\right)~.
\end{align}
During training, the mask $\cM$ corresponds to an observed satellite track, for which the curtain $\cC$ is available.
At inference, $\cM$ can specify any line mask through the image, allowing us to sample curtains throughout the volume.

\paragraph{Conditioning on the top-view image.}
We encode the complete top-view image into a dense feature map of depth $D$,
\begin{align}
    \cF
    =
    \phi^{\mathrm{cond}}\left(\cI\right)
    \in
    \bR^{H\times W\times D}~.
\end{align}
We then extract the features along the specified track $\cM$:
\begin{align}
    \cT_{\cM}
    =
    \left[
        \cF_{m_1},
        \ldots,
        \cF_{m_L}
    \right]
    \in
    \bR^{L\times D}~.
\end{align}
These vectors provide conditioning information for curtain generation.
Importantly, $\cF$ is computed only once per scene and reused across all tracks sampled during 3D generation.

\begin{table*}[t]
\caption{\textbf{Quantitative comparison of 3D cloud reconstruction methods.}
We report pointwise accuracy (RMSE), probabilistic accuracy (CRPS), and distributional realism (KID) across two datasets and cloud properties.
(O) denotes the oracle setting, excluded from the ranking.
\textbf{Bold} and \underline{underlined} values indicate first and second ranks, respectively; methods without statistically significant differences ($p=0.01$) share the same rank (see~\cref{par:uncertainty}). A reported uncertainty of $\pm0.0$ indicates a standard error below $0.05$.}
    \label{tab:results_main_full}
    \centering
    {\begingroup
\setlength{\tabcolsep}{2pt}
\newcommand{\pmTwo}[2]{\pmcol{\textbf{00.0}}{0.0}{#1}{#2}}
\newcommand{\pmOne}[2]{\pmcol{\textbf{0.0}}{0.0}{#1}{#2}}
\begin{tabular*}{\linewidth}{@{\extracolsep{\fill}} l *{9}{c}}
\toprule[1pt]
& \multicolumn{6}{c}{\textbf{Ice water content} ($\mathrm{mg/m^3}$)}
& \multicolumn{3}{c}{\shortstack{\textbf{Ice particles} $(10^3\times\text{\small\#}/\mathrm{m^3})$}} \\
\cmidrule(lr){2-7}\cmidrule(lr){8-10}
& \multicolumn{3}{c}{\textit{FDL dataset}} & \multicolumn{3}{c}{\textit{ICN dataset}} & \multicolumn{3}{c}{\textit{ICN dataset}} \\
\cmidrule(lr){2-4}\cmidrule(lr){5-7}\cmidrule(lr){8-10}
& RMSE$\downarrow$ & CRPS$\downarrow$ & KID\,$\times10^3\!\downarrow$ & RMSE$\downarrow$ & CRPS$\downarrow$ & KID\,$\times10^3\!\downarrow$ & RMSE$\downarrow$ & CRPS$\downarrow$ & KID\,$\times10^3\!\downarrow$ \\\midrule
\addlinespace[0.5em]
FDL & \pmTwo{49.5}{0.6} & \pmOne{3.4}{0.1} & \pmTwo{46.5}{0.6} & \pmTwo{55.5}{0.9} & \pmOne{4.8}{0.1} & \pmTwo{20.6}{0.4} & \pmTwo{\underline{57.5}}{1.4} & \pmOne{5.8}{0.1} & \pmTwo{26.0}{0.5} \\
ICN & \pmTwo{47.9}{0.6} & \pmOne{3.4}{0.1} & \pmTwo{29.4}{0.5} & \pmTwo{\underline{53.9}}{0.9} & \pmOne{4.7}{0.1} & \pmTwo{17.1}{0.3} & \pmTwo{76.4}{3.4} & \pmOne{6.0}{0.1} & \pmTwo{22.2}{0.4} \\
CCIC & \pmTwo{\textbf{45.6}}{0.6} & \pmOne{\underline{2.5}}{0.1} & \pmTwo{\underline{26.1}}{0.4} & \pmTwo{\underline{53.4}}{0.9} & \pmOne{\underline{3.7}}{0.1} & \pmTwo{\underline{9.7}}{0.2} & \pmTwo{97.2}{1.3} & \pmOne{\underline{4.8}}{0.1} & \pmTwo{\underline{15.7}}{0.3} \\\midrule
\color{black!50}(O) CloudWeaver & \color{black!50}\pmTwo{45.3}{0.6} & \color{black!50}\pmOne{2.4}{0.1} & \color{black!50}\pmTwo{0.9}{0.0} & \color{black!50}\pmTwo{51.1}{0.9} & \color{black!50}\pmOne{3.3}{0.1} & \color{black!50}\pmTwo{0.7}{0.0} & \color{black!50}\pmTwo{55.4}{1.4} & \color{black!50}\pmOne{4.3}{0.1} & \color{black!50}\pmTwo{0.7}{0.0} \\
\textbf{CloudWeaver} & \pmTwo{\underline{46.7}}{0.6} & \pmOne{\textbf{2.5}}{0.1} & \pmTwo{\textbf{3.1}}{0.1} & \pmTwo{\textbf{50.0}}{0.8} & \pmOne{\textbf{3.2}}{0.1} & \pmTwo{\textbf{2.1}}{0.1} & \pmTwo{\textbf{55.2}}{1.3} & \pmOne{\textbf{4.1}}{0.1} & \pmTwo{\textbf{1.9}}{0.1} \\
\bottomrule[1pt]
\end{tabular*}
\endgroup}
\end{table*}

\paragraph{Conditional flow matching.}
We model $p(\cC\mid\cI,\cM)$ using conditional flow matching.
Given a training curtain $\cC$ and Gaussian noise $\bm{\epsilon}$ of the same dimensions, we define the linear interpolation
\begin{equation}
    \cC_t = (1-t)\,\bm{\epsilon} + t\,\cC,
    \qquad
    \bm{\epsilon} \sim \mathcal{N}(\bm{0},\sigma^2\bm{I})~,
\end{equation}
where $t\in[0,1]$ interpolates between pure noise ($t=0$) and the observed curtain ($t=1$).

We adopt the $\bm{x}$-prediction, $\bm{v}$-loss parameterization of JiT~\cite{li2026basicsletdenoisinggenerative}.
A denoising network $\phi^{\mathrm{flow}}$ predicts the clean curtain from the noisy iterate $\cC_t$, time $t$, and conditioning information $\cT_{\cM}$.
The corresponding velocity field is obtained as
\begin{align}
    v(\cC_t;t,\cT_{\cM})
    =
    \frac{
        \phi^{\mathrm{flow}}(\cC_t;t,\cT_{\cM})-\cC_t
    }{1-t}~.
\end{align}
The model is trained to match the velocity of the linear interpolation:
\begin{align}
    \mathcal{L}_{\mathrm{FM}}
    =
    \mathbb{E}_{\cC,t,\cT_{\cM},\bm{\epsilon}}
    \left[
        \left\|
            v\left(\cC_t;t,\cT_{\cM}\right)
            -
            \left(\cC-\bm{\epsilon}\right)
        \right\|_2^2
    \right].
\end{align}
In practice, $\phi^{\mathrm{flow}}$ is a U-Net operating directly on the $L\times Z$ curtain, with cross-attention to the conditioning pixels $\cT_{\cM}$.
We use $\sigma=0.7$ and sample training times from a logit-normal distribution~\cite[Sec.~3.1]{esser2024scalingrectifiedflowtransformers}, with $t=\mathrm{sigmoid}(n)$ and $n\sim\mathcal{N}(-0.8,1)$.

At inference, we initialize $\cC_0\sim\mathcal{N}(\bm{0},\sigma^2\bm{I})$ and integrate the learned velocity field from $t=0$ to $t=1$ using $10$ Euler steps.
Different initial noise realizations produce different samples from the learned conditional distribution.

\paragraph{Positional encoding.}
We use two complementary positional encodings to preserve the spatial correspondence between the top-view image and the generated curtain.

We apply RoPE~\cite{rope} along the track to the conditioning pixels $\cT_{\cM}$ and the curtain features, so that cross-attention can align the two representations.
Pixel $m_l$ takes position $l$, and at every U-Net resolution a curtain feature takes the position of the centre of the columns it covers, $ws+\tfrac{s-1}{2}$ for column $w$ at a level downsampled by $s$, so that all levels share the same coordinate system.
The rotation is applied to a fixed number of channels per attention head ($32$), so that the same positional information is carried across scales.

We also add absolute positional encodings along the vertical axis to encode the altitude of each of the $Z$ levels.

\subsection{Lifting Curtain Samples to a 3D Volume}
\label{sec:inference}

We reconstruct a dense 3D cloud volume by sequentially sampling curtains with the generator of Sec.~\ref{sec:training}.
To prevent conflicting predictions at their intersections, each new curtain is conditioned on previously generated values.
Once sufficient coverage is achieved, we fill the remaining gaps through nearest-neighbor interpolation.

\paragraph{Sequential volume assembly.}
Given a top-view image $\cI$, we sample $N$ tracks $\cM_1,\ldots,\cM_N$ and generate their corresponding curtains sequentially.
{To select the next curtain, we compute the Euclidean distance from each image pixel to the nearest previously generated pixel. We select a pixel maximizing this distance (breaking ties randomly) and sample a random orientation.}
When generating the $n$-th curtain of length $L_n$, previous curtains may have already assigned values to some of its voxels.
We denote by $\cR_n \in \{0,1\}^{L_n\times Z\times K}$ the mask identifying these constrained voxels, and by $\cV_n \in \bR_+^{L_n\times Z\times K}$ their prescribed values from previously generated curtains.

Following a mask-constrained generative sampling strategy~\cite[Sec.~4.3]{pmlr-v162-glide}, we enforce these values throughout flow integration.
At each integration step, we overwrite the constrained entries with their prescribed values:
\begin{align}
    \cC_t
    \leftarrow
    (1-\cR_n)\odot\cC_t
    +
    \cR_n\odot\cV_n~,
    \label{eq:overwrite}
\end{align}
where $\odot$ denotes element-wise multiplication.
This ensures that each sampled curtain agrees exactly with previously generated curtains at their intersections, while the unconstrained voxels are generated conditionally on the top-view image and the available context.

To support conditioning on previously generated values, we also train the curtain generator to perform inpainting.
With probability $50\%$, we fix a random subset of columns to their ground-truth values and train the model to generate the remaining columns.
At inference, these fixed columns correspond to intersections with previously sampled curtains.
Further details are provided in the Appendix.

\paragraph{Volume completion.}
The sampled curtains incompletely  cover the 3D cloud field, with exact consistency at their intersections.
We complete the volume using nearest-neighbor interpolation, assigning each remaining voxel the value of its closest sampled curtain voxel.
This simple procedure preserves the generated values without introducing additional smoothing.

\section{Experiments}
\label{sec:experiments}

We first describe the evaluation setting, including datasets, metrics, and baselines (\cref{sec:setting}), before presenting our results (\cref{sec:results}) and ablation studies (\cref{sec:ablation}).

\subsection{Evaluation Setting}
\label{sec:setting}

\paragraph{Datasets.}
We evaluate on the \textbf{FDL} dataset~\cite{ermis2025global} and the IceCloudNet (\textbf{ICN}) dataset~\cite{jeggleIceCloudNet3DReconstruction2025}.
Both datasets pair MSG/SEVIRI top-view images (11 channels: 3 visible/near-infrared and 8 infrared, $256\times256$ pixels, ${\sim}3$\,km resolution) with vertical curtains acquired by CloudSat--CALIPSO~\cite{THECLOUDSATMISSIONANDTHEATRAIN,TheCALIPSOMission} radar and LiDAR. We predict Ice Water Content (IWC) for both datasets and also ice-crystal number concentration ($N_{\mathrm{ice}}$) on ICN as a more challenging target.

\textbf{FDL} contains 182K image--curtain pairs spanning 2006--2020, at latitudes up to $\pm43^\circ$.
We use its IWC targets from 2C-ICE~\cite{deng_cloudsat_2015}, provided on 80 vertical levels spaced by 240\,m, from 0 to 19\,km.
We follow the released temporal split: days 1--23 of each month for training, 24--27 for validation, and 28--31 for testing.
\textbf{ICN} contains 89K pairs over tropical Africa and the Atlantic, spanning 2007--2012.
Its targets comprise IWC from DARDAR-CLOUD~v3~\cite{cazenave_evolution_2019} and $N_{\mathrm{ice}}$ from DARDAR-Nice~\cite{sourdeval_ice_2018}, provided on 64 vertical levels spaced by 240\,m, from 1.7 to 17\,km.
The year 2010 is held out for testing. Further details are provided in the Appendix.

\paragraph{Metrics.}
We assess pointwise accuracy, probabilistic prediction quality, and distributional realism using three complementary metrics.
\begin{itemize}
    \item \textbf{Root Mean Square Error (RMSE).}
    We compute RMSE over the observed voxels of the reference curtains.
    For generative models, we evaluate the mean prediction across 10 generated samples, following standard practice in probabilistic forecasting~\cite{price2025probabilistic,couairon2024archesweather}.
    For probabilistic models, we use the posterior mean.

    \item \textbf{Continuous Ranked Probability Score (CRPS).}
    Widely used in probabilistic  weather forecasting~\cite{price2025probabilistic,couairon2024archesweather}, CRPS~\cite{gneiting2007strictly} measures the accuracy and dispersion of predictive distributions.
    Given $J$ generated values $x_1,\ldots,x_J$ and a reference value $y$, we use the fair estimator~\cite{faircrpsferro2014}:
    \begin{align}
        \mathrm{CRPS}
        &=
        \sum_{j=1}^{J}\frac{|x_j-y|}{J}
        -
        \sum_{j\neq j'}\frac{|x_j-x_{j'}|}{2J(J-1)}~.
    \end{align}
    We average this score over observed voxels.

    \item \textbf{Kernel Inception Distance (KID).}
    KID~\cite{binkowski_demystifying_2018} measures the similarity between generated and reference curtain distributions using maximum mean discrepancy in a learned feature space.
    We extract features from log-normalized values to retain sensitivity to thin clouds and low concentrations.
    Unlike CRPS, KID does not require pointwise correspondence, and unlike FID, it admits an unbiased estimator.
    Although its quadratic computational cost often requires subsampling, our test sets are sufficiently small to compute KID over all curtains. 
\end{itemize}

\begin{table}[t]
    \caption{\textbf{Cloud geometry on the FDL test set.}
Column-wise and voxel-wise cloud occurrence IoU, and MAE of cloud
thickness, top height, and base height.}
    \label{tab:results_geometry}
    \centering
    \resizebox{\linewidth}{!}{\begingroup
\setlength{\tabcolsep}{3pt}
\newcommand{\gIoU}[2]{\pmcol{\textbf{00.0}}{0.0}{#1}{#2}}
\newcommand{\gThk}[2]{\pmcol{\textbf{0.000}}{0.000}{#1}{#2}}
\newcommand{\gAlt}[2]{\pmcol{\textbf{0.00}}{0.00}{#1}{#2}}
\begin{tabular}{l *{5}{c}}
\toprule[1pt]
& \multicolumn{2}{c}{\textbf{Cloud mask} IoU (\%)$\uparrow$} & \multicolumn{3}{c}{MAE (km)$\downarrow$} \\
\cmidrule(lr){2-3}\cmidrule(lr){4-6}
& Column & Voxel & Thickness & Top & Base \\\midrule
FDL & \gIoU{74.5}{0.3} & \gIoU{51.9}{0.2} & \gThk{0.938}{0.009} & \gAlt{1.68}{0.01} & \gAlt{1.49}{0.01} \\
ICN & \gIoU{77.8}{0.2} & \gIoU{\textbf{64.4}}{0.2} & \gThk{\underline{0.459}}{0.006} & \gAlt{\underline{1.26}}{0.01} & \gAlt{\underline{1.12}}{0.01} \\
CCIC & \gIoU{\textbf{80.1}}{0.2} & \gIoU{52.3}{0.2} & \gThk{0.948}{0.009} & \gAlt{1.42}{0.01} & \gAlt{1.27}{0.01} \\\midrule
\color{black!50}CloudWeaver (O) & \color{black!50}\gIoU{80.4}{0.2} & \color{black!50}\gIoU{63.9}{0.2} & \color{black!50}\gThk{0.445}{0.006} & \color{black!50}\gAlt{1.17}{0.02} & \color{black!50}\gAlt{1.05}{0.01} \\
\textbf{CloudWeaver} & \gIoU{\textbf{80.3}}{0.2} & \gIoU{\underline{63.3}}{0.2} & \gThk{\textbf{0.454}}{0.006} & \gAlt{\textbf{1.17}}{0.01} & \gAlt{\textbf{1.05}}{0.01} \\
\bottomrule[1pt]
\end{tabular}
\endgroup
}
\end{table}

\paragraph{Oracle Model.} We evaluate CloudWeaver in two settings: \textbf{Oracle (O)}, which generates curtains directly along the evaluation tracks, and {full reconstruction}, which reconstructs the entire volume before extracting the corresponding curtains.
The oracle setting requires prior knowledge of the evaluation tracks and is therefore not applicable to unconstrained 3D reconstruction, but provides a reference for measuring the impact of volume assembly and completion.\\
\textbf{Full reconstruction evaluation.}
Unless marked (O), all CloudWeaver results are from the full 3D reconstruction evaluated along the evaluation tracks.

\paragraph{Volume rendering.}
The preceding metrics evaluate vertical curtains, whereas our goal is to generate realistic 3D cloud volumes, for which no ground truth is available.
We therefore assess reconstructed volumes indirectly by rendering them back into top-view satellite images.
For qualitative comparisons, we use Mitsuba~3~\cite{jakob2022mitsuba3}, which simulates 3D lighting and scattering to visualize cloud geometry and texture.
However, its computational cost prevents evaluation over the full test set.
For quantitative evaluation, we instead use the faster, column-wise RTTOV radiative transfer model~\cite{saunders_update_2018} to simulate SEVIRI's $6.2\,\mu$m water-vapor channel.
We compare these renderings with observed satellite images using patch-based KID (p-KID), computed on $32\times32$-pixel patches to emphasize local structures and textures.
Further details are provided in the Appendix.

\paragraph{Competing methods.}
We compare against three recent methods for reconstructing 3D cloud fields from top-view satellite imagery:
\textbf{FDL}~\cite{ermis2025global}, which combines a masked-autoencoder-pretrained Swin Transformer~\cite{swinmae} with a convolutional 2D-to-3D decoder;
\textbf{IceCloudNet (ICN)}~\cite{jeggleIceCloudNet3DReconstruction2025}, which uses a ConvNeXt architecture with reconstruction and adversarial losses to improve realism;
and \textbf{CCIC}~\cite{ccic}, which employs ConvNeXt with quantile regression to model predictive uncertainty. We use the authors' own implementations and checkpoints. When evaluating a method on a dataset other than the one it was originally trained on, we retrain it from scratch using the authors' implementation and the same training split as CloudWeaver.
Given the absence of a standardized evaluation protocol, we detail our choices to ensure fair comparisons in the Appendix.

\begin{figure}[t]
    \centering
    \pgfplotstableread{figures/data/pit_rank_hist_outline_N10.dat}\pitrankdata
\begin{tikzpicture}
\begin{axis}[
    width=\columnwidth-1.74cm, height=2.5cm, scale only axis, %
    xmin=-1, xmax=11,
    xtick={0,2,...,10},
    xlabel={Rank / PIT bin},
    ymin=0.96, ymax=1.12,
    ytick={0.96,1,1.04,1.08,1.12},
    yticklabel style={/pgf/number format/fixed, /pgf/number format/fixed zerofill,
                      /pgf/number format/precision=2},
    ylabel={Count / Expected},
    xlabel near ticks, ylabel near ticks,
    axis lines=left, axis line style={draw=cgrid, line width=1pt}, ymajorgrids, major grid style={draw=cgrid, line width=0.6pt},
    tick style={draw=none}, tick label style={font=\scriptsize, text=black},
    label style={font=\small, text=black},
    legend style={at={(0.5,1.04)}, anchor=south, font=\scriptsize, draw=none, fill=none, text=black,
      /tikz/every even column/.append style={column sep=0.5em}},
    legend columns=4, legend cell align=left,
    legend image post style={xscale=0.6},
    every axis plot/.append style={no markers},
    ]
    \addplot[black, line width=1.2pt, sharp plot] coordinates {(-1,1) (11,1)};
    \addlegendentry{Uniform}
    \addplot[cCCIC, line width=1.2pt, sharp plot] table[x=x, y=ccic_iwc_curtain] {\pitrankdata};
    \addlegendentry{CCIC}
    \addplot[cOurs, line width=1.2pt, densely dashed, sharp plot] table[x=x, y=fm_iwc_curtain] {\pitrankdata};
    \addlegendentry{(O) CloudWeaver}
    \addplot[cOurs, line width=1.2pt, sharp plot] table[x=x, y=fm3d_iwc_curtain] {\pitrankdata};
    \addlegendentry{CloudWeaver}
\end{axis}
\end{tikzpicture}%
    \vspace{-1mm}
    \caption{\textbf{Probabilistic calibration of CloudWeaver and CCIC.}
    On FDL. For CloudWeaver, we compute the rank of each observation among $10$ generated samples, with random tie-breaking.
    For CCIC, we compute the randomized probability integral transform from its predicted quantiles.
    Both are aggregated into $11$ bins; the solid black line indicates uniformity, expected under perfect calibration.}
    \label{fig:rank_histogram}
\end{figure}
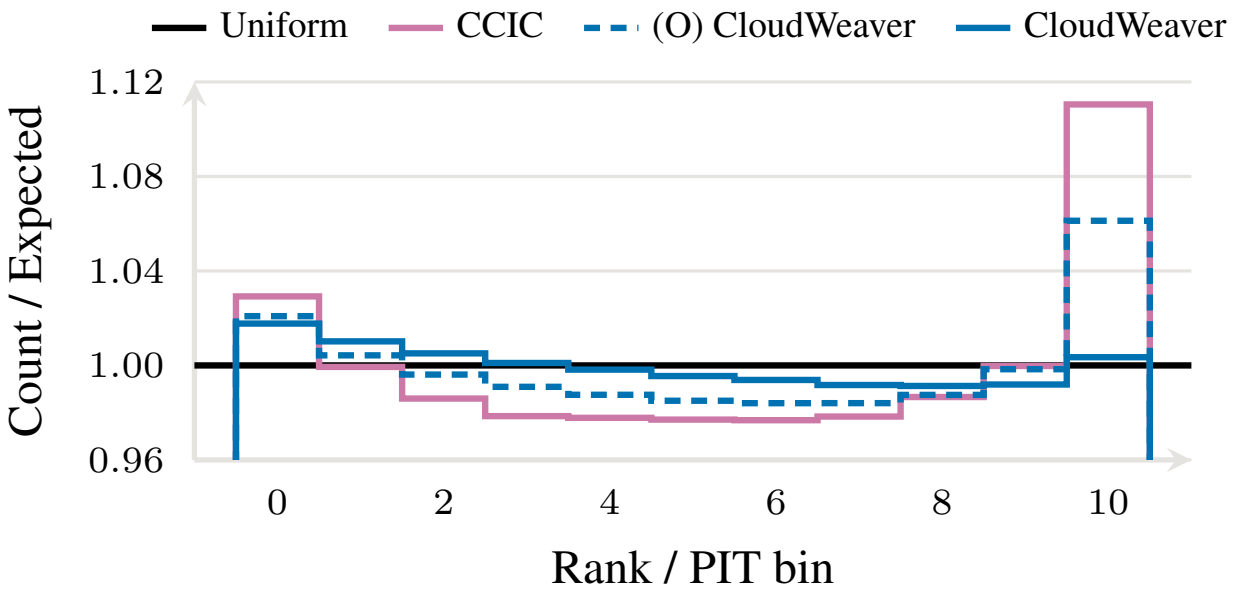

\paragraph{Uncertainty estimates.}
\label{par:uncertainty}
We estimate the uncertainty of our evaluation metrics and assess whether performance differences between methods are statistically significant.
Because scenes acquired on the same day share meteorological conditions, we use a bootstrap procedure that samples all scenes from the same days rather than individual scenes.
For each of $2{,}000$ replicates, we randomly select test days with replacement and recompute the metrics using all scenes acquired on those days (FDL: $475$ days, $21{,}082$ scenes; ICN: $346$ days, $19{,}652$ scenes).
The reported $\pm$ values in \cref{tab:results_main_full,tab:results_geometry,tab:ablation} are the standard deviations of these metric estimates (standard errors).
To compare methods, we compute their score differences on each replicate, using the same selected days for all methods, and assess statistical significance at $p=0.01$.

\subsection{Results}
\label{sec:results}

\begin{figure}[t]
    \centering
   \resizebox{\linewidth}{!}{\def\CURT{images/qualitative/curtain_p07408}%
\def\W{0.46\linewidth}%
\def\MAEicn{70.3}%
\def\MAEfdl{53.0}%
\def\MAEccic{64.1}%
\def\MAEfmA{68.3}%
\def\MAEfmB{64.7}%
\def\MAEfmC{83.6}%
\def\MAEfmmean{58.0}%
\def\L#1{\makebox[6pt][l]{\rotatebox{90}{\makebox[\dimexpr\W*3053/10000\relax][c]{\tiny #1}}}}%
\def\P#1{\L{}\includegraphics[width=\W]{\CURT/#1.png}}%
\def\PM#1#2{\L{MAE #2}\includegraphics[width=\W]{\CURT/#1.png}}%
\setlength{\tabcolsep}{1.5pt}%
\renewcommand{\arraystretch}{0.6}%
\sbox0{%
\begin{tabular}{cc}

   \begin{tikzpicture}
    \node[inner sep=0, anchor=south west] (img) at (0,0) {\P{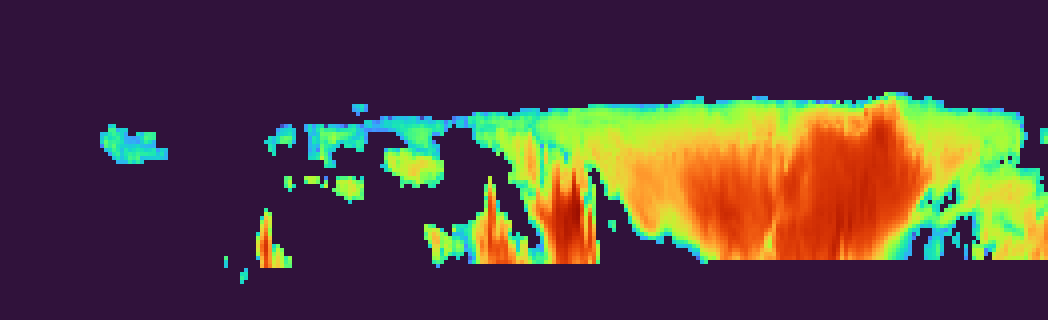}};

    \begin{scope}[
        x={(img.south east)},
        y={(img.north west)}
    ]
        \draw[yellow,thick] (0.9,0.56) rectangle (0.8,0.8);
    \end{scope}
\end{tikzpicture}& \PM{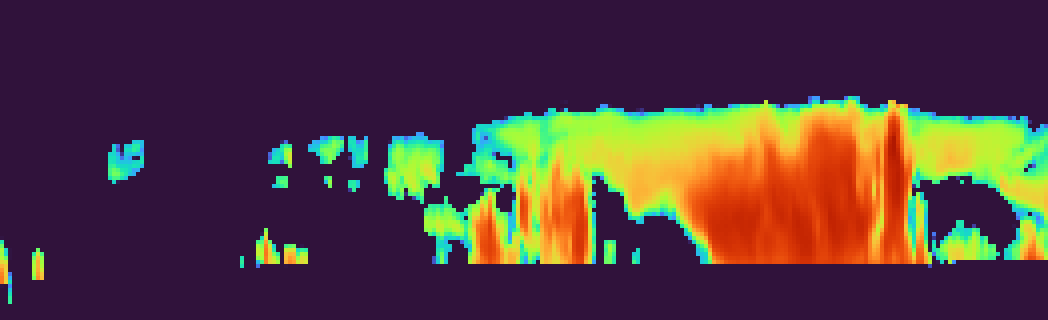}{\MAEfmA} \\
    \scriptsize Observed & \scriptsize Ours, sample 1 \\[2pt]
    \PM{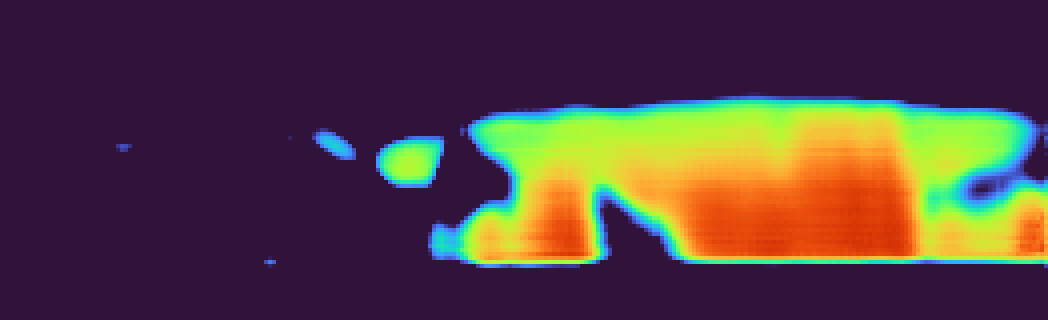}{\MAEicn} & \PM{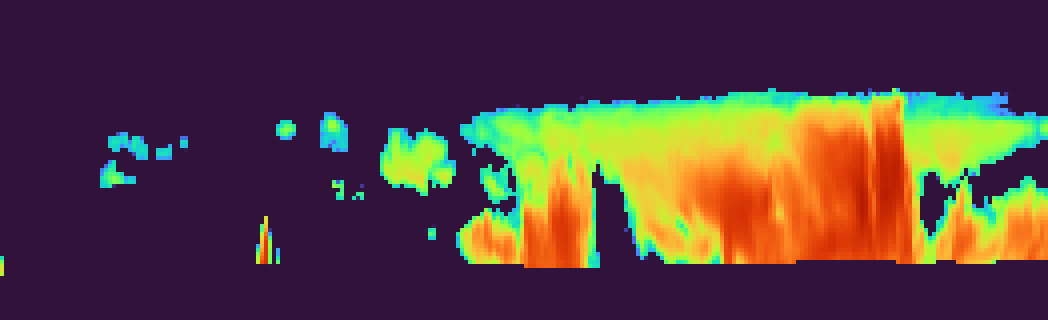}{\MAEfmB} \\
        \scriptsize ICN & \scriptsize Ours, sample 2 \\[2pt]
    \PM{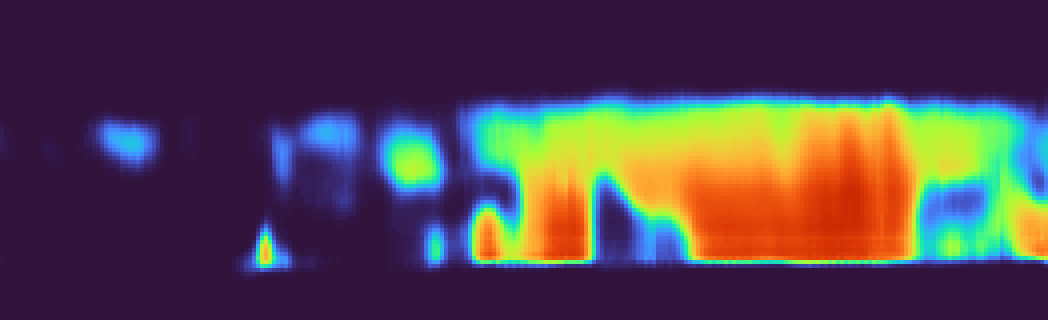}{\MAEfdl} & \PM{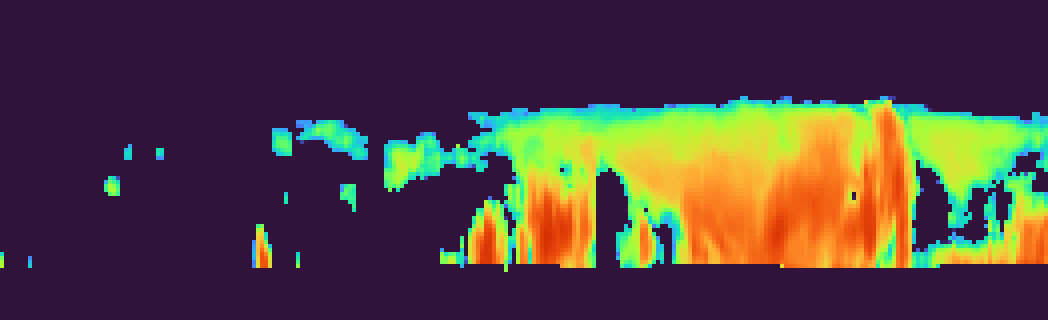}{\MAEfmC} \\
        \scriptsize FDL & \scriptsize Ours, sample 3 \\[2pt]
    \PM{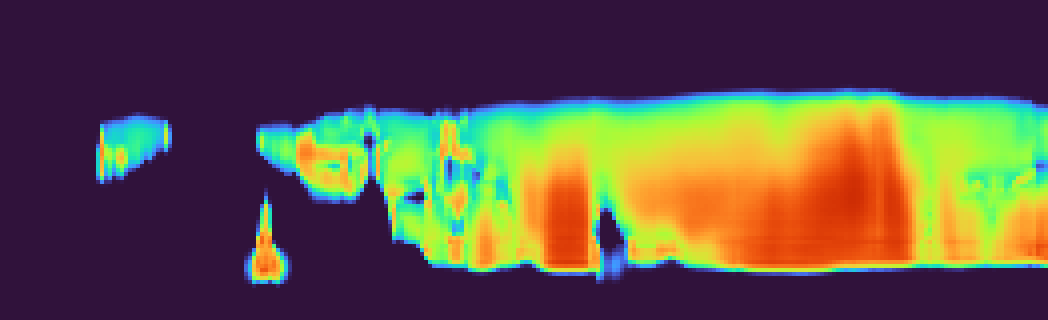}{\MAEccic} & \PM{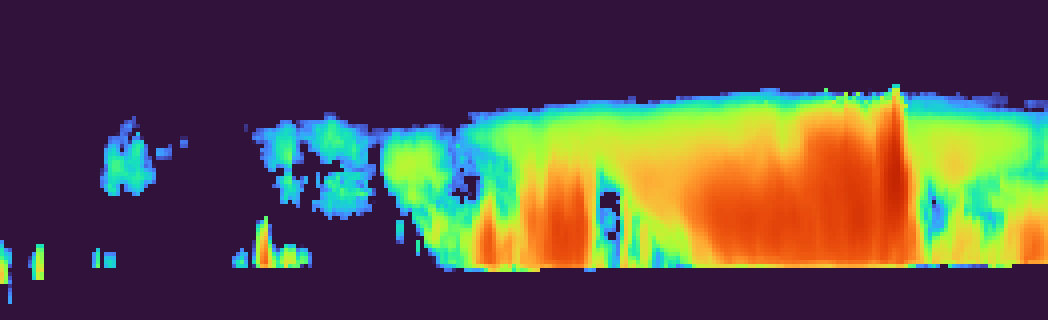}{\MAEfmmean} \\
        \scriptsize CCIC & \scriptsize Ours, ensemble mean \\[2pt]
    \P{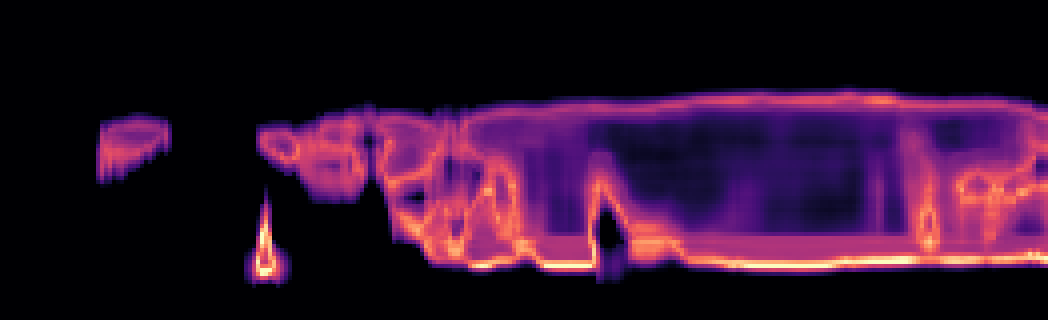} &
    \P{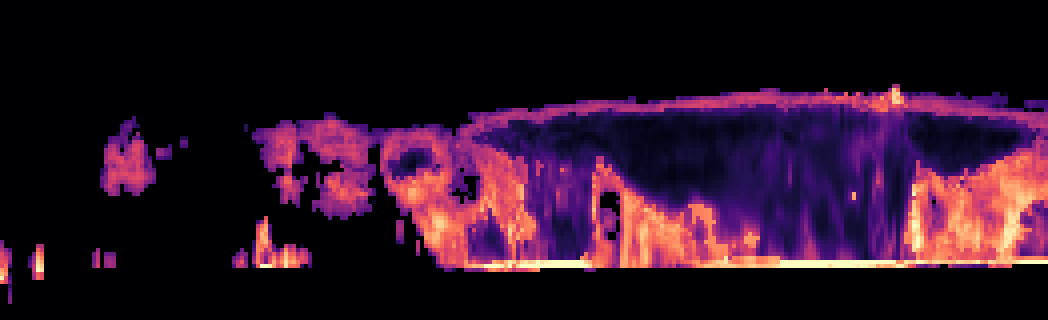} \\
    \scriptsize CCIC, std & \scriptsize Ours, std 
 \end{tabular}}%
\pgfplotsset{colormap={cwturbo}{rgb255=(48,18,59) rgb255=(53,30,88) rgb255=(57,42,115) rgb255=(61,53,139) rgb255=(64,64,162) rgb255=(66,75,181) rgb255=(68,86,199) rgb255=(70,97,214) rgb255=(70,107,227) rgb255=(71,118,238) rgb255=(70,128,246) rgb255=(69,138,252) rgb255=(66,148,255) rgb255=(61,158,254) rgb255=(55,168,250) rgb255=(47,178,244) rgb255=(39,190,233) rgb255=(32,199,223) rgb255=(27,208,213) rgb255=(24,215,202) rgb255=(24,222,192) rgb255=(26,228,182) rgb255=(32,234,172) rgb255=(42,239,161) rgb255=(53,243,148) rgb255=(67,247,135) rgb255=(82,250,122) rgb255=(97,252,108) rgb255=(113,254,95) rgb255=(128,255,83) rgb255=(143,255,73) rgb255=(156,254,64) rgb255=(169,251,57) rgb255=(180,248,54) rgb255=(190,244,52) rgb255=(200,239,52) rgb255=(210,233,53) rgb255=(219,226,54) rgb255=(227,219,56) rgb255=(235,211,57) rgb255=(241,203,58) rgb255=(246,195,58) rgb255=(250,186,57) rgb255=(252,177,54) rgb255=(254,167,50) rgb255=(254,155,45) rgb255=(254,144,41) rgb255=(252,132,35) rgb255=(249,117,29) rgb255=(245,105,24) rgb255=(241,93,19) rgb255=(236,83,15) rgb255=(231,73,12) rgb255=(225,65,9) rgb255=(218,57,7) rgb255=(210,49,5) rgb255=(202,42,4) rgb255=(193,35,2) rgb255=(183,29,2) rgb255=(172,23,1) rgb255=(161,18,1) rgb255=(149,13,1) rgb255=(136,8,2) rgb255=(122,4,3)}}%
\pgfplotsset{colormap={cwmagma}{rgb255=(0,0,4) rgb255=(2,1,9) rgb255=(3,3,18) rgb255=(6,5,26) rgb255=(10,8,34) rgb255=(14,11,43) rgb255=(19,13,52) rgb255=(24,15,61) rgb255=(29,17,71) rgb255=(34,17,80) rgb255=(41,17,90) rgb255=(47,17,99) rgb255=(54,16,107) rgb255=(61,15,113) rgb255=(68,15,118) rgb255=(74,16,121) rgb255=(82,19,124) rgb255=(89,21,126) rgb255=(95,24,127) rgb255=(101,26,128) rgb255=(107,29,129) rgb255=(114,31,129) rgb255=(120,34,129) rgb255=(126,36,130) rgb255=(132,38,129) rgb255=(139,41,129) rgb255=(145,43,129) rgb255=(152,45,128) rgb255=(158,47,127) rgb255=(165,49,126) rgb255=(171,51,124) rgb255=(178,53,123) rgb255=(186,56,120) rgb255=(192,58,118) rgb255=(199,61,115) rgb255=(205,64,113) rgb255=(211,67,110) rgb255=(217,70,107) rgb255=(223,74,104) rgb255=(228,79,100) rgb255=(233,84,98) rgb255=(237,90,95) rgb255=(241,96,93) rgb255=(244,103,92) rgb255=(246,110,92) rgb255=(248,118,92) rgb255=(250,125,94) rgb255=(251,133,96) rgb255=(252,142,100) rgb255=(253,150,104) rgb255=(254,157,108) rgb255=(254,165,113) rgb255=(254,172,118) rgb255=(254,180,123) rgb255=(254,187,129) rgb255=(254,194,135) rgb255=(254,202,141) rgb255=(254,209,148) rgb255=(254,216,154) rgb255=(253,224,161) rgb255=(253,231,169) rgb255=(252,238,176) rgb255=(252,246,184) rgb255=(252,253,191)}}%
\edef\cwcbh{\the\dimexpr0.5\ht0+0.5\dp0-10pt\relax}%
\pgfplotsset{cwcb/.style={colorbar style={width=0.18cm, height=\cwcbh,
    yticklabel style={font=\tiny, text width=0.42cm, align=left}, major tick length=1.5pt,
    ylabel style={font=\scriptsize, inner sep=0pt}, ylabel shift=-2pt}}}%
\def\cwstrut{\vphantom{$\log_{10}$\,m$^{-3}$}}%
\usebox0\hspace{2pt}%
\raisebox{\dimexpr-\dp0\relax}{\begin{tabular}[b]{@{}l@{}}%
    \pgfplotscolorbardrawstandalone[colormap name=cwturbo, point meta min=-2, point meta max=4, cwcb,
      colorbar style={ytick={-2,...,4}, yticklabel={\makebox[0pt][l]{$10^{\pgfmathprintnumber{\tick}}$}},
      ylabel={\cwstrut IWC (mg\,m$^{-3}$)}}]\\[6pt]%
    \pgfplotscolorbardrawstandalone[colormap name=cwmagma, point meta min=0, point meta max=2, cwcb,
      colorbar style={ytick={0,0.5,...,2}, yticklabel style={/pgf/number format/.cd, fixed, precision=1, fixed zerofill},
      ylabel={\cwstrut std of $\log_{10}$ IWC}}]%
\end{tabular}}
}
\caption{\textbf{Qualitative comparison on vertical curtain generation.}
Reference radar-LiDAR observations (top left), baseline predictions (left), three CloudWeaver (O) samples and the 10-sample ensemble mean (right).
The yellow square highlights a convective overshooting top recovered by CloudWeaver but largely absent from the baselines.
The bottom row shows the standard deviation of $\log_{10}$ IWC for CCIC and CloudWeaver (10 samples).
MAE is reported beside each prediction. Altitude:  0--19\,km. Taken on: 2010-11-29.}
    \label{fig:curtain_samples}
\end{figure}

\paragraph{Quantitative analysis.}
\cref{tab:results_main_full} compares pointwise accuracy (RMSE), probabilistic accuracy (CRPS), and distributional realism (KID), with additional metrics reported in the Appendix.
For IWC, CloudWeaver achieves RMSE comparable to the best baseline on FDL and the lowest error on ICN.
For the more challenging prediction of ice-crystal number concentration, CloudWeaver also achieves the lowest RMSE, while ICN and especially CCIC suffer from substantially larger errors, driven by occasional extreme predictions.
CloudWeaver further achieves the lowest CRPS on both datasets, closely matching CCIC on FDL, despite the latter explicitly optimizing a quantile regression objective closely related to CRPS.

Among the baselines, ICN and CCIC consistently achieve lower KID than FDL, suggesting that adversarial training, quantile regression, or convolutional priors may help preserve realistic spatial structures, although their predictions remain prone to blurring.
CloudWeaver substantially outperforms all three baselines, reducing KID by a factor of $8$ on FDL, $5$ on ICN for IWC, and $8$ for ice-crystal concentration.
These improvements highlight the benefit of generative modeling for capturing the spatial variability and fine-scale structures of cloud fields.

Compared with oracle curtain generation, full 3D reconstruction incurs only minor changes in RMSE and CRPS, indicating that sequential assembly largely preserves pointwise and probabilistic accuracy.
KID, however, increases noticeably, suggesting that sequential generation and volume completion introduce some distributional artifacts.
Nevertheless, full 3D reconstruction remains substantially more realistic than all competing methods.

\paragraph{Cloud geometry.}
Beyond predicting ice water content, we evaluate how well the models recover cloud geometry, including cloud occurrence, thickness, and top and base heights.
We obtain cloud masks by thresholding IWC above the clear-sky value of the reference curtains, {using a strict majority vote over} $10$ generated samples for CloudWeaver.
As shown in \cref{tab:results_geometry}, CloudWeaver achieves the lowest thickness, cloud-top and cloud-base height errors, ties with CCIC for the highest column-wise IoU, and ranks second to ICN in voxel-wise IoU.
No baseline consistently outperforms all the others: ICN achieves the highest voxel-wise IoU and the lowest thickness, cloud-top and cloud-base height errors among baselines, but a lower column-wise IoU than CCIC and CloudWeaver.
CloudWeaver combines strong cloud detection with accurate vertical geometry, with only a small loss in performance between oracle curtain generation and full 3D reconstruction.

\begin{figure}[t]
    \centering
    \resizebox{\linewidth}{!}{\input{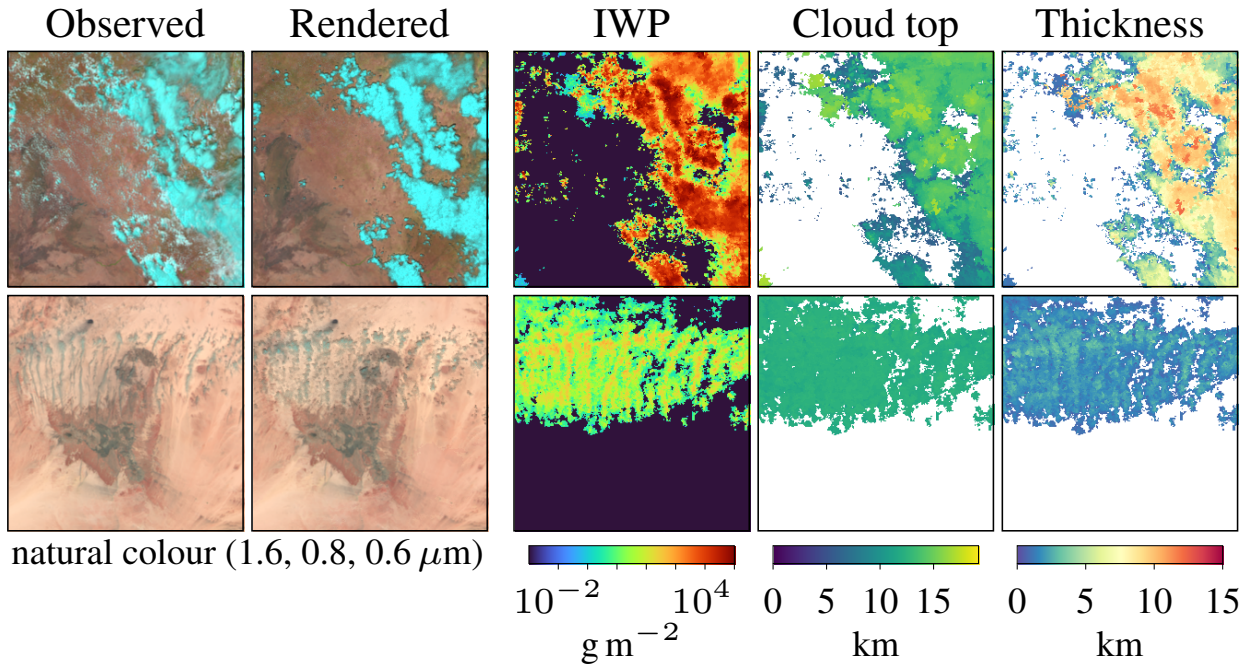}}
\caption{\textbf{Satellite-view of 3D cloud reconstructions.}
Two examples (rows) showing observed SEVIRI images, corresponding Mitsuba~3 renderings of our reconstructed ice clouds, and their ice water path (IWP, the vertically integrated IWC), cloud-top height, and thickness.
Ice clouds appear cyan in the images, while liquid clouds (white) are visible in the observations but are not modeled.}
    \label{fig:qualitative}
\end{figure}

\paragraph{Calibration.}
CRPS rewards both accuracy and calibration; we assess the latter separately with the rank histograms in \cref{fig:rank_histogram}.
They are nearly uniform for both CloudWeaver and CCIC, although CCIC exhibits a stronger excess at the extremes, suggesting mild underdispersion.
Together with its low KID, this shows that CloudWeaver generates realistic samples while maintaining well-calibrated predictive distributions.
Interestingly, CloudWeaver exhibits better calibration than the oracle setting, despite slightly worse pointwise accuracy and similar CRPS.
This suggests that sequential generation introduces additional variability that partially compensates for its loss in accuracy.
We further show in the Appendix that increasing the number of flow-matching steps also improves calibration.

\begin{figure}[t]
\centering
\resizebox{\linewidth}{!}{\input{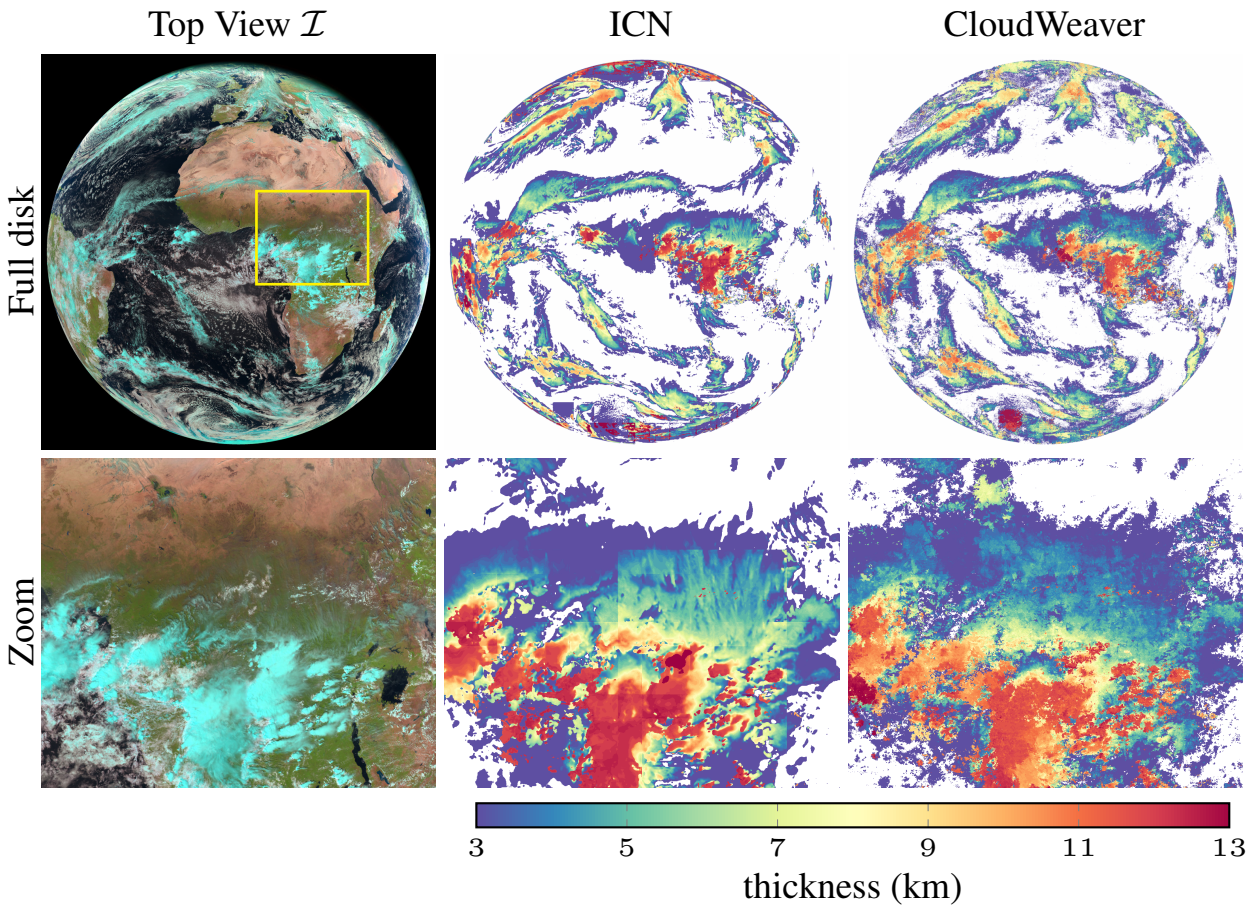}}
\caption{\textbf{Cloud thickness at planetary scale.}
SEVIRI image (left)  and cloud thickness predictions from IceCloudNet (middle) and CloudWeaver (right), shown over the full satellite disk (top) and a zoom over Central Africa (bottom).
CloudWeaver produces sharper and more consistent predictions than ICN.}
\label{fig disk}
\end{figure}

\paragraph{Qualitative evaluation.}
\cref{fig:curtain_samples} compares CloudSat reference curtains with competing methods' predictions and CloudWeaver samples.
While competing methods oversmooth cloud structures, CloudWeaver preserves fine-scale details, including a convective overshooting top largely missed by the baselines.
Such structures typically span only a few kilometers~\cite{hong_near-global_2023}, %
yet are important indicators of severe weather~\cite{bedka2010objective} and have a large climate impact~\cite{TheResponseofTropopauseOvershootingConvectionoverNorthAmericatoClimateChange}.
CloudWeaver also produces diverse samples, with variability concentrated around cloud boundaries and beneath cloud layers, where observations provide weaker constraints.

We further assess the reconstructed volumes through satellite-view renderings.
The Mitsuba~3 path-traced images in \cref{fig:qualitative} reproduce the position, extent, and fine-scale texture of observed ice clouds, including their shadows.
Similarly, the RTTOV renderings in \cref{fig:render_wv} preserve sharp cloud boundaries and fine details, whereas ICN produces noticeably blurrier images.
Although 2D renderings give only indirect evidence of 3D quality, they show that fine-scale structures persist beyond the observed vertical curtains, consistent with CloudWeaver's improved rendering p-KID (\cref{tab:ablation}).

\begin{figure}[t]
    \centering
    \resizebox{\linewidth}{!}{\input{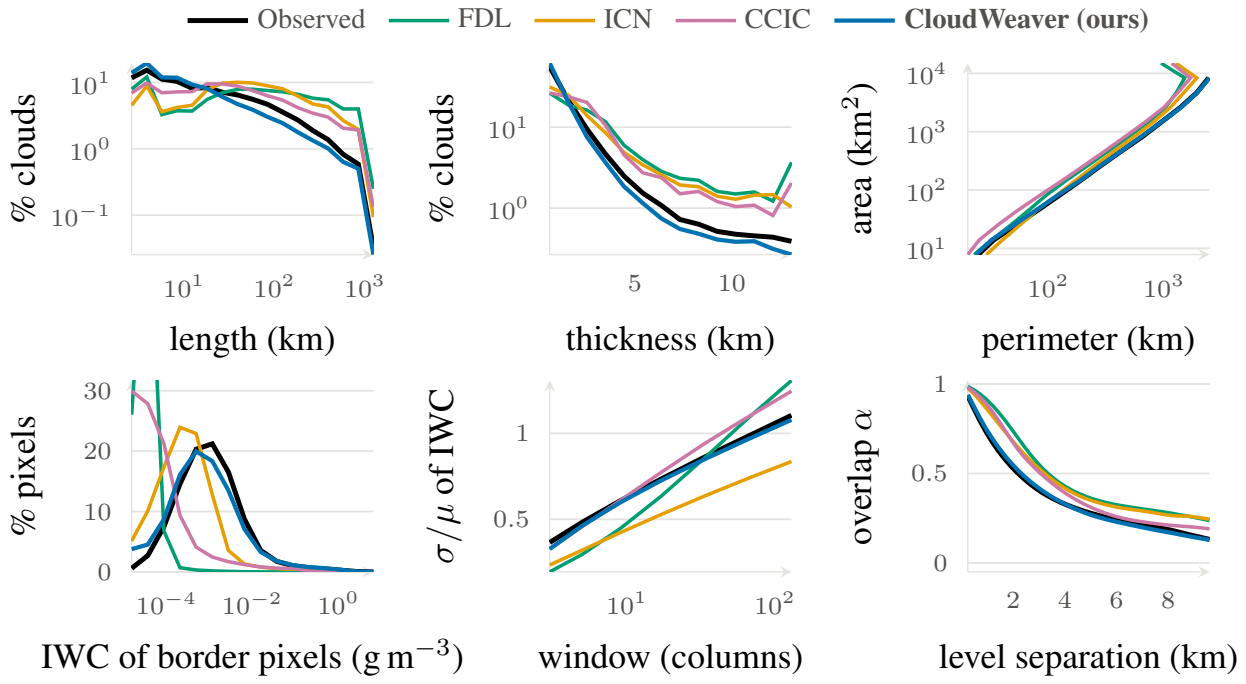}}
\caption{\textbf{Physical statistics of generated clouds.}
Comparison of generated clouds with reference radar-LiDAR observations (black) on the ICN test set.
\emph{Top:} distributions of individual cloud lengths and thicknesses, and cloud area versus perimeter.
\emph{Bottom:} IWC at cloud boundaries, relative variability of ice water content (standard deviation divided by mean) across spatial scales~\cite{hogan2003inhomogenity}, and cloud overlap ($\alpha = 1$: correlated, $\alpha=0$: independent) between altitude levels as a function of their vertical separation~\cite{hogan2000overlap}.}
    \label{fig:phys_main}
\end{figure}

\paragraph{Physical realism.}
We assess whether improvements in distributional realism translate into more realistic physical cloud properties.
We compute several statistics on predicted and reference vertical curtains along reference observation tracks, identifying individual clouds as connected regions of cloudy pixels.
As shown in \cref{fig:phys_main}, CloudWeaver closely reproduces the reference distributions of cloud geometry, boundary characteristics, IWC variability, and vertical overlap.
In contrast, competing methods produce overly diffuse cloud boundaries, resulting in excessive low-IWC regions near cloud edges.
They also misrepresent spatial variability: ICN produces overly uniform clouds, while FDL and CCIC exhibit excessive variability at larger scales.
The Appendix provides additional physical statistics and analyses.

\paragraph{Large-scale cloud reconstruction.}
We assess the spatial coherence of CloudWeaver by reconstructing cloud thickness across an entire satellite disk (\cref{fig disk}).
IceCloudNet exhibits pronounced tiling artifacts, with abrupt changes in cloud thickness between independently predicted patches whose boundaries are not constrained to be consistent.
In contrast, CloudWeaver's autoregressive generation naturally supports sequential reconstruction of overlapping tiles, each conditioned on previously generated regions.
This produces more continuous cloud structures across tile boundaries, although artifacts remain near the edge of the satellite disk, where observations differ substantially from the training data.

\begin{table}
\caption{\textbf{Ablation study.}
Curtain realism (KID), satellite-view rendering realism (p-KID). {For both metrics, the KID between train and test was measured at 0.0\,{\scriptsize$\pm$0.0}.}}
    \label{tab:ablation}
    \centering
    \newcommand{\vstack}[2]{%
    \begin{tabular}[c]{@{}c@{}}#1\\#2\end{tabular}%
}
\renewcommand{\arraystretch}{1.02}
\setlength{\tabcolsep}{5pt}

{%
\newcommand{\aCurt}[2]{\pmcol{00.0}{0.0}{#1}{#2}}
\newcommand{\aRend}[2]{\pmcol{000.0}{0.0}{#1}{#2}}
\begin{tabular}{c}
\begin{tabular}{l cc}
    \toprule
    \vstack{\textbf{Ice water content}}{\textit{FDL dataset}}
    & \vstack{KID\,$\times10^3\!\downarrow$}{Curtain}
    & \vstack{p-KID\,$\times10^3\!\downarrow$}{Render}
 \\
    \midrule
    \textbf{Random + S + NN}  & \aCurt{\textbf{3.1}}{0.1} & \aRend{\textbf{63.6}}{0.6} \\
    \midrule
    ICN & \aCurt{29.4}{0.5} & \aRend{109.3}{1.0} \\
    \midrule

   \multicolumn{3}{>{\columncolor{gray!10}}l}{%
    \begin{tabular}{@{}p{2cm}r@{\,:\,}l r@{\,:\,}l}
        \textbf{Sampling} & \bf I & independent & \bf S & sequential
    \end{tabular}
} \\\greyrule
    Random + \textbf{I}       & \aCurt{10.7}{0.2} & \aRend{66.0}{0.6} \\
    Criss-cross + \textbf{S}        & \aCurt{5.2}{0.1} & \aRend{73.1}{0.7} \\
    Parallel + \textbf{I}           & \aCurt{12.2}{0.3} & \aRend{75.5}{0.7} \\
    \midrule
     \multicolumn{3}{>{\columncolor{gray!10}}l}{%
    \begin{tabular}{@{}p{2cm}r@{\,:\,}l}
        \textbf{Completion} & Default & nearest neighbor (\textbf{NN})
    \end{tabular}
} \\\greyrule
    Variational            & \aCurt{3.9}{0.1} & \aRend{68.2}{0.6} \\
    Bilinear               & \aCurt{5.3}{0.1} & \aRend{\textbf{63.5}}{0.6} \\
    \bottomrule
\end{tabular}
\end{tabular}%
}
\end{table}
\subsection{Ablation study}
\label{sec:ablation}
We evaluate the impact of our main design choices using generation metrics at both the curtain and volume levels.

\begin{figure}[t]
    \centering
    \input{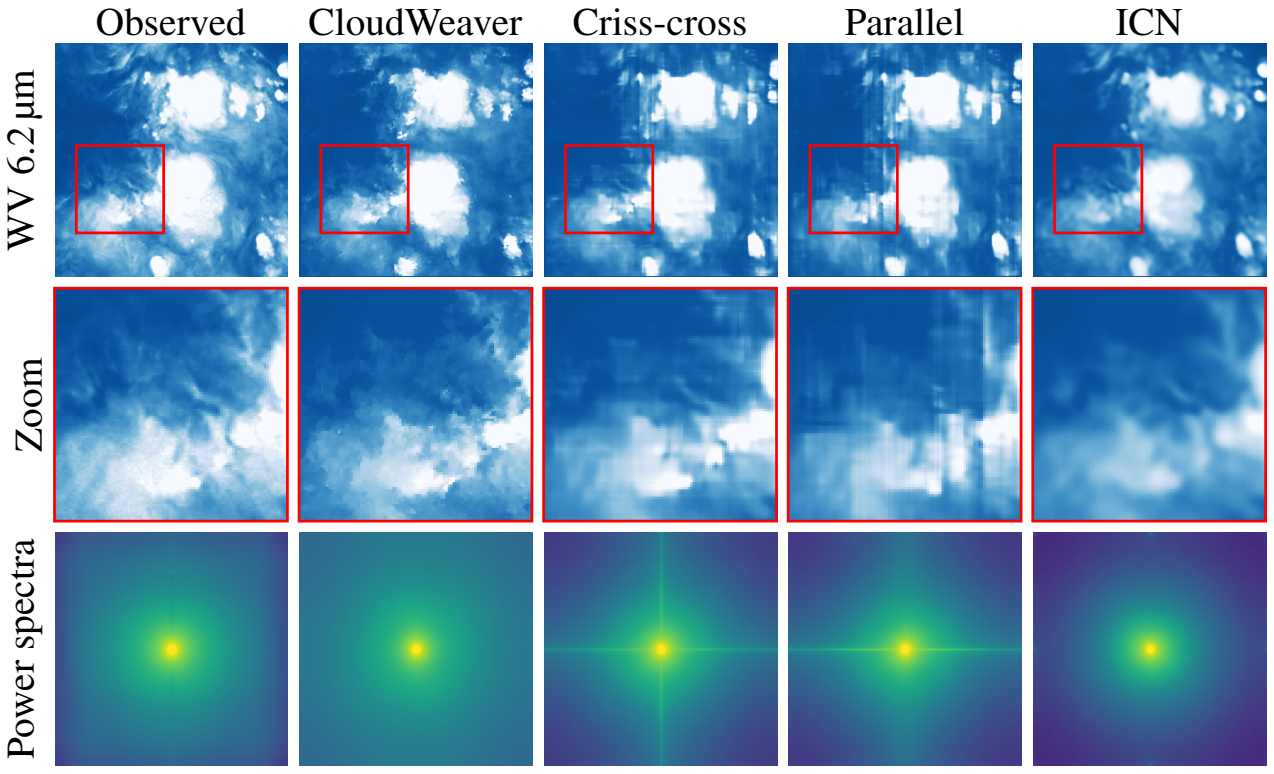}
    \vspace{-3mm}
\caption{\textbf{Satellite-view renderings.}
Top: observed SEVIRI image in the 6.2$\mu$m water-vapor channel and corresponding RTTOV renderings of the reconstructed ice clouds.
Middle: magnified views of the regions marked in red.
Bottom: average 2D Fourier power spectra over the test set (log scale).}
    \label{fig:render_wv}
\end{figure}

\paragraph{Sampling strategy.}
{Our approach sequentially generates randomly oriented, intersecting curtains (\textit{Random + S})}, enforcing previously generated values at their intersections to ensure consistency.
We compare it with three alternatives: {independently generated curtains in random directions (\textit{Random + I})}, independent parallel curtains (\textit{Parallel + I}), and sequentially generated horizontal and vertical curtains (\textit{Criss-cross + S}).
Both independent strategies substantially degrade curtain realism (\cref{tab:ablation}), as they do not enforce consistency between neighboring curtains.
Criss-cross sampling largely preserves curtain realism but produces less realistic top-view renderings, as reflected in its higher p-KID.
As shown in \cref{fig:render_wv}, both parallel and criss-cross sampling introduce directional artifacts, visible as axis-aligned peaks in their Fourier spectra.
In contrast, our random sequential strategy produces more isotropic textures, better matching the observations.
{ICN renderings are noticeably blurrier.}

\paragraph{Completion strategy.}
We compare nearest-neighbor (NN) with bilinear interpolation and a variational approach combining total-variation regularization~\cite{rudin1992nonlinear} and an $\ell_1$ sparsity penalty, optimized with the Chambolle--Pock algorithm~\cite{chambolleFirstOrderPrimalDualAlgorithm2011}.
In our experiments, the variational approach brings no significant gain over NN despite its added complexity.
After sampling $200$ curtains, $96\%$ of the remaining voxels lie within two pixels of a generated curtain, limiting the need for sophisticated interpolation.
{Bilinear interpolation improves the rendering metric within noise but smooths fine-scale structures, degrading curtain realism; we therefore retain the simpler NN.}

\subsection{Limitations}
As the first interpolant-based generative approach to 3D cloud reconstruction, 
CloudWeaver improves prediction realism and diversity but inherits limitations from iterative generation, compounded by the need to assemble 3D volumes from 2D curtains.
First, inference requires two nested loops over flow-matching steps and sampled curtains, making it slower than deterministic baselines that predict the entire volume in a single forward pass: $3.6$\,s versus $5$\,ms for FDL and ICN on an H100 GPU, for a $256\times256$ scene (${\sim}6\times10^5$\,km$^2$).
However, this overhead remains modest compared with downstream high-fidelity 3D radiative-transfer simulations, which can take tens of minutes per scene~\cite{veerman2022case,maier2026capturing}.
Additionally, while CloudWeaver generates realistic vertical curtains, ensuring horizontal consistency remains challenging without dense 3D supervision.
Autoregressive and consistent generation helps, but its sequential nature can introduce artifacts and propagate early errors.
One-step generative models~\cite{meanflow,reflow,deng2026generative} could accelerate inference and potentially enable more direct, spatially consistent 3D generation.
As 3D realism is difficult to assess through 2D metrics and static figures alone, we provide interactive 3D visualizations on the project page (\cref{sec:supp:files}){} to allow readers to explore the reconstructed cloud volumes.

\section{Conclusion}
We introduced CloudWeaver, a generative approach to reconstructing 3D cloud fields from a single top-view satellite image, trained using only sparse vertical observations.
By sampling plausible cloud configurations rather than producing a single estimate, CloudWeaver generates sharp, diverse cloud structures while maintaining competitive pointwise accuracy.
We also established a common evaluation protocol across two datasets, assessing prediction accuracy, distributional realism, calibration, and 3D reconstruction quality through satellite-view renderings.
Our results demonstrate the potential of generative modeling for 3D cloud reconstruction and open new directions for improving spatial consistency, uncertainty quantification, and physical realism.

\newpage %
\paragraph*{{Acknowledgements.}}
{We thank Kai Jeggle and Ulrike Lohmann's group at ETH Zurich for providing the IceCloudNet dataset,
and the FDL team, in particular Anna Jungbluth and Benoit Tremblay for sharing the FDL model weights, and Emiliano D\'iaz Salas-Porras and C\'esar Aybar for their insights into the dataset.
We are grateful to Arijit Ghosh, Gatien Chenu, Fei Meng, Tristan Qu\'etin, and Stella Girtsou for insightful discussions.
This work was supported by Hi!~PARIS (ANR-23-IACL-0005).
Paul Borne Pons and Odran Sourdeval acknowledge support from the Centre national d'\'etudes spatiales (CNES, France; ROR: \url{https://ror.org/04h1h0y33}) through the EarthCARE and CIRSys3D projects,
and Odran Sourdeval from the Agence Nationale de la Recherche (ANR) through the GLACIATE project (ANR-23-CE01-0022).
This work was granted access to the HPC resources of IDRIS and CINES under GENCI allocations AD011015196R2, AD011017497, A0180116178 and A0200116178,
and we thank Asterisk Labs for additional compute.}

{
  \small
  \bibliographystyle{templates/arxiv/ieeenat_fullname}
  \bibliography{mybib}
}

\clearpage
\label{sec:appendix}
\setcounter{section}{0}
\setcounter{figure}{0}
\setcounter{table}{0}
\renewcommand{\thesection}{\Alph{section}}
\renewcommand{\thefigure}{S\arabic{figure}}
\renewcommand{\thetable}{S\arabic{table}}
\renewcommand*{\theHsection}{appendix.\Alph{section}}
\renewcommand{\theHfigure}{S\arabic{figure}}
\renewcommand{\theHtable}{S\arabic{table}}
\maketitlesupplementary
\renewcommand\thesection{\Alph{section}}

\paragraph{Outline.}
\Cref{sec:supp:files} points to the project page and its interactive visualizations.
\Cref{sec:supp:intro} gives a primer on clouds and the importance of their 3D structure, and \cref{sec:supp:related} extends the review of related work.
\Cref{sec:supp:details} details the method (architecture, training) and \cref{sec:supp:experiments} the experimental setup (datasets, metrics, rendering).
\Cref{sec:supp:results} presents additional results, \cref{sec:supp:assembly} analyses the 3D assembly and \cref{sec:supp:tuning} the inference parameters, including the number of curtains. \Cref{sec:supp:qualitative} gathers additional qualitative results.

\section{Project page}
\label{sec:supp:files}
The 3D shape of clouds and their evolution with time are easier to explore interactively than in a paper.
The project page, \url{https://paulbornep.github.io/cloudweaver}, gathers interactive visualizations of the reconstructed volumes.

\section{Primer on clouds and their 3D structure}
\label{sec:supp:intro}
We provide a short introduction to cloud physics, the importance of their 3D structure for weather and climate, and how their properties are observed from space.

\paragraph{Clouds.}
A cloud is \emph{a visible aggregate of minute water droplets and/or ice particles in the atmosphere above the Earth's surface}~\cite{WhatIsaCloudTowardaMorePreciseDefinition}.
Its physical state is therefore described by the properties of the population of water particles, or \emph{hydrometeors}, suspended in each volume of air.

As in the three baselines, we model the microphysical properties of ice clouds only, in the tropics and mid-latitudes. Ice clouds cover more than $20\%$ of the Earth's surface~\cite{66clouds}, and their response to a warming climate remains an important source of uncertainty in cloud feedbacks~\cite{sherwood_assessment_2020,forster_earths_2021}.
Several quantities characterize their microphysical properties and govern their interactions with radiation and atmospheric dynamics:

\begin{itemize}
\itemsep0.15em

\item \textbf{Ice water content} (IWC, $\mathrm{kg\,m^{-3}}$): the mass of ice per unit volume of air. Its vertical integral is the \emph{ice water path} (IWP). IWC varies with altitude as particles grow, sediment, and sublimate.

\item \textbf{Number concentration} ($N_{\mathrm{ice}}$, $\mathrm{m^{-3}}$): the number of particles per unit volume of air. It is particularly difficult to constrain, as it depends on a multitude of complex microphysical processes driving ice crystal nucleation and growth. These processes can be very localized and generally more challenging to constrain than those driving the IWC. For these reasons, very few remote-sensing products provide this key quantity.

\item \textbf{Effective radius} ($r_e$, $\mathrm{\mu m}$): a characteristic particle size governing the interaction of clouds with radiation. For spherical particles, it is the ratio of the third to the second moment of the particle size distribution.

\item \textbf{Radar reflectivity} ($Z$, $\mathrm{dBZ}$): a measure of the radar signal backscattered by cloud particles, particularly sensitive to larger particles. Unlike the previous quantities, it is directly observed by cloud radars and used to estimate microphysical properties.

\end{itemize}

\noindent These quantities are closely related through the particle size distribution.
Weather and climate models exploit these relationships to parameterize this distribution using a limited number of variables: mass content alone in one-moment microphysics schemes, and both mass content and number concentration in two-moment schemes.

\subsection{Observing clouds from space}
In situ measurements provide detailed information on cloud microphysics but sample only a tiny fraction of the atmosphere, limiting their use for studying clouds at global scales.
Systematic cloud observation therefore relies on remote sensing, both from the ground and from space.
As both operate on similar principles, we focus here on spaceborne instruments.

\paragraph{Passive imagers}
measure solar radiation scattered by clouds and thermal radiation emitted by clouds, the atmosphere, and the Earth's surface.
Conventional methods for inferring cloud properties from these measurements typically characterize the uppermost part of the cloud or estimate column-integrated or column-averaged quantities~\cite{NakajimaKing}.
Passive imagers are deployed on both polar-orbiting and geostationary satellites, providing wide spatial coverage and, in the latter case, frequent observations of the same region.

\paragraph{Active sensors}
such as radars and LiDARs emit pulses and measure the backscattered signal as a function of time, providing vertically resolved observations.
Their different wavelengths make them sensitive to different parts of the cloud.
Millimeter-wave radars are particularly sensitive to large particles and can penetrate thick clouds, but may miss thin cirrus and small particles near cloud tops.
LiDARs can detect these particles and thin layers, but their signal is rapidly attenuated in optically thick clouds.
Combining radar and LiDAR observations therefore provides complementary information on the vertical structure of clouds~\cite{delanoe_variational_2008}.
However, spaceborne nadir-pointing radars and LiDARs sample only a narrow track beneath the satellite, yielding vertically resolved \emph{curtains} rather than dense 3D observations.

\paragraph{Inversion products.}
\label{sec:supp:inversion}
Apart from the radar reflectivity $Z$, the quantities listed above are not measured directly: radars and LiDARs record backscattered signals, and imagers record radiances.
They are instead estimated by solving an inverse problem, in a way similar to analysis-by-synthesis in vision.
A \emph{forward model} simulates the signal that an instrument would record for a given ice cloud profile, accounting for the emission, scattering and absorption that radiation undergoes before reaching the sensor.
The inversion then searches for the profile whose simulated signals best fit the measured ones within their uncertainties, typically with iterative methods such as optimal estimation.
Since several profiles can explain the same signals, the problem is ill-posed, and the fit is regularized with priors on the particle size distribution and particle shape.
The resulting estimates are called \emph{inversion products}, or \emph{retrievals} in the remote-sensing literature.
DARDAR~\cite{cazenave_evolution_2019,sourdeval_ice_2018} and 2C-ICE~\cite{deng_cloudsat_2015} are such products: they fuse the CloudSat radar with the CALIPSO LiDAR to estimate vertical profiles of ice microphysical properties.

\subsection{Why 2D snapshots are not enough}
Two limitations of current cloud observing systems motivate our work. The first is geometric: active sensors observe only vertical curtains, leaving the horizontal organization of clouds largely unconstrained.
Radiative transfer calculations based on such observations typically rely on the independent-column approximation, neglecting horizontal photon transport~\cite{ICA,TopofAtmosphereAlbedoBiasfromNeglectingThreeDimensionalCloudRadiativeEffects}.
Direct 3D observations remain limited to a few dedicated in situ campaigns and ground-based instruments, and no systematic observational record of 3D cloud fields is available.

The second limitation is temporal: similar cloud states can arise from different physical processes and evolutionary histories. Constraining the physical mechanisms driving cloud evolution and their representation in atmospheric models requires observations that capture the complete cloud life cycle, rather than observing isolated snapshots~\cite{blazopinions}.
Moreover, the cumulative radiative effect of a cloud depends on its entire life cycle, which remains poorly documented for many cloud regimes.
While active sensors aboard sun-synchronous satellites sample clouds at fixed local solar times, geostationary imagers provide frequent observations throughout the diurnal cycle, but lack direct access to their vertical structure.

\FloatBarrier
\section{Extended Related Work}
\label{sec:supp:related}
We report here approaches for 3D generation from limited observations, both generic and explored in other domains.

In computer vision, several approaches train generative models from incomplete observations.
Ambient Diffusion~\cite{ambient} learns generative models from corrupted images by introducing additional corruption during training, while Bai et al.~\citep{bai2024expectation} iteratively reconstruct complete samples to refine a diffusion model initialized on a small set of clean examples.
Neither approach directly applies to our setting: Ambient Diffusion's theoretical guarantees do not directly cover the highly structured observation masks formed by single vertical curtains, while Bai et al. would require complete 3D cloud fields for initialization, which are unavailable.
We instead learn to generate individual curtains and assemble them into 3D volumes at inference. MultiDiffusion~\cite{bar-tal_multidiffusion_2023} coordinates generation across overlapping image regions by combining their predictions at each denoising step. Our approach instead generates curtains sequentially, conditioning each on previously sampled values.

In fluid mechanics, Wang et al.~\cite{wang2026} reconstruct flow fields from sparse measurements using a flow-matching prior, but train on complete simulated fields rather than sparse supervision.

In materials science, SliceGAN~\cite{slicegan} and Phan et al.~\cite{phan_generating_microstructures} generate 3D microstructures using adversarial supervision on 2D slices, while Micro3Diff~\cite{lee_multi-plane_2024} applies a 2D diffusion prior across different planes.
These approaches rely on either observations from multiple orientations or 3D isotropy, which vertically structured clouds do not satisfy; CloudWeaver assumes only that, conditionally on the image, curtain statistics do not depend on their horizontal orientation (\cref{tab:orientation}).

In medical imaging, TPDM~\cite{lee_improving_2023} combines diffusion priors learned from perpendicular slices of complete 3D volumes.
These slice-based methods are therefore not adapted to our supervision setup, where each scene provides a single vertical curtain.

Finally, Sat3DGen~\cite{satdgen} and Sat2City v2~\cite{hua2026sat2cityv2} reconstruct urban 3D scenes from single satellite images, using street-level imagery and 3D meshes for supervision, respectively.
Unlike these approaches, CloudWeaver learns to generate image-conditioned 3D cloud fields from sparse vertical observations.

\FloatBarrier
\section{Method details}
\label{sec:supp:details}
\label{app:flow_matching}
We complement \cref{sec:method} with the architecture and training of the two networks, and how the known columns enter the generator.

\label{sec:supp:arch}
\paragraph{Conditioning network.}
$\phi^{\mathrm{cond}}$ outputs a feature map at the input resolution, so each of the $256\times256$ pixels gets its own feature vector, of depth $D=80$, and a track of any orientation reads its features directly from the pixels it crosses.
During training, the image is rotated by a random multiple of $90^\circ$ so that the features do not depend on the near-polar orientation of the training tracks (\cref{sec:supp:masks}).
On FDL the input has $17$ channels: the $11$ SEVIRI channels, min--max normalized, the satellite and solar zenith and azimuth angles, and the fraction of the year and of the day; on ICN, the $11$ channels standardized as in IceCloudNet, with the three visible and near-infrared channels masked at night.
The network is a U-Net with a ResNet-34 encoder (five stages, trained from scratch) and a decoder of $256$, $128$, $64$, $32$ and $32$ channels, with GroupNorm ($4$ groups) and reflection padding, for $24.5$\,M parameters.

\paragraph{Curtain generator.}
$\phi^{\mathrm{flow}}$ has no self-attention: each curtain position sees the top view only through cross-attention to the conditioning pixels $\cT_{\cM}$, and the along-track RoPE aligns the two, with the column index as position for the conditioning pixels and the centre of the pooled columns for the curtain features at each resolution.
Its input is the noisy curtain and one mask channel flagging the known columns (\cref{eq:overwrite}), all zero without context.
It is a U-Net on a curtain canvas wide enough for the longest track, $Z\times416$ on FDL ($Z=80$) and $Z\times360$ on ICN ($Z=64$); columns beyond a curtain's length are padding, masked in the attention and excluded from the loss. The observed training tracks are very slightly curved on the SEVIRI grid; at inference, we approximate tracks by straight lines.
It has four levels of $64$, $128$, $256$ and $256$ channels, each with two residual blocks followed by a cross-attention layer, and a middle block (residual, cross-attention, residual).
Each cross-attention layer adds a sinusoidal encoding of the height, uses $2$ heads with RoPE on $32$ channels per head (base $100$), and ends with a GEGLU feed-forward layer.
It has $37.6$\,M parameters, $62.1$\,M in total with the conditioning network, against $34.2$\,M for FDL, $14.4$\,M for ICN and $37.2$\,M (FDL) / $37.7$\,M (ICN) for CCIC.

\paragraph{Target space.}
The generator works in a log-normalized space mapped linearly to $[-1,1]$, and its outputs are mapped back to physical values, which are therefore non-negative.
On FDL, IWC is taken in $\log_{10}$ between $10^{-5}$ and $10\,\mathrm{g\,m^{-3}}$, with clear sky at the lower bound ($-1$).
On ICN, each variable $x$ is mapped to $\log_{10}(1+sx)/\log_{10}(1+sx_{\max})\in[0,1]$, with $s=10^{7}\,\mathrm{m^3\,kg^{-1}}$ and $x_{\max}=10^{-2}\,\mathrm{kg\,m^{-3}}$ for IWC, and $s=10^{-2}\,\mathrm{m^3}$ and $x_{\max}=10^{8}\,\mathrm{m^{-3}}$ for $N_{\mathrm{ice}}$ ($x_{\max}$ exceeds every training value); clear sky ($x=0$) thus maps to $0$, i.e.\ to $-1$ after the linear map, with no clipping.

\paragraph{Training.}
Both models are trained with Muon~\cite{jordan2024muon} on the hidden weight matrices and AdamW on the other parameters, learning rate $10^{-4}$ after a linear warmup, with weight decay (ICN: $0.01$, FDL: $0.1$; Muon parameters only), a scheduler (ICN: cosine annealing; FDL: step decay by $0.5$ on plateau, patience $5$) and no gradient clipping.
The batch is $32$ curtains ($16$ on each of $2$ AMD MI300A accelerated processing units, APUs), in bfloat16 mixed precision, with the noise scale and time distribution of \cref{sec:training}.
Half of the training curtains are inpainted: a fraction $p$ of the along-track columns, drawn uniformly at random, is given as clean context, with $p$ drawn from an exponential density $\propto e^{-p/\tau}$ truncated to $[0,1]$ (ICN: $\tau=0.5$, FDL: $\tau=0.2$).
We keep an exponential moving average of the weights (decay $0.9999$) and evaluate it, after $40$ epochs for both models ($21.0$\,h for FDL and $9.6$\,h for ICN on these $2$ APUs).

\FloatBarrier
\section{Experimental setup}
\label{sec:supp:experiments}
\subsection{Datasets and evaluation details}
\label{sec:supp:datasets}
The methods reviewed in Sec.~\ref{sec:related} of the main paper pair passive and active
observations (\cref{sec:supp:intro}) and target different cloud properties.
For the passive input, a few use MODIS on the polar-orbiting satellites TERRA and AQUA~\cite{leinonenReconstructionCloudVertical2019,qinResearchThreeDimensionalCloud2024}, but most
rely on geostationary imagers, such as SEVIRI aboard the MSG satellites or its equivalents
on Himawari and GOES~\cite{bruningArtificialIntelligenceAIderived2024,ccic,ermis2025global,girtsou3DCloudReconstruction2025a,jeggleIceCloudNet3DReconstruction2025,yangCNNBasedRetrieval3D2026,yangSGMAGNetBaselineModel2025,dejongCERBERUSThreeHeadedDecoder2026}, which image the same region every 10--15
minutes, effectively a video of the cloud field.
For the vertical target, the CloudSat radar and CALIPSO LiDAR of the A-Train
constellation remain the most robust source of curtains to date: some methods
use the raw CloudSat radar reflectivity $Z$, others the DARDAR or 2C-ICE
inversion products~\cite{inversemethods}
(\cref{sec:supp:inversion}).

We evaluate on two MSG-based datasets: FDL~\cite{ermis2025global}, the only publicly
available one, and ICN~\cite{jeggleIceCloudNet3DReconstruction2025}. Although they largely overlap, they differ
in two respects. First, \emph{scale}: FDL covers a longer period (2006--2020, against 2007--2012 for ICN, which
skips the year following the CloudSat battery failure of April 2011), and it also includes a
pretraining set. Second, \emph{targets}: FDL provides $Z$, effective radius
$r_e$ and IWC (2C-ICE), whereas ICN provides IWC and the ice crystal number concentration $N_{\mathrm{ice}}$ (DARDAR). 
Although FDL also includes Himawari and GOES observations,
we restrict our experiments to MSG to avoid introducing
additional sensor heterogeneity. As both datasets provide IWC estimates, we use IWC as our common
prediction target and additionally evaluate the more challenging ice crystal number concentration $N_{\mathrm{ice}}$ on ICN.
Table~\ref{tab:datasets} details both datasets.

\begin{table}[t]
    \caption{{\bf Datasets.}}
    \label{tab:datasets}
    \centering
    \footnotesize
\setlength{\tabcolsep}{4pt}
\begin{tabular}{>{\bfseries\RaggedRight}p{1.55cm} >{\RaggedRight}p{2.95cm} >{\RaggedRight}p{2.95cm}}
    \toprule[1pt]
    & \textbf{\textit{FDL}} & \textbf{\textit{ICN}} \\
    \midrule[0.5pt]
    \multicolumn{3}{l}{\scriptsize\textit{Input Modalities}} \\[0.2em]
    Raster
        & 8 IR + 3 VIS/NIR (MSG), sat.\ \& solar angles
        & 8 IR + 3 VIS/NIR (MSG) \\[0.3em]
    Metadata
        & Year/day fraction
        & \textit{ignored} \\
    \midrule[0.3pt]
    \multicolumn{3}{l}{\scriptsize\textit{Target}} \\[0.2em]
    Variables
        & IWC, $r_e$, $Z$
        & IWC, $N_{\mathrm{ice}}$ \\
    \midrule[0.3pt]
    \multicolumn{3}{l}{\scriptsize\textit{Spatial}} \\[0.2em]
    Resolution
        & ${\sim}3{\times}3{\times}0.24\,\text{km}$
        & ${\sim}3{\times}3{\times}0.24\,\text{km}$ \\[0.3em]
    Patch size
        & $256^2{\times}80\,\text{px}$
        & $256^2{\times}64\,\text{px}$ (55 scored) \\[0.3em]
    Coverage
        & $\pm 43^\circ$, 0--19\,km
        & $\pm 32^\circ$, 1.7--17\,km \\
    \midrule[0.3pt]
    \multicolumn{3}{l}{\scriptsize\textit{Temporal}} \\[0.2em]
    Train/val
        & 2006--2020, days 1--27
        & 2007--2009, 2011, 2012 \\[0.3em]
    Test
        & Days 28--31
        & 2010 \\
    \midrule[0.3pt]
    \multicolumn{3}{l}{\scriptsize\textit{Scale}} \\[0.2em]
    \# patches
        & 181{,}653
        & 89{,}068 \\[0.3em]
    \# pixels
        & $1.2{\times}10^{10}$
        & $5.8{\times}10^{9}$ \\[0.3em]
    \# pretrain
        & 50{,}000
        & 0 \\
    \bottomrule[1pt]
\end{tabular}

\end{table}

\paragraph{Evaluation protocol.}
As the baselines were originally developed for different datasets and targets, we adopt the following protocol.

\begin{itemize}
\item \textbf{Splits.}
We use the released temporal split for FDL (\cref{sec:setting}) and the original IceCloudNet train/test split for ICN ($68{,}416$ training, $1{,}000$ validation, and $19{,}652$ test patches).
All models are evaluated on the same test samples within each dataset.

\item \textbf{Baselines.}
We retrain baselines on datasets other than those for which they were originally developed, using the authors' implementations and default hyperparameters.
The FDL model is trained on ICN without its masked-autoencoder pretraining, as no corresponding pretraining set is provided.

\item \textbf{Inputs.}
All models use the same SEVIRI image channels within each dataset.
On FDL, CloudWeaver, CCIC and the FDL baseline also receive the satellite and solar angles and the time of year and day.
On ICN, no model uses metadata. IceCloudNet describes an optional metadata embedding, but it is absent from the released checkpoint.

\item \textbf{Targets.}
The FDL baseline jointly predicts radar reflectivity $Z$, effective radius $r_e$, and IWC.
CloudWeaver predicts IWC on FDL, and both IWC and ice crystal number concentration $N_{\mathrm{ice}}$ on ICN.

\item \textbf{Metrics.}
RMSE and CRPS are computed in physical units (mg\,m$^{-3}$ and $10^3\,\#\,\mathrm{m}^{-3}$) over all valid voxels of the observed curtains (on ICN, the $55$ levels above $3.8$\,km, as in IceCloudNet).
CloudWeaver's RMSE and CRPS use $10$ samples, with $200$ curtains per 3D reconstruction.
For CCIC, RMSE uses the posterior mean, and CRPS the predicted quantiles.
KID is computed over the test-set curtains (\cref{sec:supp:kid_mae}), on a single sample for CloudWeaver.
Standard errors and significance tests use a paired bootstrap over days ($p=0.01$).

\item \textbf{Cloud masks.}
A voxel is considered cloudy when its IWC is above the clear-sky value of the reference curtains.
The FDL model's blurry predictions rarely reach exactly clear sky, leading to poor metrics. For fairness, we instead threshold them at the $0.001$ quantile of the cloudy reference values: $1.47\times10^{-5}\,\mathrm{g\,m^{-3}}$ on FDL and $2.03\times10^{-5}\,\mathrm{g\,m^{-3}}$ on ICN.

\end{itemize}

\subsection{Robustness of KID to the feature encoder}
\label{sec:supp:kid_mae}

To our knowledge, there is no established measure of the 3D realism of clouds, as dense 3D observations are very rare.
Atmospheric scientists describe the vertical organization of clouds with hand-crafted proxies that can be computed on curtains, such as cloud length and thickness, inhomogeneity~\cite{hogan2003inhomogenity}, and vertical overlap~\cite{hogan2000overlap}; we report them in \cref{fig:phys_main} and \cref{sec:supp:phys}.
As each proxy captures only one predefined property, we also compare curtains in a learned feature space with KID. 

Our primary evaluation measures distributional realism using KID~\cite{binkowski_demystifying_2018} computed with ImageNet-pretrained Inception-v3 features~\cite{szegedy_rethinking_2016,heusel2018ganstrainedtimescaleupdate}.
While widely used for evaluating generated images, these features were not designed for atmospheric data.
We therefore investigate whether our conclusions hold with a domain-specific feature encoder.

\paragraph{Feature extraction.}
For the main evaluation (\cref{tab:results_main_full}), we use the 2048-dimensional pooled features of Inception-v3 (torch-fidelity implementation).
Each curtain is represented as a grayscale image of its log-normalized values, preserving the visibility of thin clouds and low concentrations.

Following~\cite{stein2023exposingflawsgenerativemodel}, we also use a domain-specific self-supervised (SSL) encoder: a masked autoencoder trained on the observed curtains of the FDL training set.
Each curtain is encoded in overlapping 240-column windows, with a stride of 120 columns, and its representation is obtained by averaging the resulting patch tokens.
\begin{table}[t]
\caption{\textbf{KID with two feature encoders.} FDL test set, IWC; KID ($\times10^{3}$) $\pm$ one day-bootstrap standard error. Lower is better.}
\label{tab:kid_mae}
\centering
\small
    \begin{tabular}{lcc}
        \toprule
        & Inception-v3 & SSL encoder \\
        \midrule
        FDL & \pmcolmath{\mathbf{0.00}}{0.00}{46.5}{0.6} & \pmcolmath{\mathbf{0.00}}{0.00}{5.19}{0.10} \\
        ICN & \pmcolmath{\mathbf{0.00}}{0.00}{29.4}{0.5} & \pmcolmath{\mathbf{0.00}}{0.00}{6.27}{0.11} \\
        CCIC & \pmcolmath{\mathbf{0.00}}{0.00}{26.1}{0.4} & \pmcolmath{\mathbf{0.00}}{0.00}{3.21}{0.06} \\
        \midrule
        CloudWeaver (O) & \pmcolmath{\mathbf{0.00}}{0.00}{0.95}{0.03} & \pmcolmath{\mathbf{0.00}}{0.00}{0.26}{0.02} \\
        CloudWeaver & \pmcolmath{\mathbf{0.00}}{0.00}{\mathbf{3.14}}{0.08} & \pmcolmath{\mathbf{0.00}}{0.00}{\mathbf{0.18}}{0.01} \\
        \bottomrule
    \end{tabular}
\end{table}

\paragraph{Results.}
\Cref{tab:kid_mae} shows that the choice of encoder does not change our main conclusion: CloudWeaver substantially outperforms all baselines, reducing KID by a factor of approximately $8$ with Inception and $18$ with the SSL encoder.
The ranking of the baselines changes, and with the SSL encoder full 3D reconstruction even scores slightly below oracle generation ($0.18$ against $0.26$).
We retain Inception-v3 for the primary evaluation, consistent with its widespread use for assessing generated satellite imagery~\cite{khanna2024diffusionsat}, while the results with the SSL encoder confirm that our gains extend to features learned from atmospheric observations. Inception-v3 is also used to evaluate the realism of the rendered top view.

\subsection{Satellite-view rendering}
\label{sec:supp:rendering}
\paragraph{Geometry.}
Each column of the reconstructed volume stands on its pixel's ground point on the ellipsoid, and level $l$ lies $240\,$m above level $l+1$.
Each pixel is seen along its own line of sight from the satellite. Neither renderer includes liquid clouds, which the model does not predict.
\begin{figure}[t]
\centering
\resizebox{0.975\columnwidth}{!}{\input{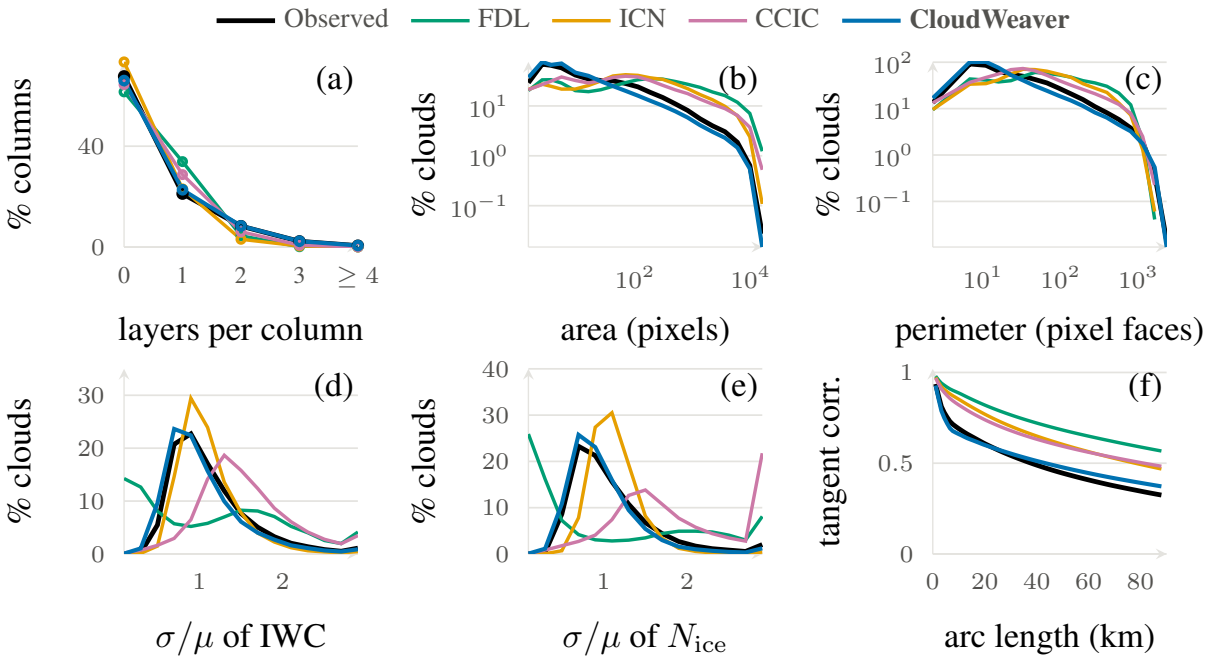}}
\caption{\textbf{Physical distributions of the curtains.} (a) Cloud layers per column, (b) cloud area, (c) cloud perimeter, (d, e) relative standard deviation $\sigma/\mu$ per cloud for IWC and $N_{\mathrm{ice}}$, (f) tangent autocorrelation of the cloud outlines: IceCloudNet test set.}
\label{fig:phys_dists}
\end{figure}

\paragraph{RTTOV, 6.2\,\textmu m.}
As illustrated in \cref{fig:qualitative}, low liquid clouds, which are not modelled by our method, are observed in many SEVIRI channels (here $0.6$, $0.8$ and $1.6\,\mu$m).
Comparing our reconstructions directly against these channels would therefore introduce a bias, as the resulting discrepancies would include high-frequency cloud structures that our method is not designed to reproduce.
The $6.2\,\mu$m water-vapour channel provides a more suitable alternative: at this wavelength, radiation emitted below about $500\,$hPa is absorbed by the water vapour above it, so the channel only sees the high ice clouds and not the liquid clouds and the surface beneath them.

\begin{figure}[t]
\centering
\resizebox{\columnwidth}{!}{\input{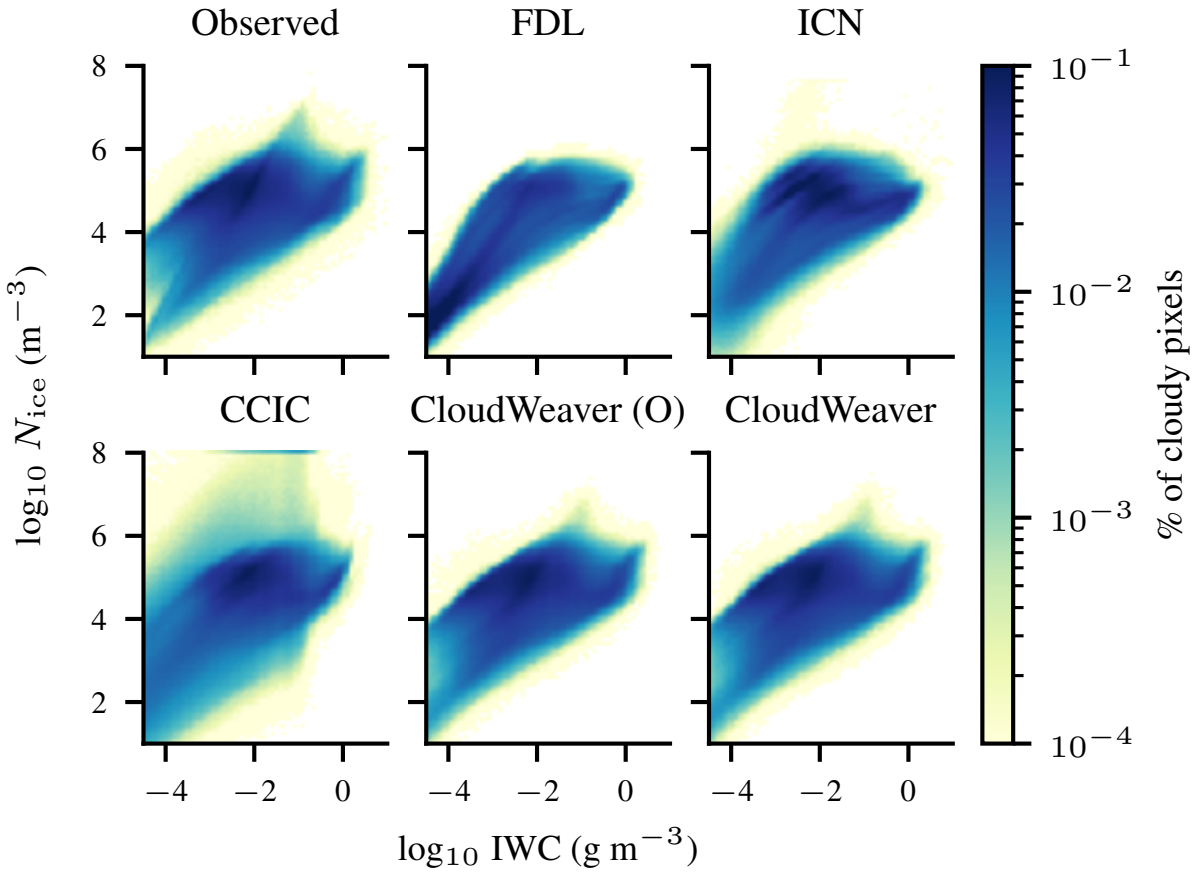}}
\caption{{\bf Joint distribution of IWC and $N_{\mathrm{ice}}$.} IceCloudNet test set, share of the cloudy pixels per bin (logarithmic colour), one panel per model.}
\label{fig:phys_joint_fine}
\end{figure}
We use RTTOV~13.2~\cite{saunders_update_2018,saunders_rttov-13_nodate} to simulate top-of-atmosphere brightness temperatures in MSG/SEVIRI's $6.2\,\mu$m channel. RTTOV is the state-of-the-art radiative transfer model developed and maintained by EUMETSAT, specifically designed for simulations of weather satellites such as MSG.
Atmospheric temperature and water-vapour profiles are taken from the hourly ERA5 analysis on its $37$ pressure levels~\cite{hersbach_era5_2020}, interpolated to the scan time of the tile and to each pixel, providing a well-calibrated estimate of the clear-sky radiance field~\cite{poli_radiance_2023}.
These fields are spatially smoother than the SEVIRI observations because of ERA5's coarse spatial resolution (approximately $0.25^\circ$, compared with SEVIRI's approximately $3\,$km sampling at nadir).
However, in clear-sky conditions, the $6.2\,\mu$m channel is naturally dominated by large-scale atmospheric structures, with relatively little high-frequency variability.
The reconstructed ice is added along each pixel's slanted line of sight, given to RTTOV as a plane-parallel profile at the pixel's satellite zenith angle on the $240\,$m levels of the volume, with the Baran ice optical properties (from IWC and temperature, no particle size), a cloud fraction of $1$ where IWC exceeds $10^{-5}\,\mathrm{g\,m^{-3}}$, and the Chou scaling for scattering~\cite{vidot_new_2015}.

\begin{figure}[t]
    \centering
    \colorlet{cNN}{cOurs}
\begin{tikzpicture}
\begin{axis}[
  width=\columnwidth-1.7cm, height=3.8cm, scale only axis, clip=false, axis lines=left,
  axis line style={draw=cgrid}, ymajorgrids, major grid style={draw=cgrid, line width=0.6pt},
  tick style={draw=none}, tick label style={font=\scriptsize, text=cgrey},
  label style={font=\small, text=cgrey}, xlabel near ticks, ylabel near ticks,
  ymin=40, ymax=120, xmin=-0.15, xmax=3.05, xtick={0,1,2,3},
  xticklabels={256 px,128 px,64 px,32 px}, xlabel={tile size (coarse to fine)},
  ylabel={KID $\times 10^3$ (lower is better)},
  legend style={at={(0.03,0.04)}, anchor=south west, draw=none, fill=none, font=\scriptsize, text=cgrey},
  legend cell align=left]
  \addplot[name path=uNN, draw=none, forget plot] coordinates {(0,93.695) (1,93.169) (2,73.823) (3,64.218)};
  \addplot[name path=lNN, draw=none, forget plot] coordinates {(0,92.300) (1,91.984) (2,72.795) (3,62.999)};
  \addplot[fill=cNN, fill opacity=0.15, draw=none, forget plot] fill between[of=uNN and lNN];
  \addplot[cNN, line width=1.2pt, mark=*, mark size=2.2pt, mark options={fill=cNN, draw=white, line width=0.5pt}]
    coordinates {(0,92.998) (1,92.576) (2,73.309) (3,63.609)};
  \addlegendentry{CloudWeaver}
  \addplot[name path=uICN, draw=none, forget plot] coordinates {(0,103.362) (1,104.200) (2,105.374) (3,110.281)};
  \addplot[name path=lICN, draw=none, forget plot] coordinates {(0,102.142) (1,102.876) (2,103.837) (3,108.234)};
  \addplot[fill=cICN, fill opacity=0.15, draw=none, forget plot] fill between[of=uICN and lICN];
  \addplot[cICN, line width=1.2pt, mark=triangle*, mark size=3.3pt, mark options={fill=cICN, draw=white, line width=0.5pt}]
    coordinates {(0,102.752) (1,103.538) (2,104.606) (3,109.257)};
  \addlegendentry{ICN}
\end{axis}
\end{tikzpicture}
    \caption{{\bf Render realism vs tile size.} KID of the 6.2\,\textmu m renders of CloudWeaver and ICN against the observed band, FDL test set; band: $\pm$ one day-bootstrap standard error. Lower is better.}
    \label{fig:render_kid_tile}
\end{figure}
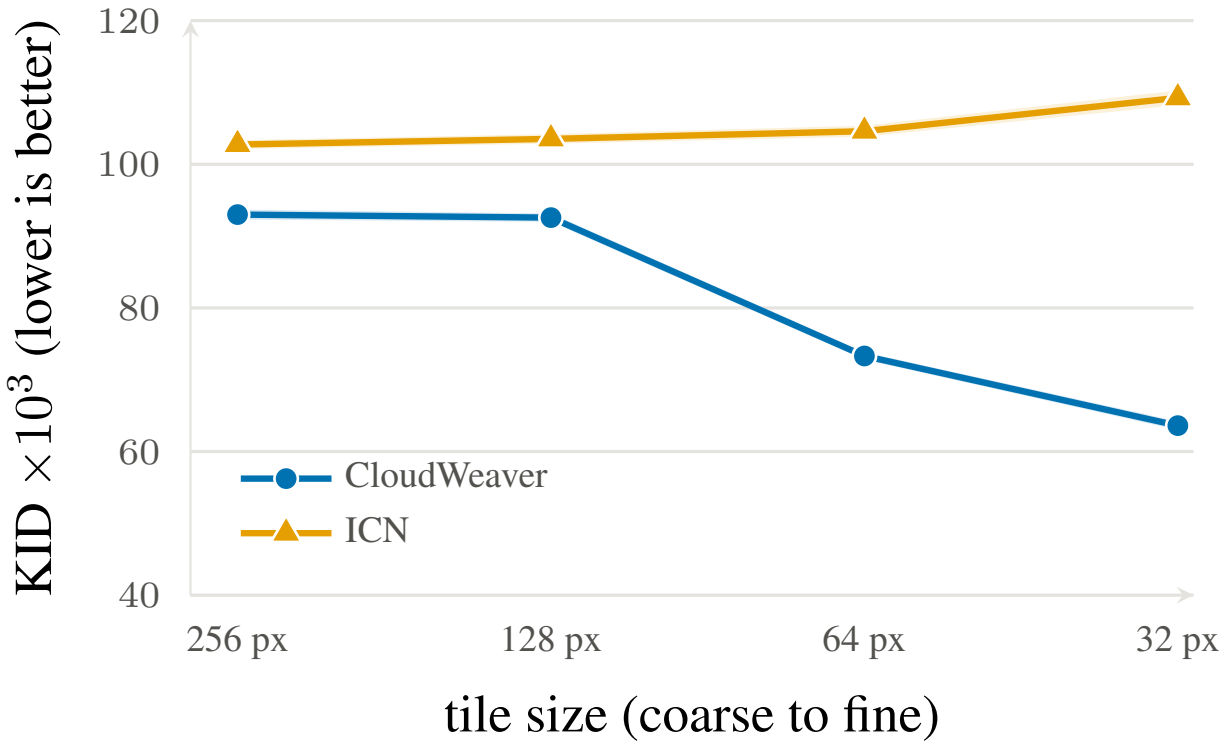

\paragraph{Render metrics.}
The rendered and observed brightness temperatures are mapped to a grey scale between $210$ and $250\,$K (cold is white).
p-KID uses the Inception encoder of \cref{sec:supp:kid_mae} and compares the features of $32\times32$-pixel tiles of the renders with those of the observations. %
In \cref{fig:render_kid_tile}, CloudWeaver outperforms ICN at tile sizes from $256$ down to $32$ pixels; the gap widens as the tiles shrink, since smaller tiles make p-KID focus on finer details.

\begin{table}[t]\centering\footnotesize\setlength{\tabcolsep}{4pt}
\caption{{\bf Device parameters.} $P_{\mathrm{TDP}}$, $P_{\mathrm{fixed}}$ in W. $\dagger$: measured; $\S$: documented by IDRIS~\cite{idris2023jeanzay} (Jean Zay) or CINES~\cite{cines2023adastra} (Adastra); $*$: assumed.}
\label{tab:co2_params}
\begin{tabular}{lrrrr}
\toprule
Device & $P_{\mathrm{TDP}}$ & $f$ & $P_{\mathrm{fixed}}$ & PUE \\
\midrule
H100 SXM (4)  & $700$ & $0.7^\dagger$ & $850^\S$     & $1.21^\S$ \\
A100 SXM (8)  & $400$ & $0.7^*$        & $700^\S$     & $1.21^\S$ \\
A100 PCIe (2) & $300$ & $0.7^*$        & $600^*$      & $1.5^*$   \\
L40 (2)       & $300$ & $0.7^*$        & $1{,}000^*$  & $1.10^\S$ \\
\APU{} (4)    & \multicolumn{3}{c}{$559$ per APU, all included$^\dagger$} & $1.10^\S$ \\
\bottomrule
\end{tabular}
\end{table}

\begin{table}[t]\centering\footnotesize\setlength{\tabcolsep}{2.5pt}
\caption{{\bf Compute footprint by device.} All CloudWeaver GPU jobs. Wh/GPU-h includes fixed power and PUE.}
\label{tab:co2_device}
\begin{tabular}{lrrrrrr}
\toprule
 & \multicolumn{2}{c}{Adastra} &
   \multicolumn{2}{c}{Jean Zay} &
   \multicolumn{1}{c}{Lab} &
   \multicolumn{1}{c}{Total} \\
\cmidrule(lr){2-3}\cmidrule(lr){4-5}\cmidrule(lr){6-6}\cmidrule(lr){7-7}
 & \APU{} & L40 & H100 & A100 & A100P & \\
\midrule
GPU-h                   & $1{,}323$ & $1{,}247$ & $2{,}087$ & $311$ & $60$ & $5{,}028$ \\
Wh / GPU-h              & $615$ & $781$ & $850$ & $445$ & $765$ & \multicolumn{1}{c}{--} \\
Energy (kWh)            & $814$ & $974$ & $1{,}774$ & $138$ & $46$ & $3{,}746$ \\
CO$_2$e (kg)            & $15.9$ & $19.1$ & $34.8$ & $2.7$ & $0.9$ & $73.4$ \\
\bottomrule
\end{tabular}
\end{table}
\paragraph{Mitsuba~3.}
The path-traced images of \cref{fig:qualitative} use Mitsuba~3~\cite{jakob2022mitsuba3} (volumetric path tracing with all scattering orders, one wavelength per band) at $0.6$, $0.8$ and $1.6\,\mu$m, combined into the natural-colour composite.
The ice extinction can be approximated as $\beta=3\,\mathrm{IWC}/(2\rho_{\mathrm{ice}}r_e)$, with a constant $r_e=30\,\mu$m, with a Henyey--Greenstein phase function ($g=0.8$, $0.84$ at $1.6\,\mu$m) and a single-scattering albedo of $0.99999$ ($0.94$ at $1.6\,\mu$m, where ice absorbs).
The sun is placed at its true position at the scan time of each row.
The ground is considered Lambertian, with an albedo taken from a clear-sky composite: for the same time of day on the $\pm1$ to $\pm10$ neighbouring days, we keep the clearest scenes and median them.
A $256\times256$ scene takes on average $34$ minutes per band on one NVIDIA RTX~5000 Ada GPU.

\subsection{Compute and carbon footprint}
\label{sec:supp:compute}

We estimate the compute footprint from Slurm accounting for all CloudWeaver jobs across three environments: Adastra at CINES (\APU{} and L40), Jean Zay at IDRIS (H100 and A100), and one lab server. For job $j$, using $n_j$ GPUs for $t_j$ hours, energy consumption is estimated as
\begin{equation}
E_j = t_j\,\mathrm{PUE}\,
\big[n_j f P_{\mathrm{TDP}} + s_j P_{\mathrm{fixed}}\big],
\quad s_j = \frac{n_j}{G_{\mathrm{node}}},
\end{equation}
where $f$ is the average GPU power draw as a fraction of TDP, $P_{\mathrm{TDP}}$ the GPU thermal design power, and $s_j$ the job's share of non-GPU node power $P_{\mathrm{fixed}}$. PUE accounts for facility overhead; $G_{\mathrm{node}}$ denotes the number of GPUs per node.
The corresponding carbon footprint is $\mathrm{CO_2e} = I_{\mathrm{grid}} \sum_j E_j$, where $I_{\mathrm{grid}}$ is the grid carbon intensity; we report electricity-related emissions only and do not include hardware manufacturing emissions.

We checked the estimates against power logs where they exist: $f=0.7$ is measured on the H100s (per-GPU power logs of our training runs) and assumed for the other GPUs, which have no power logs; the \APU{} energy is the node's measured energy counter.

In total, CloudWeaver used $5{,}028$ GPU-hours and $3.75$\,MWh, corresponding to approximately $73$\,kgCO$_2$e (\cref{tab:co2_device}).
Training took $2{,}057$ GPU-hours, including all exploratory and test runs, and inference $2{,}971$ GPU-hours, of which $2{,}579$ for 3D reconstruction.
Training the two final models took only $61$ GPU-hours: most of the compute went to exploration and 3D inference.

CPU-only jobs account for an additional $1.1$\,kgCO$_2$e ($6{,}821$ core-hours, $57$\,kWh, assuming $6$\,W per core).
TDP values are from vendor datasheets; the other device parameters are measured, documented by IDRIS for Jean Zay~\cite{idris2023jeanzay} and by CINES for Adastra~\cite{cines2023adastra}, or assumed (\cref{tab:co2_params}).

We use a grid intensity of $19.6$\,gCO$_2$e/kWh, corresponding to the 2025 value reported by the French grid operator RTE~\cite{rte2026bilan}.

\begin{figure*}[t]
\centering
\resizebox{\linewidth}{!}{\input{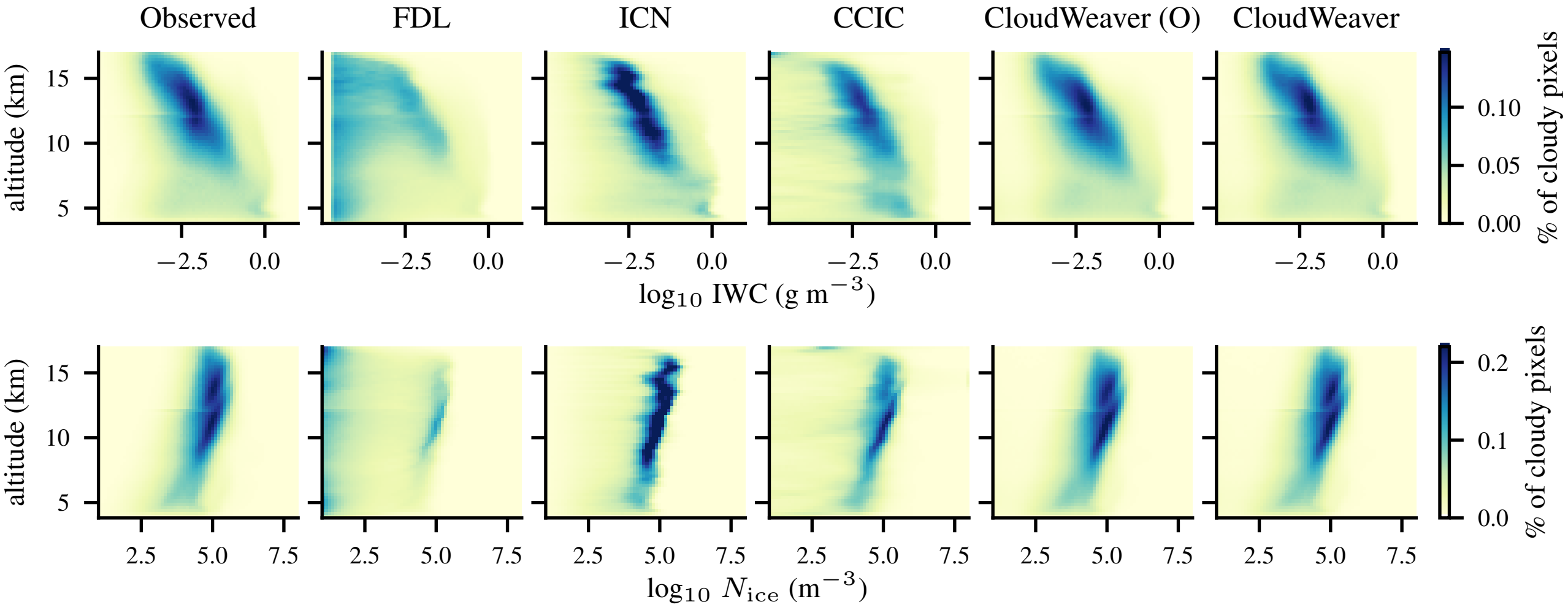}}
\caption{{\bf Altitude--value histograms.} IceCloudNet test set; for each altitude, the distribution of the in-cloud values: share of the cloudy pixels per altitude and value bin, for IWC (top) and $N_{\mathrm{ice}}$ (bottom). (O): oracle curtains.}
\label{fig:phys_cfad}
\end{figure*}

\section{Additional results}
\label{sec:supp:results}
\subsection{Distributional realism: physical statistics of the curtains}
\label{sec:supp:phys}
KID compares curtains in a learned feature space.
As a check that does not depend on any learned features, we compare the distributions of simple physical quantities of the generated curtains with those of the observed curtains, over the IceCloudNet test set.
We first detail the physical statistics of \cref{sec:results}, then introduce additional one- and two-dimensional ones, and finally summarise all these distributions with a distance between histograms.

\paragraph{Statistics of the main paper.}
A pixel is cloudy when its IWC is above the clear-sky floor (see \cref{sec:supp:datasets} for the FDL model), as for the cloud geometry of \cref{sec:results}, and a cloud is a 4-connected set of cloudy pixels of the curtain.
\Cref{fig:phys_main} shows the following statistics.
\begin{itemize}
\itemsep0.15em
\item \textbf{Cloud length and thickness:} the horizontal span and vertical extent of each cloud.
\item \textbf{Cloud area against perimeter:} the area of each cloud against its perimeter, the length of its border with clear sky inside the curtain.
\item \textbf{Border-pixel IWC:} the IWC of the cloudy pixels adjacent to clear sky, which is too low when cloud edges are diffuse.
\item \textbf{Inhomogeneity across scales:} the standard deviation divided by the mean ($\sigma/\mu$) of the IWC within windows of increasing width~\cite{hogan2003inhomogenity}.
\item \textbf{Overlap:} the overlap parameter $\alpha$ of Hogan and Illingworth~\cite{hogan2000overlap} between two altitude levels against their separation ($\alpha=1$: correlated layers, $\alpha=0$: independent ones).
\end{itemize}

\begin{figure}[t]
\centering
\includegraphics[width=0.88\columnwidth]{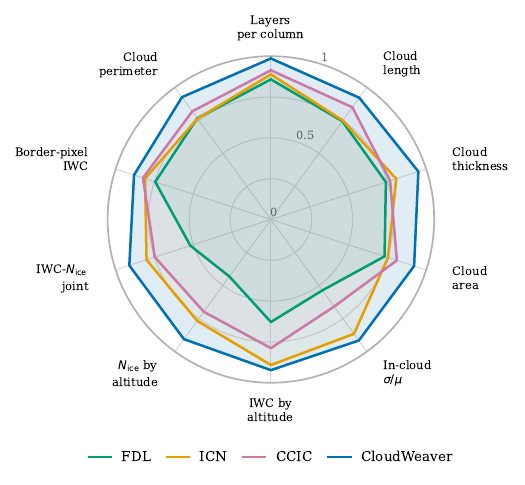}
\caption{{\bf Physical statistics as a radar chart.} IceCloudNet test set; one minus the Hellinger distance to the observed curtains, per statistic. Higher is better ($\uparrow$).}
\label{fig:phys_spider}
\end{figure}

\paragraph{Additional one-dimensional statistics.}
\Cref{fig:phys_dists} adds the following distributions.
\begin{itemize}
\itemsep0.15em
\item \textbf{Layers per column} (a): the number of separate cloudy layers in a column, each a vertically contiguous run of cloudy pixels separated from the others by clear sky.
\item \textbf{Cloud area and perimeter} (b, c): per cloud, its number of cloudy pixels (b) and of pixel faces bordering clear sky inside the curtain (c).
\item \textbf{In-cloud inhomogeneity} (d, e): $\sigma/\mu$ within each cloud, for IWC and $N_{\mathrm{ice}}$.
\item \textbf{Outline tangent autocorrelation} (f): how quickly a cloud outline changes direction, as the mean dot product of the unit tangents at two points $s\,$km apart along the same outline. Against $s$, it starts at $1$ and drops to $0$ faster for a ragged outline than for a smooth one.
Outlines are traced at the IWC floor with sub-pixel marching squares and resampled every $1.1\,$km; a curtain's own ends are not outlines.
\end{itemize}

\begin{figure}[t]
    \centering
    \resizebox{\columnwidth}{!}{\input{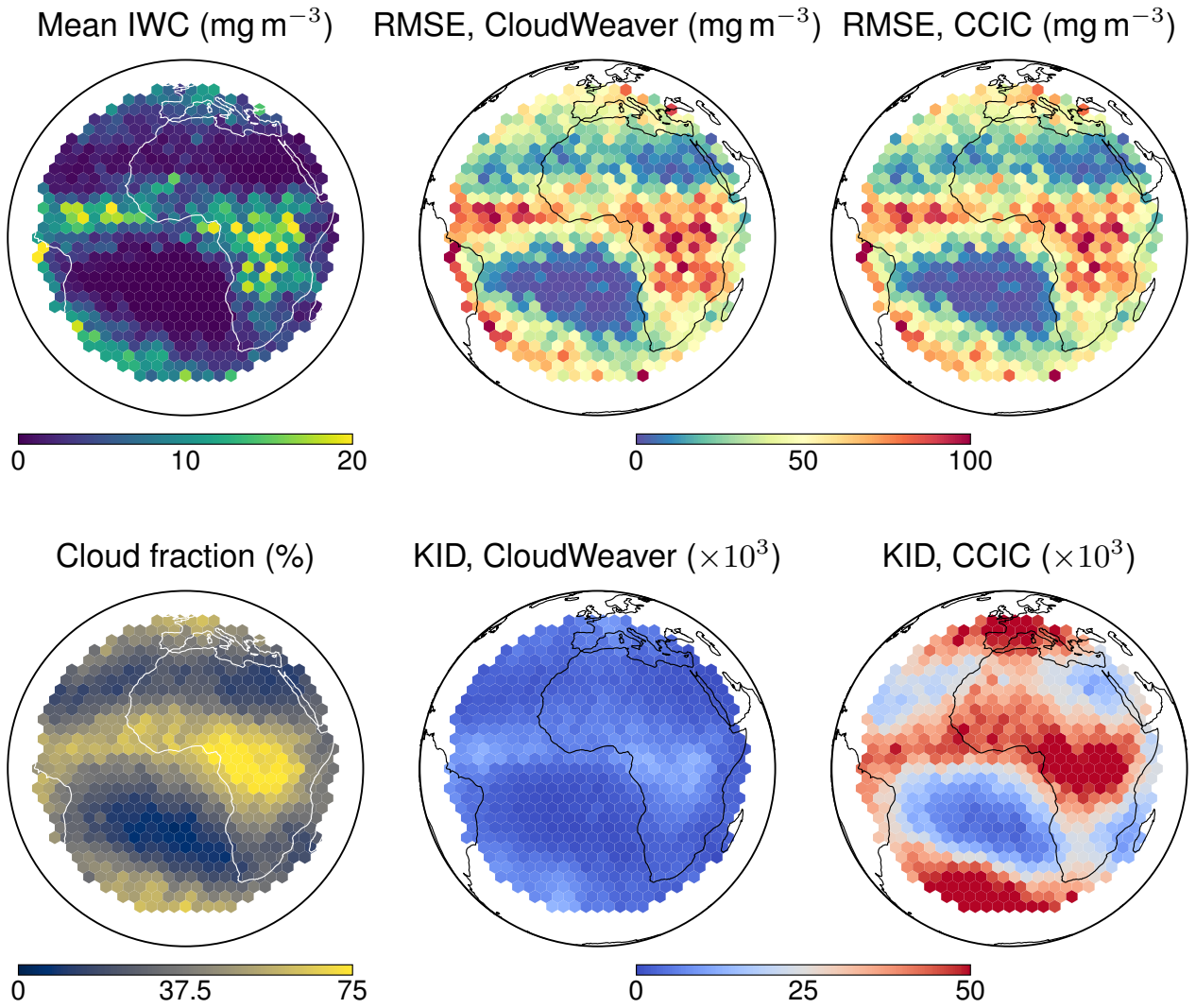}}
    \caption{{\bf Errors of the 3D reconstruction over the SEVIRI disk.} FDL test set, IWC, $200$\,km hexagons. Top: mean observed IWC and RMSE of the ensemble mean (mg\,m$^{-3}$) of CloudWeaver and CCIC. Bottom: cloud fraction (fraction of observed columns containing ice) and KID ($\times10^3$).}
    \label{fig:error_hex_map}
\end{figure}

\paragraph{Two-dimensional histograms.}
We also add two statistics that relate the predicted values to the altitude and to each other.
\begin{itemize}
\itemsep0.15em
\item \textbf{Altitude--value histograms} (\cref{fig:phys_cfad}): the share of the cloudy pixels per altitude and value bin, for IWC and $N_{\mathrm{ice}}$.
They show, for each altitude, how the in-cloud values are distributed. For $N_{\mathrm{ice}}$, the cloudy pixels are those above the floor of $N_{\mathrm{ice}}$ itself ($10\,\mathrm{m^{-3}}$).
\item \textbf{Joint IWC--$N_{\mathrm{ice}}$ histogram} (\cref{fig:phys_joint_fine}): the share of the cloudy pixels per bin of the ($\log_{10}$ IWC, $\log_{10} N_{\mathrm{ice}}$) plane, with bins of $0.05$ in $\log_{10}$ IWC and $0.06$ in $\log_{10} N_{\mathrm{ice}}$.
Since IWC is the total ice mass and $N_{\mathrm{ice}}$ the number of crystals, their ratio sets the mean crystal mass, and hence the size: this histogram tests whether the two predicted quantities are physically consistent with each other, not only individually realistic.
\end{itemize}

\paragraph{Hellinger distance.}
We score the statistics that can be written as histograms by their Hellinger distance to the observed ones, which measures how little the two histograms overlap:
\begin{equation}
H=\Big(\tfrac{1}{2}\sum_i\big(\sqrt{p_i}-\sqrt{q_i}\big)^2\Big)^{1/2},
\end{equation}
where $p_i$ and $q_i$ are the two histograms over the same bins, each normalised to sum to one: $H=0$ for identical distributions, $H=1$ for disjoint ones.
It applies unchanged to one- and two-dimensional histograms, as it compares them bin by bin and needs no ground distance between bins.
Quantities spanning several orders of magnitude are binned in $\log_{10}$.
Area against perimeter, inhomogeneity across scales, overlap, and tangent autocorrelation are curves rather than histograms, and are not scored.

\begin{figure}[t]
    \centering
    \resizebox{\linewidth}{!}{\input{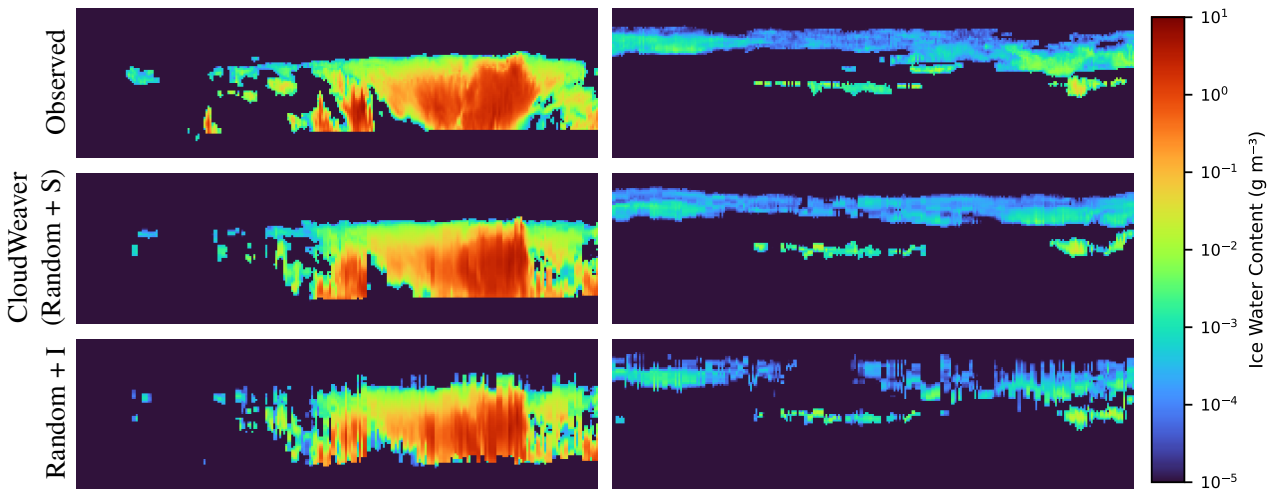}}
    \caption{{\bf Curtains of the sampling strategies.} Observed curtain (top) and curtains read back along the track from $200$-curtain volumes: ours (\emph{Random + S}) and \emph{Random + I}. A convective and a cirrus test scene; altitude 0--19\,km.}
    \label{fig:sampling_curtains}
\end{figure}

\paragraph{Results.}
\Cref{fig:phys_spider} shows $1-H$ for ten histograms, one per axis, so that the observed curtains sit on the outer rim ($1$); in-cloud $\sigma/\mu$ is that of IWC.
CloudWeaver is closer to the observations than every baseline on all ten.

\subsection{Pointwise accuracy}
\label{sec:supp:mae}
\Cref{tab:results_mae} complements \cref{tab:results_main_full} with the MAE over observed voxels. Unlike RMSE, MAE does not concentrate on the largest IWC values, and for a deterministic prediction it equals the CRPS.
For the probabilistic models we report two point estimates: the mean, as in \cref{tab:results_main_full} (ensemble mean of $10$ samples for CloudWeaver, posterior mean for CCIC), and the median (per-voxel median of the $10$ samples, posterior median).

The two estimates answer different scores: the point that minimises the expected absolute error of a predictive distribution is its median, and the one that minimises the expected squared error is its mean~\cite{gneiting_making_pointwise_forcast_2011}. The median is therefore the estimate to score with MAE, and the mean the one to score with RMSE.

\begin{table}[t]
    \caption{{\bf MAE of the mean and median point estimates.} Full test sets; $\pm$ one day-bootstrap standard error. Lower is better ($\downarrow$).}
    \label{tab:results_mae}
    \centering
    \resizebox{\linewidth}{!}{\begingroup
\setlength{\tabcolsep}{4pt}
\newcommand{\pmMaeI}[2]{\pmcol{\textbf{0.00}}{0.00}{#1}{#2}}
\newcommand{\pmMaeII}[2]{\pmcol{00.00}{0.00}{#1}{#2}}
\begin{tabular}{l ccc}
    \toprule[1pt]
    & \multicolumn{2}{c}{\shortstack{\textbf{IWC}\\($\mathrm{mg\,m^{-3}}$)}}
    & \shortstack{$\bm{N_{\mathrm{ice}}}$\\($10^3\,\#\,\mathrm{m^{-3}}$)}
    \\
    \cmidrule(lr){2-3}
    \cmidrule(lr){4-4}
    & \textit{FDL dataset} & \textit{ICN dataset} & \textit{ICN dataset}
    \\\midrule
    FDL                       & \pmMaeI{3.45}{0.07} & \pmMaeI{4.79}{0.13} & \pmMaeII{5.83}{0.12} \\
    ICN                       & \pmMaeI{\underline{3.37}}{0.07} & \pmMaeI{4.70}{0.13} & \pmMaeII{6.05}{0.12} \\
    \midrule
    CCIC, mean                & \pmMaeI{3.75}{0.07} & \pmMaeI{5.21}{0.14} & \pmMaeII{10.37}{0.20} \\
    CCIC, median              & \pmMaeI{\textbf{3.30}}{0.07} & \pmMaeI{\underline{4.62}}{0.13} & \pmMaeII{\underline{5.66}}{0.12} \\
    \midrule
    CloudWeaver, mean         & \pmMaeI{3.77}{0.08} & \pmMaeI{4.78}{0.13} & \pmMaeII{6.23}{0.12} \\
    CloudWeaver, median       & \pmMaeI{3.46}{0.07} & \pmMaeI{\textbf{4.39}}{0.12} & \pmMaeII{\textbf{5.54}}{0.12} \\
    \bottomrule[1pt]
\end{tabular}
\endgroup
}
\end{table}

\subsection{Geographical breakdown of the errors}
\label{sec:supp:breakdown}
\Cref{fig:error_hex_map} maps the errors of the 3D reconstruction over the SEVIRI disk in $200$\,km hexagons, drawn on the geostationary view so that they are regular on the page.
A curtain counts in every hexagon it crosses, and a hexagon is kept with at least $30$ curtains and $1{,}000$ observed columns.
The RMSE of the ensemble mean is pooled over the observed pixels of the hexagon. The KID is computed between all the observed and reconstructed curtains crossing the hexagon, and sampling noise puts a few hexagons just below $0$.
For both models, the RMSE follows the amount of ice (correlation $0.93$ with the hexagons' mean observed IWC), peaking in the ITCZ and over tropical convective regions, particularly central Africa, and the KID follows the cloud fraction (correlation $0.84$).
CloudWeaver and CCIC have similar RMSE across the disk (correlation $0.99$ between their hexagons, median ratio $1.01$), but CloudWeaver has the lower KID in every one of the $626$ hexagons (median $3.5$ against $30.1$, $\times10^3$).

\begin{figure}[t]
    \centering
    \resizebox{\linewidth}{!}{\input{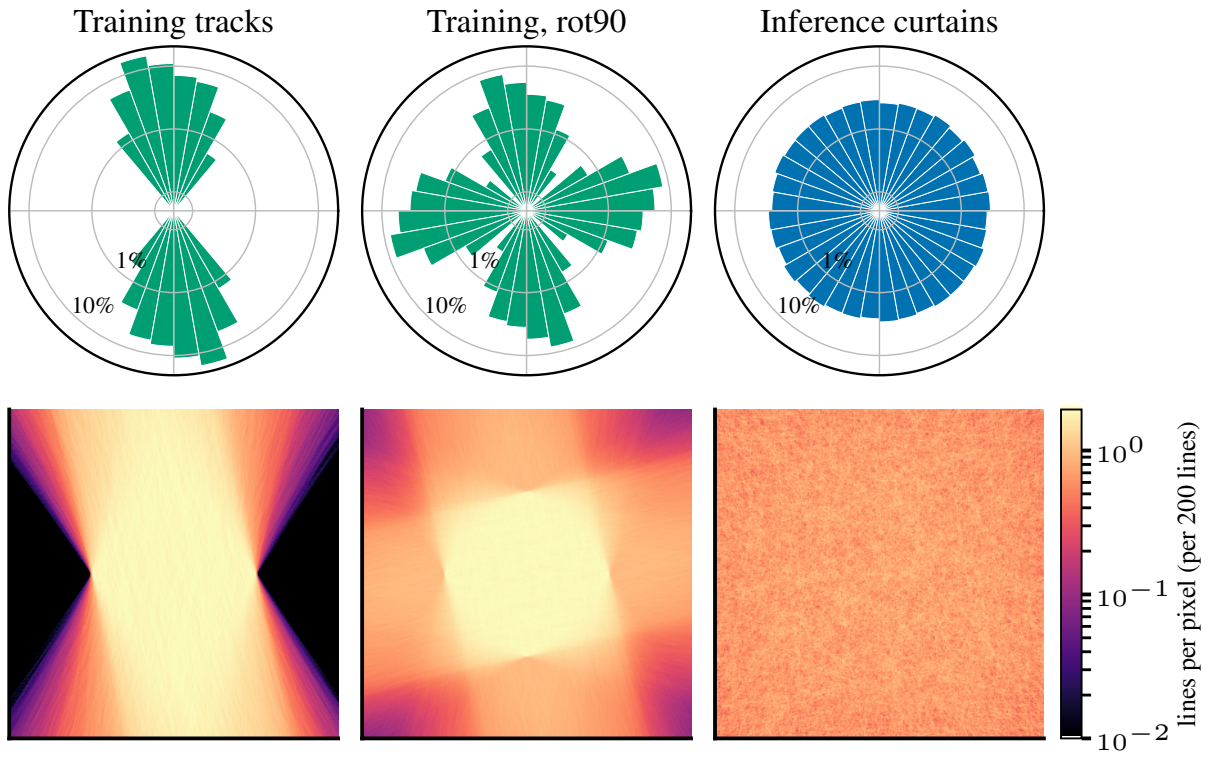}}
    \caption{{\bf Track orientation and position.} FDL training tracks, the same under the $90^\circ$ rotation augmentation, and test-time curtains of the sweep. Top: orientation (north up, logarithmic radius). Bottom: lines per pixel per $200$ lines (black: never crossed).}
    \label{fig:track_orientation}
\end{figure}
\section{Sequential volume assembly}
\label{sec:supp:assembly}

We examine two aspects of our 3D reconstruction procedure: how sequential conditioning improves consistency between generated curtains, and how the training conditions differ from those encountered during inference.

\subsection{Sequential generation and inpainting}
Generating each vertical curtain independently (\emph{Random + I} in \cref{tab:ablation}) can produce discontinuities such as abrupt changes in cloud boundaries and ice content (\cref{fig:sampling_curtains}).
Our sequential generation scheme avoids these artifacts by conditioning each new curtain on previously generated values at their intersections.
This reduces curtain KID from $10.7$ to $3.1$ ($\times10^{3}$, \cref{tab:ablation}).

This conditioning approach amounts to an inpainting problem: some columns are fixed by previous curtains, while the remaining columns must be generated conditionally on the top-view image.
RePaint~\cite{lugmayr2022repaint} addresses inpainting using a diffusion model not explicitly trained for this task, through repeated noising and denoising.
We instead train our generator directly for inpainting, as in GLIDE~\cite{pmlr-v162-glide}, using randomly selected columns as known context.
We examine below how these training conditions compare with those encountered during inference.

\subsection{Differences between training and inference}
\label{sec:supp:masks}
During training, the generator learns from observed satellite tracks with randomly selected columns provided as known context.
At inference, curtains are sampled at arbitrary positions and orientations, and their known columns correspond to intersections with previously generated curtains.
We investigate the impact of differences in track geometry and the distribution of known columns on the prediction.

\paragraph{Track orientation and position.}
CloudSat and CALIPSO follow near-polar orbits, so approximately $80\%$ of the FDL training tracks lie within $20^\circ$ of the north-south direction.
Moreover, the observed tracks are concentrated near the center of each image, leaving some regions rarely sampled (\cref{fig:track_orientation}, left).
In contrast, inference uses curtains with random orientations, each passing through one of the pixels furthest from all previous curtains, to cover the image more uniformly (\cref{fig:track_orientation}, right).
To reduce this mismatch, we augment training with random quarter-turn rotations of the image before the conditioning network, rotating the resulting features back to their original orientation (\cref{fig:track_orientation}, middle).

\begin{table}[t]
    \caption{{\bf Turning the scene.} FDL test set, IWC; image and track rotated together by quarter turns. RMSE of the ensemble mean, fair CRPS and KID ($\times10^3$) on $4$ members. As expected from the rotation augmentation, quarter turns leave the scores unchanged.}
    \label{tab:orientation}
    \centering
    \setlength{\tabcolsep}{4pt}
\begin{tabular}{l ccc}
\toprule
& RMSE & CRPS & KID\,$\times10^3$ \\
\midrule
Untouched & 46.90 & 2.44 & 0.95 \\
Rotated $90^\circ$ & 46.85 & 2.44 & 0.96 \\
Rotated $180^\circ$ & 46.93 & 2.44 & 0.94 \\
Rotated $270^\circ$ & 46.90 & 2.44 & 0.96 \\
\bottomrule
\end{tabular}

\end{table}

\begin{figure}[t]
    \centering
    \begin{tikzpicture}
\begin{axis}[
    width=\columnwidth-1.75cm, height=3.6cm, scale only axis, clip=false, xmin=0, xmax=400, ymin=0,
    tick label style={font=\scriptsize, text=cgrey}, label style={font=\small, text=cgrey},
    axis lines=left, axis line style={draw=cgrid}, tick style={draw=none},
    ymajorgrids, major grid style={draw=cgrid, line width=0.6pt}, xlabel near ticks, ylabel near ticks,
    xlabel={known columns per curtain}, ylabel={density (\% per column)},
    legend style={at={(0.98,0.98)}, anchor=north east, draw=none, fill=none, font=\scriptsize, text=cgrey},
    legend cell align=left,
]
    \addplot[cFDL, line width=1.2pt] coordinates {(0,1.703) (2,1.685) (4,1.635) (6,1.568) (8,1.496) (10,1.431) (12,1.374) (14,1.325) (16,1.282) (18,1.241) (20,1.201) (22,1.161) (24,1.121) (26,1.083) (28,1.046) (30,1.011) (32,0.9787) (34,0.9478) (36,0.918) (38,0.8888) (40,0.86) (42,0.8316) (44,0.8041) (46,0.778) (48,0.7536) (50,0.7307) (52,0.7088) (54,0.6873) (56,0.6657) (58,0.6441) (60,0.6225) (62,0.6014) (64,0.5809) (66,0.5611) (68,0.5417) (70,0.5226) (72,0.5039) (74,0.4857) (76,0.4682) (78,0.4518) (80,0.4366) (82,0.4225) (84,0.4095) (86,0.3971) (88,0.3849) (90,0.3727) (92,0.3604) (94,0.3478) (96,0.3354) (98,0.3234) (100,0.3123) (102,0.3021) (104,0.2924) (106,0.2829) (108,0.2732) (110,0.2635) (112,0.2537) (114,0.2442) (116,0.235) (118,0.2263) (120,0.2184) (122,0.2114) (124,0.2053) (126,0.1997) (128,0.1941) (130,0.1883) (132,0.1823) (134,0.1762) (136,0.1703) (138,0.1647) (140,0.1592) (142,0.1538) (144,0.1485) (146,0.1434) (148,0.1386) (150,0.1344) (152,0.1307) (154,0.1274) (156,0.1241) (158,0.1204) (160,0.1164) (162,0.112) (164,0.1075) (166,0.103) (168,0.09882) (170,0.09495) (172,0.09154) (174,0.08861) (176,0.08608) (178,0.08374) (180,0.08139) (182,0.07894) (184,0.07645) (186,0.0741) (188,0.07197) (190,0.07004) (192,0.06814) (194,0.06614) (196,0.06397) (198,0.06171) (200,0.05944) (202,0.05724) (204,0.05515) (206,0.05318) (208,0.05136) (210,0.0497) (212,0.04817) (214,0.0467) (216,0.04525) (218,0.0438) (220,0.04233) (222,0.04083) (224,0.03928) (226,0.03774) (228,0.03629) (230,0.035) (232,0.03384) (234,0.03275) (236,0.03166) (238,0.03058) (240,0.02956) (242,0.02861) (244,0.02774) (246,0.02693) (248,0.02619) (250,0.02553) (252,0.02496) (254,0.02442) (256,0.02382) (258,0.02306) (260,0.02211) (262,0.02104) (264,0.01995) (266,0.01896) (268,0.01813) (270,0.01743) (272,0.01681) (274,0.0162) (276,0.01553) (278,0.01476) (280,0.01386) (282,0.01286) (284,0.01179) (286,0.01075) (288,0.009806) (290,0.009) (292,0.008307) (294,0.007655) (296,0.006976) (298,0.006263) (300,0.005578) (302,0.005005) (304,0.004597) (306,0.00434) (308,0.004172) (310,0.004017) (312,0.003828) (314,0.003605) (316,0.003382) (318,0.003189) (320,0.003026) (322,0.002858) (324,0.002647) (326,0.002382) (328,0.002093) (330,0.001829) (332,0.001636) (334,0.001527) (336,0.001494) (338,0.001509) (340,0.001541) (342,0.001555) (344,0.001524) (346,0.001433) (348,0.001291) (350,0.001126) (352,0.0009755) (354,0.0008664) (356,0.0008033) (358,0.0007685) (360,0.0007359) (362,0.0006863) (364,0.0006155) (366,0.0005305) (368,0.0004418) (370,0.0003576) (372,0.0002828) (374,0.0002205) (376,0.000172) (378,0.0001368) (380,0.0001129) (382,9.665e-05) (384,8.353e-05) (386,6.989e-05) (388,5.432e-05) (390,3.801e-05) (392,2.349e-05) (394,1.267e-05) (396,5.931e-06) (398,2.399e-06) (400,8.372e-07)};
    \addlegendentry{training, $\tau=0.2$ (median 40)}
    \addplot[cOurs, line width=1.2pt] coordinates {(0,1.342) (2,1.324) (4,1.273) (6,1.203) (8,1.13) (10,1.064) (12,1.014) (14,0.9775) (16,0.9531) (18,0.9358) (20,0.9217) (22,0.9082) (24,0.8942) (26,0.8798) (28,0.8655) (30,0.852) (32,0.8397) (34,0.8287) (36,0.8187) (38,0.81) (40,0.8026) (42,0.7968) (44,0.7927) (46,0.7905) (48,0.7898) (50,0.7904) (52,0.7914) (54,0.7917) (56,0.7899) (58,0.7853) (60,0.7773) (62,0.7663) (64,0.7529) (66,0.738) (68,0.7226) (70,0.7081) (72,0.6954) (74,0.6855) (76,0.6785) (78,0.674) (80,0.6711) (82,0.669) (84,0.6671) (86,0.6653) (88,0.6636) (90,0.6618) (92,0.6596) (94,0.6563) (96,0.6517) (98,0.6456) (100,0.6382) (102,0.63) (104,0.6209) (106,0.6106) (108,0.5985) (110,0.5838) (112,0.5657) (114,0.5437) (116,0.5174) (118,0.4872) (120,0.4536) (122,0.4174) (124,0.3797) (126,0.3411) (128,0.3023) (130,0.2635) (132,0.2255) (134,0.189) (136,0.155) (138,0.1246) (140,0.09839) (142,0.07682) (144,0.05971) (146,0.04658) (148,0.0367) (150,0.0293) (152,0.02367) (154,0.01924) (156,0.01559) (158,0.01246) (160,0.009753) (162,0.007457) (164,0.005589) (166,0.004148) (168,0.003095) (170,0.002357) (172,0.001845) (174,0.001474) (176,0.001181) (178,0.0009242) (180,0.0006907) (182,0.0004837) (184,0.0003132) (186,0.0001856) (188,0.0001001) (190,4.893e-05) (192,2.16e-05) (194,8.599e-06) (196,3.083e-06) (198,9.945e-07) (200,2.885e-07) (202,7.524e-08) (204,1.763e-08) (206,3.713e-09) (208,7.025e-10) (210,1.194e-10) (212,1.823e-11) (214,2.5e-12) (216,3.08e-13) (218,3.408e-14) (220,3.387e-15) (222,3.024e-16) (224,2.424e-17) (226,1.746e-18) (228,1.129e-19) (230,6.562e-21) (232,3.424e-22) (234,1.605e-23) (236,6.757e-25) (238,2.555e-26) (240,8.677e-28) (242,2.647e-29) (244,7.253e-31) (246,1.785e-32) (248,3.945e-34) (250,7.833e-36) (252,1.397e-37) (254,2.237e-39) (256,3.218e-41) (258,4.158e-43) (260,4.826e-45) (262,5.03e-47) (264,4.71e-49) (266,3.96e-51) (268,2.991e-53) (270,2.029e-55) (272,1.237e-57) (274,6.767e-60) (276,3.327e-62) (278,1.469e-64) (280,5.825e-67) (282,2.075e-69) (284,6.637e-72) (286,1.907e-74) (288,4.922e-77) (290,1.141e-79) (292,2.376e-82) (294,4.443e-85) (296,7.463e-88) (298,1.126e-90) (300,1.526e-93) (302,1.857e-96) (304,2.03e-99) (306,1.993e-102) (308,1.758e-105) (310,1.393e-108) (312,9.908e-112) (314,6.331e-115) (316,3.634e-118) (318,1.873e-121) (320,8.675e-125) (322,3.608e-128) (324,1.348e-131) (326,4.522e-135) (328,1.363e-138) (330,3.689e-142) (332,8.967e-146) (334,1.958e-149) (336,3.841e-153) (338,6.766e-157) (340,1.07e-160) (342,1.521e-164) (344,1.942e-168) (346,2.226e-172) (348,2.293e-176) (350,2.12e-180) (352,1.762e-184) (354,1.314e-188) (356,8.809e-193) (358,5.303e-197) (360,2.867e-201) (362,1.392e-205) (364,6.072e-210) (366,2.379e-214) (368,8.371e-219) (370,2.646e-223) (372,7.51e-228) (374,1.915e-232) (376,4.385e-237) (378,9.02e-242) (380,1.666e-246) (382,2.765e-251) (384,4.121e-256) (386,5.517e-261) (388,6.634e-266) (390,7.164e-271) (392,6.949e-276) (394,6.054e-281) (396,4.738e-286) (398,3.33e-291) (400,2.102e-296)};
    \addlegendentry{inference, 200 curtains (median 54)}
\end{axis}
\end{tikzpicture}
    \caption{{\bf Known columns at training and test time.} Known columns per curtain: inpainted FDL training samples ($\tau=0.2$) and curtains of the $200$-curtain sweep ($50$ sweeps).}
    \label{fig:inpainting_masks}
\end{figure}
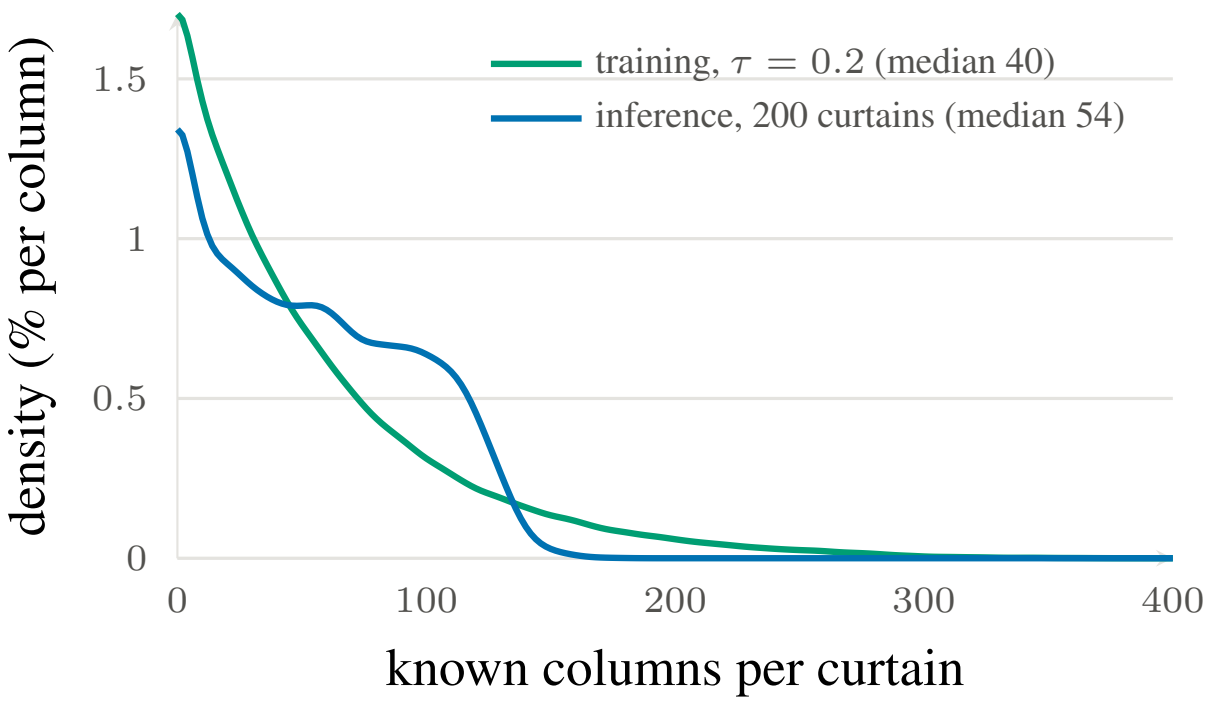

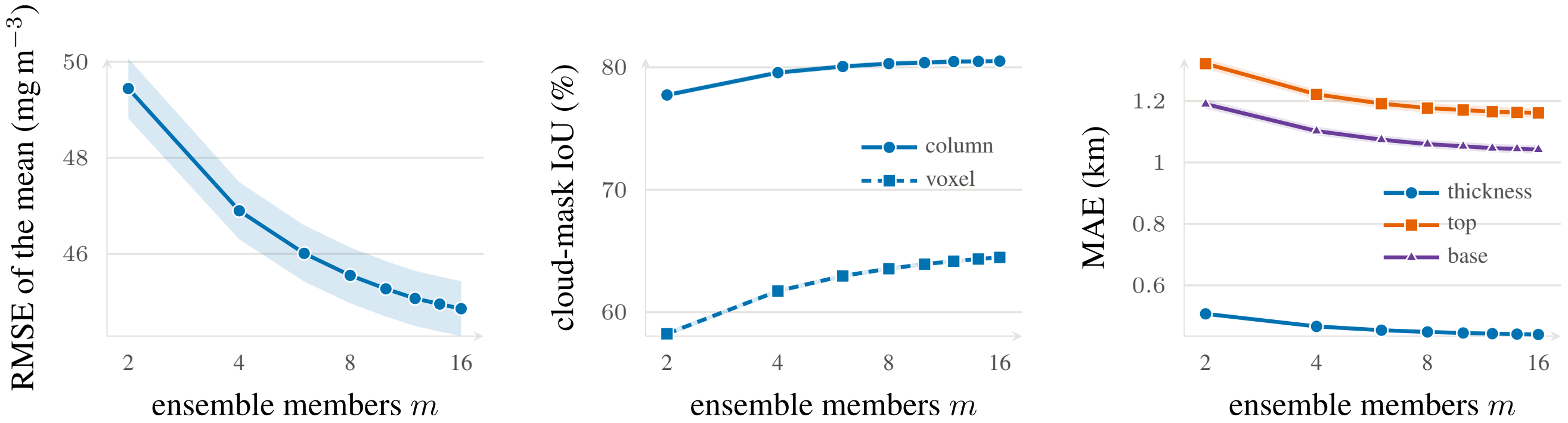
\begin{figure*}[t]
    \centering
    \resizebox{\linewidth}{!}{\begin{tikzpicture}
\begin{axis}[
    width=0.333\textwidth-1.75cm, height=3.0cm, scale only axis, clip=false,
    tick label style={font=\scriptsize, text=cgrey}, label style={font=\small, text=cgrey},
    axis lines=left, axis line style={draw=cgrid}, tick style={draw=none},
    ymajorgrids, major grid style={draw=cgrid, line width=0.6pt}, xlabel near ticks, ylabel near ticks,
    title style={font=\small, text=cgrey, yshift=-1ex},
    legend style={draw=none, fill=none, font=\scriptsize, text=cgrey}, legend cell align=left,
    xmin=1.75, xmax=18.4, xmode=log, log basis x=2, xtick={2,4,8,16}, xticklabels={2,4,8,16}, log ticks with fixed point,
    xlabel={ensemble members $m$}, ylabel={RMSE of the mean (mg\,m$^{-3}$)},
]
    \addplot[name path=u, draw=none, forget plot] coordinates { (2,50.067) (4,47.493) (6,46.597) (8,46.135) (10,45.851) (12,45.647) (14,45.529) (16,45.432)};
    \addplot[name path=l, draw=none, forget plot] coordinates { (2,48.817) (4,46.303) (6,45.425) (8,44.971) (10,44.695) (12,44.498) (14,44.383) (16,44.287)};
    \addplot[cOurs, fill opacity=0.15, draw=none, forget plot] fill between[of=u and l];
    \addplot[cOurs, line width=1.2pt, mark=*, mark size=2pt,
        mark options={solid, fill=cOurs, draw=white, line width=0.5pt}] coordinates { (2,49.442) (4,46.898) (6,46.011) (8,45.553) (10,45.273) (12,45.073) (14,44.956) (16,44.86)};
\end{axis}
\begin{axis}[
    width=0.333\textwidth-1.75cm, height=3.0cm, scale only axis, clip=false,
    tick label style={font=\scriptsize, text=cgrey}, label style={font=\small, text=cgrey},
    axis lines=left, axis line style={draw=cgrid}, tick style={draw=none},
    ymajorgrids, major grid style={draw=cgrid, line width=0.6pt}, xlabel near ticks, ylabel near ticks,
    title style={font=\small, text=cgrey, yshift=-1ex},
    legend style={draw=none, fill=none, font=\scriptsize, text=cgrey}, legend cell align=left,
    at={(1 * 0.333\textwidth,0cm)},
    xmin=1.75, xmax=18.4, xmode=log, log basis x=2, xtick={2,4,8,16}, xticklabels={2,4,8,16}, log ticks with fixed point,
    xlabel={ensemble members $m$}, ylabel={cloud-mask IoU (\%)},
    legend style={at={(0.97,0.62)}, anchor=east},
]
    \addplot[name path=u, draw=none, forget plot] coordinates { (2,77.962) (4,79.785) (6,80.287) (8,80.518) (10,80.599) (12,80.688) (14,80.703) (16,80.722)};
    \addplot[name path=l, draw=none, forget plot] coordinates { (2,77.522) (4,79.354) (6,79.856) (8,80.092) (10,80.169) (12,80.258) (14,80.273) (16,80.294)};
    \addplot[cOurs, fill opacity=0.15, draw=none, forget plot] fill between[of=u and l];
    \addplot[cOurs, line width=1.2pt, mark=*, mark size=2pt,
        mark options={solid, fill=cOurs, draw=white, line width=0.5pt}] coordinates { (2,77.742) (4,79.569) (6,80.071) (8,80.305) (10,80.384) (12,80.473) (14,80.488) (16,80.508)};
    \addlegendentry{column}
    \addplot[name path=u, draw=none, forget plot] coordinates { (2,58.424) (4,61.916) (6,63.146) (8,63.735) (10,64.105) (12,64.346) (14,64.522) (16,64.655)};
    \addplot[name path=l, draw=none, forget plot] coordinates { (2,58.034) (4,61.537) (6,62.773) (8,63.365) (10,63.736) (12,63.979) (14,64.157) (16,64.29)};
    \addplot[cOurs, fill opacity=0.15, draw=none, forget plot] fill between[of=u and l];
    \addplot[cOurs, line width=1.2pt, densely dashed, mark=square*, mark size=2pt,
        mark options={solid, fill=cOurs, draw=white, line width=0.5pt}] coordinates { (2,58.229) (4,61.726) (6,62.959) (8,63.55) (10,63.921) (12,64.162) (14,64.34) (16,64.472)};
    \addlegendentry{voxel}
\end{axis}
\begin{axis}[
    width=0.333\textwidth-1.75cm, height=3.0cm, scale only axis, clip=false,
    tick label style={font=\scriptsize, text=cgrey}, label style={font=\small, text=cgrey},
    axis lines=left, axis line style={draw=cgrid}, tick style={draw=none},
    ymajorgrids, major grid style={draw=cgrid, line width=0.6pt}, xlabel near ticks, ylabel near ticks,
    title style={font=\small, text=cgrey, yshift=-1ex},
    legend style={draw=none, fill=none, font=\scriptsize, text=cgrey}, legend cell align=left,
    at={(2 * 0.333\textwidth,0cm)},
    xmin=1.75, xmax=18.4, xmode=log, log basis x=2, xtick={2,4,8,16}, xticklabels={2,4,8,16}, log ticks with fixed point,
    xlabel={ensemble members $m$}, ylabel={MAE (km)},
    legend style={at={(0.97,0.40)}, anchor=east},
]
    \addplot[name path=u, draw=none, forget plot] coordinates { (2,0.5137) (4,0.47206) (6,0.45956) (8,0.45385) (10,0.45035) (12,0.44825) (14,0.44663) (16,0.44546)};
    \addplot[name path=l, draw=none, forget plot] coordinates { (2,0.50048) (4,0.46008) (6,0.44792) (8,0.44237) (10,0.439) (12,0.43692) (14,0.43537) (16,0.43424)};
    \addplot[cOurs, fill opacity=0.15, draw=none, forget plot] fill between[of=u and l];
    \addplot[cOurs, line width=1.2pt, mark=*, mark size=2pt,
        mark options={solid, fill=cOurs, draw=white, line width=0.5pt}] coordinates { (2,0.50709) (4,0.46607) (6,0.45374) (8,0.44811) (10,0.44467) (12,0.44258) (14,0.441) (16,0.43985)};
    \addlegendentry{thickness}
    \addplot[name path=u, draw=none, forget plot] coordinates { (2,1.3388) (4,1.2377) (6,1.2074) (8,1.1928) (10,1.1867) (12,1.1808) (14,1.1789) (16,1.1771)};
    \addplot[name path=l, draw=none, forget plot] coordinates { (2,1.3054) (4,1.2062) (6,1.1763) (8,1.162) (10,1.1556) (12,1.1498) (14,1.1477) (16,1.1459)};
    \addplot[cmae, fill opacity=0.15, draw=none, forget plot] fill between[of=u and l];
    \addplot[cmae, line width=1.2pt, mark=square*, mark size=2pt,
        mark options={solid, fill=cmae, draw=white, line width=0.5pt}] coordinates { (2,1.3221) (4,1.222) (6,1.1919) (8,1.1774) (10,1.1711) (12,1.1653) (14,1.1633) (16,1.1615)};
    \addlegendentry{top}
    \addplot[name path=u, draw=none, forget plot] coordinates { (2,1.2052) (4,1.1165) (6,1.0883) (8,1.0735) (10,1.0667) (12,1.0605) (14,1.0582) (16,1.0562)};
    \addplot[name path=l, draw=none, forget plot] coordinates { (2,1.1756) (4,1.0886) (6,1.0608) (8,1.0464) (10,1.0393) (12,1.0331) (14,1.0307) (16,1.0287)};
    \addplot[cinception, fill opacity=0.15, draw=none, forget plot] fill between[of=u and l];
    \addplot[cinception, line width=1.2pt, mark=triangle*, mark size=2pt,
        mark options={solid, fill=cinception, draw=white, line width=0.5pt}] coordinates { (2,1.1904) (4,1.1025) (6,1.0745) (8,1.06) (10,1.053) (12,1.0468) (14,1.0444) (16,1.0424)};
    \addlegendentry{base}
\end{axis}
\end{tikzpicture}}
    \caption{{\bf Ensemble size.} Oracle curtains, FDL test set, vs number of members $m$: RMSE of the $m$-member mean (left), cloud-mask IoU (middle), and MAE of thickness, top and base height of the majority-vote mask (right). Bands: $\pm$ one day-bootstrap standard error.}
    \label{fig:ens_size}
\end{figure*}

\paragraph{Robustness to track orientation.}
Because reference curtains are available only along the observed satellite tracks, we cannot directly evaluate arbitrary orientations.
However, rotating an image and its reference track together preserves the ground truth while changing the track orientation relative to the image grid.
On the full FDL test set, quarter-turn rotations change the RMSE by at most $0.1\%$, with negligible differences in CRPS and KID (\cref{tab:orientation}).
This indicates robustness to these rotations, although diagonal orientations remain less represented during training.

\paragraph{Inpainting ratio.}
During training, half of the curtains are used for inpainting.
For these samples, a random fraction $p$ of columns are fixed to the value of the ground truth, with $p$ drawn from a truncated exponential distribution proportional to $e^{-p/\tau}$ on $[0,1]$.
With $\tau=0.2$ on FDL, approximately $20\%$ of the columns are known on average.

At inference, known columns correspond to intersections with earlier curtains, and their number generally increases as reconstruction progresses.
The resulting distribution overlaps substantially with that seen during training, with a median of $54$ known columns per curtain, compared with $40$ during training (\cref{fig:inpainting_masks}).
However, the exact spatial arrangement of these columns may differ, and inference conditions on previously generated rather than reference values.

\section{Inference parameters}
\label{sec:supp:tuning}
Three parameters control the quality and computational cost of CloudWeaver: the number of ensemble members $m$, Euler steps per curtain $N_{\mathrm{s}}$, and sampled curtains per volume $N_{\mathrm{c}}$.
Each volume requires one forward pass through $\phi^{\mathrm{cond}}$ and $N_{\mathrm{c}}N_{\mathrm{s}}$ passes through $\phi^{\mathrm{flow}}$, with the total cost scaling linearly with $m$.

We selected $m=10$ and $N_{\mathrm{c}}=200$ based on diminishing returns in validation performance, and $N_{\mathrm{s}}=10$ as a compromise between generative realism and computational cost. We further assess the sensitivity to these choices on the FDL test set. We evaluate ensemble size and Euler steps by generating curtains directly along the reference tracks, isolating their effects from errors introduced by 3D assembly.
The number of curtains is evaluated on complete reconstructed volumes.
Unless stated otherwise, we use the settings of the main paper ($m=10$, $N_{\mathrm{s}}=10$, $N_{\mathrm{c}}=200$), which provide a practical balance between reconstruction quality and inference cost.
\subsection{Ensemble size}
\label{sec:supp:ens_size}
\Cref{fig:ens_size} scores ensembles of $m$ predicted curtains generated with CloudWeaver (O) with even $m$ from $2$ to $16$.
The RMSE of the ensemble mean drops quickly up to $8$ members and changes by less than $1\%$ beyond $10$, the size used in \cref{tab:results_main_full}.
The fair CRPS (\cref{sec:setting}, not shown) is unbiased in the ensemble size and is therefore flat from $2$ members on ($2.44$ at $m=2$, $2.43\,\mathrm{mg\,m^{-3}}$ at $m=16$). The cloud geometry of the majority-vote mask improves with $m$ and levels off at about $10$ members, where it matches the oracle row of \cref{tab:results_geometry}.
The majority is strict, so with an even number of members a tie counts as clear sky; odd and even $m$ therefore give slightly different masks, and we only show even $m$.

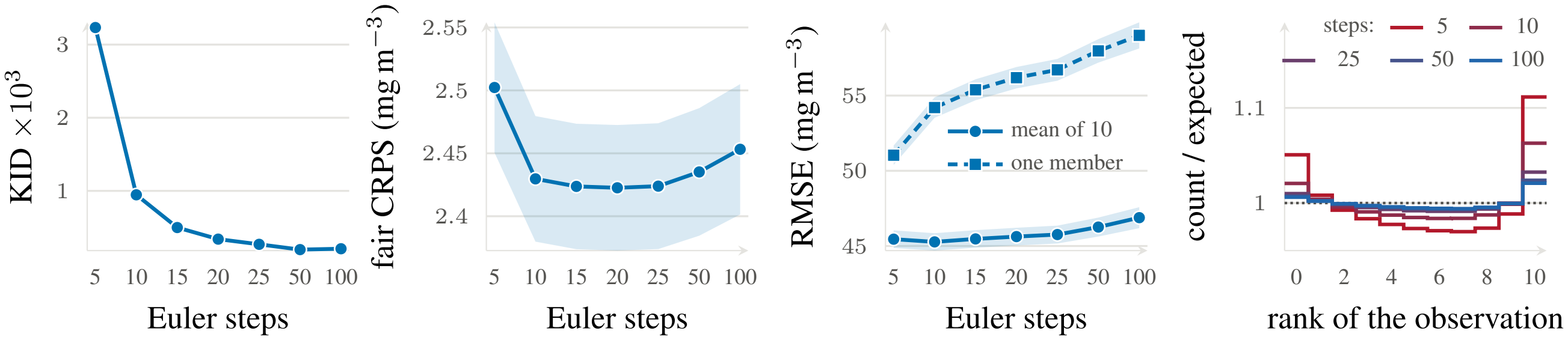
\begin{figure*}[t]
    \centering
    \resizebox{\linewidth}{!}{\begin{tikzpicture}
\begin{axis}[
    width=0.25\textwidth-1.5cm, height=2.5cm, scale only axis, clip=false,
    tick label style={font=\scriptsize, text=cgrey}, label style={font=\small, text=cgrey},
    axis lines=left, axis line style={draw=cgrid}, tick style={draw=none},
    ymajorgrids, major grid style={draw=cgrid, line width=0.6pt}, xlabel near ticks, ylabel near ticks,
    title style={font=\small, text=cgrey, yshift=-1ex},
    legend style={draw=none, fill=none, font=\scriptsize, text=cgrey}, legend cell align=left,
    at={(0,0)},
    xmin=-0.2, xmax=6.2, xtick={0,1,2,3,4,5,6}, xticklabels={5,10,15,20,25,50,100}, xlabel={Euler steps},
    ylabel={KID $\times 10^3$},
]
    \addplot[name path=u, draw=none, forget plot] coordinates {(0,3.3047) (1,0.97626) (2,0.51998) (3,0.3579) (4,0.28525) (5,0.21066) (6,0.22269)};
    \addplot[name path=l, draw=none, forget plot] coordinates {(0,3.1614) (1,0.9163) (2,0.47745) (3,0.3227) (4,0.25352) (5,0.18373) (6,0.19511)};
    \addplot[cOurs, fill opacity=0.15, draw=none, forget plot] fill between[of=u and l];
    \addplot[cOurs, line width=1.2pt, mark=*, mark size=2pt,
        mark options={solid, fill=cOurs, draw=white, line width=0.5pt}] coordinates {(0,3.233) (1,0.94628) (2,0.49871) (3,0.3403) (4,0.26938) (5,0.19719) (6,0.2089)};
\end{axis}
\begin{axis}[
    width=0.25\textwidth-1.5cm, height=2.5cm, scale only axis, clip=false,
    tick label style={font=\scriptsize, text=cgrey}, label style={font=\small, text=cgrey},
    axis lines=left, axis line style={draw=cgrid}, tick style={draw=none},
    ymajorgrids, major grid style={draw=cgrid, line width=0.6pt}, xlabel near ticks, ylabel near ticks,
    title style={font=\small, text=cgrey, yshift=-1ex},
    legend style={draw=none, fill=none, font=\scriptsize, text=cgrey}, legend cell align=left,
    at={(1 * 0.25\textwidth,0cm)},
    xmin=-0.2, xmax=6.2, xtick={0,1,2,3,4,5,6}, xticklabels={5,10,15,20,25,50,100}, xlabel={Euler steps},
    ylabel={fair CRPS (mg\,m$^{-3}$)},
]
    \addplot[name path=u, draw=none, forget plot] coordinates {(0,2.5541) (1,2.4796) (2,2.4735) (3,2.4725) (4,2.4739) (5,2.4859) (6,2.505)};
    \addplot[name path=l, draw=none, forget plot] coordinates {(0,2.4505) (1,2.3798) (2,2.3738) (3,2.3727) (4,2.3739) (5,2.3845) (6,2.4014)};
    \addplot[cOurs, fill opacity=0.15, draw=none, forget plot] fill between[of=u and l];
    \addplot[cOurs, line width=1.2pt, mark=*, mark size=2pt,
        mark options={solid, fill=cOurs, draw=white, line width=0.5pt}] coordinates {(0,2.5023) (1,2.4297) (2,2.4237) (3,2.4226) (4,2.4239) (5,2.4352) (6,2.4532)};
\end{axis}
\begin{axis}[
    width=0.25\textwidth-1.5cm, height=2.5cm, scale only axis, clip=false,
    tick label style={font=\scriptsize, text=cgrey}, label style={font=\small, text=cgrey},
    axis lines=left, axis line style={draw=cgrid}, tick style={draw=none},
    ymajorgrids, major grid style={draw=cgrid, line width=0.6pt}, xlabel near ticks, ylabel near ticks,
    title style={font=\small, text=cgrey, yshift=-1ex},
    legend style={draw=none, fill=none, font=\scriptsize, text=cgrey}, legend cell align=left,
    at={(2 * 0.25\textwidth,0cm)},
    xmin=-0.2, xmax=6.2, xtick={0,1,2,3,4,5,6}, xticklabels={5,10,15,20,25,50,100}, xlabel={Euler steps},
    ylabel={RMSE (mg\,m$^{-3}$)},
    legend style={at={(0.97,0.45)}, anchor=east},
]
    \addplot[name path=u, draw=none, forget plot] coordinates {(0,46.04) (1,45.851) (2,46.054) (3,46.213) (4,46.355) (5,46.89) (6,47.582)};
    \addplot[name path=l, draw=none, forget plot] coordinates {(0,44.867) (1,44.695) (2,44.888) (3,45.037) (4,45.166) (5,45.628) (6,46.186)};
    \addplot[cOurs, fill opacity=0.15, draw=none, forget plot] fill between[of=u and l];
    \addplot[cOurs, line width=1.2pt, mark=*, mark size=2pt,
        mark options={solid, fill=cOurs, draw=white, line width=0.5pt}] coordinates {(0,45.454) (1,45.273) (2,45.471) (3,45.625) (4,45.761) (5,46.259) (6,46.884)};
    \addlegendentry{mean of 10}
    \addplot[name path=u, draw=none, forget plot] coordinates {(0,51.683) (1,54.882) (2,56.083) (3,56.9) (4,57.437) (5,58.752) (6,59.871)};
    \addplot[name path=l, draw=none, forget plot] coordinates {(0,50.387) (1,53.522) (2,54.688) (3,55.476) (4,55.987) (5,57.19) (6,58.133)};
    \addplot[cOurs, fill opacity=0.15, draw=none, forget plot] fill between[of=u and l];
    \addplot[cOurs, line width=1.2pt, densely dashed, mark=square*, mark size=2pt,
        mark options={solid, fill=cOurs, draw=white, line width=0.5pt}] coordinates {(0,51.035) (1,54.202) (2,55.386) (3,56.188) (4,56.712) (5,57.971) (6,59.002)};
    \addlegendentry{one member}
\end{axis}
\begin{axis}[
    width=0.25\textwidth-1.5cm, height=2.5cm, at={(3 * 0.25\textwidth,0cm)}, scale only axis, clip=true,
    xmin=0, xmax=11, ymin=0.95, ymax=1.19, xtick={0.5,2.5,...,10.5}, xticklabels={0,2,4,6,8,10},
    tick label style={font=\scriptsize, text=cgrey}, label style={font=\small, text=cgrey},
    axis lines=left, axis line style={draw=cgrid}, tick style={draw=none},
    ymajorgrids, major grid style={draw=cgrid, line width=0.6pt}, xlabel near ticks, ylabel near ticks,
    xlabel={rank of the observation}, ylabel={count / expected},
    legend style={at={(0.5,1.08)}, anchor=north, draw=none, fill=none, font=\scriptsize, text=cgrey,
        /tikz/every even column/.append style={column sep=0.08cm}},
    legend columns=3, legend image post style={xscale=0.6},
]
    \addplot[cgrey, densely dotted, line width=0.8pt, domain=0:11, samples=2, forget plot] {1};
    \addlegendimage{empty legend}\addlegendentry{steps:}
    \addplot[const plot, color={rgb,1:red,0.698;green,0.094;blue,0.169}, line width=1.1pt] coordinates {(0,1.0507) (1,1.0082) (2,0.9925) (3,0.9835) (4,0.9775) (5,0.9732) (6,0.9709) (7,0.9699) (8,0.9736) (9,0.9885) (10,1.1115) (11,1.1115)};
    \addlegendentry{5}
    \addplot[const plot, color={rgb,1:red,0.556;green,0.171;blue,0.295}, line width=1.1pt] coordinates {(0,1.0206) (1,1.0040) (2,0.9958) (3,0.9907) (4,0.9873) (5,0.9848) (6,0.9838) (7,0.9839) (8,0.9875) (9,0.9987) (10,1.0629) (11,1.0629)};
    \addlegendentry{10}
    \addplot[const plot, color={rgb,1:red,0.414;green,0.247;blue,0.422}, line width=1.1pt] coordinates {(0,1.0099) (1,1.0026) (2,0.9982) (3,0.9953) (4,0.9933) (5,0.9919) (6,0.9913) (7,0.9913) (8,0.9937) (9,0.9999) (10,1.0325) (11,1.0325)};
    \addlegendentry{25}
    \addplot[const plot, color={rgb,1:red,0.272;green,0.324;blue,0.548}, line width=1.1pt] coordinates {(0,1.0073) (1,1.0023) (2,0.9990) (3,0.9968) (4,0.9952) (5,0.9940) (6,0.9935) (7,0.9933) (8,0.9950) (9,0.9996) (10,1.0239) (11,1.0239)};
    \addlegendentry{50}
    \addplot[const plot, color={rgb,1:red,0.129;green,0.400;blue,0.675}, line width=1.1pt] coordinates {(0,1.0061) (1,1.0020) (2,0.9993) (3,0.9973) (4,0.9960) (5,0.9949) (6,0.9944) (7,0.9941) (8,0.9955) (9,0.9994) (10,1.0208) (11,1.0208)};
    \addlegendentry{100}
\end{axis}
\end{tikzpicture}}
    \caption{{\bf Number of ODE steps.} Oracle curtains, FDL test set. From left to right: KID (first member); fair CRPS; RMSE of the $10$-member mean and of a single member; rank histograms, \ie the rank of the observed value among the $10$ members over all pixels, as a frequency relative to a uniform histogram. Bands: $\pm$ one day-bootstrap standard error.}
    \label{fig:curtain_vs_steps}
\end{figure*}

\paragraph{Sampling noise.}
The uncertainties reported throughout the paper reflect the sampling of the test days (day bootstrap).
Because our method is stochastic, its scores also depend on the random noise from which each member is generated.
We show that this sampling noise is small compared with the variability across test days.
For the scores measured on the $10$-member ensemble of CloudWeaver (O) on FDL, a jackknife over the members (the ensemble rescored $10$ times, each time without one member) gives a standard error of $0.04\,\mathrm{mg\,m^{-3}}$ on the RMSE of the ensemble mean and $0.003\,\mathrm{mg\,m^{-3}}$ on the fair CRPS, more than ten times below their day-bootstrap standard errors ($0.58$ and $0.05\,\mathrm{mg\,m^{-3}}$).
Scored one at a time, the $10$ members' KID ($\times10^3$) varies with a standard deviation of $0.015$, half its day-bootstrap standard error ($0.03$).
\subsection{Number of ODE steps}
\label{sec:supp:steps}

\Cref{fig:curtain_vs_steps} scores the curtains generated with CloudWeaver (O) against the number of Euler steps of the sampler; KID is computed on the first member, as in the main tables.
Realism improves quickly: KID drops by more than a factor of three from $5$ to $10$ steps (the setting of the paper) and levels off from $25$ steps on.
Each member then carries more fine-scale structure, so its own RMSE grows, as expected of a sharper sample whose small-scale features are not co-located with the observation.
Below a KID of about $1$ ($\times10^3$), further gains in realism are hard to see by eye; we therefore keep $10$ steps. The RMSE of the ensemble mean and the fair CRPS barely move.

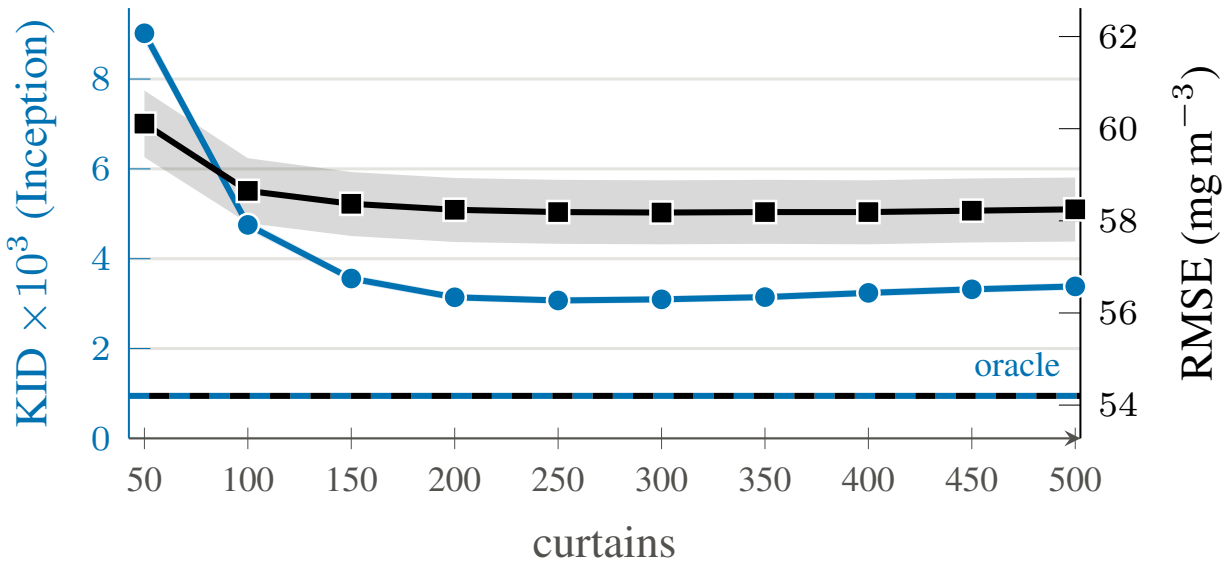
\begin{figure}[t]
    \centering
    \resizebox{\columnwidth}{!}{\begin{tikzpicture}
\begin{axis}[
    width=\columnwidth-1.7cm, height=3.0cm, scale only axis, clip=false,
    xmin=-0.15, xmax=9.05, xtick={0,1,2,3,4,5,6,7,8,9},
    xticklabels={50,100,150,200,250,300,350,400,450,500},
    ymin=0, ymax=9.58,
    tick style={draw=cOurs},
    tick label style={font=\scriptsize, text=cOurs},
    label style={font=\small},
    axis x line=bottom, axis y line*=left,
    axis line style={draw=cOurs},
    every outer x axis line/.append style={draw=cgrey},
    every x tick/.append style={draw=cgrey},
    ymajorgrids, major grid style={draw=cgrid, line width=0.6pt},
    ylabel near ticks, ylabel style={text=cOurs},
    x tick label style={text=cgrey}, xlabel style={text=cgrey},
    xlabel={curtains},
    ylabel={\small KID $\times 10^3$ (Inception)},
]
    \addplot[name path=u, draw=none, forget plot]
        coordinates {(0,9.215) (1,4.862) (2,3.648) (3,3.224) (4,3.15) (5,3.175) (6,3.226) (7,3.322) (8,3.401) (9,3.467)};
    \addplot[name path=l, draw=none, forget plot]
        coordinates {(0,8.823) (1,4.643) (2,3.47) (3,3.057) (4,2.99) (5,3.016) (6,3.064) (7,3.157) (8,3.235) (9,3.298)};
    \addplot[cOurs, fill opacity=0.15, draw=none, forget plot]
        fill between[of=u and l];
    \addplot[cOurs, line width=1.2pt, mark=*, mark size=2.2pt,
        mark options={fill=cOurs, draw=white, line width=0.5pt}]
        coordinates {(0,9.019) (1,4.753) (2,3.559) (3,3.141) (4,3.07) (5,3.095) (6,3.145) (7,3.239) (8,3.318) (9,3.383)};
    \draw[cOurs, line width=1.2pt, dash pattern=on 4pt off 4pt]
        (axis cs:-0.15,0.946) -- (axis cs:9.05,0.946)
        node[above left, font=\scriptsize, text=cOurs] {oracle};
\end{axis}
\begin{axis}[
    width=\columnwidth-1.7cm, height=3.0cm, scale only axis, clip=false,
    xmin=-0.15, xmax=9.05, xtick={0,1,2,3,4,5,6,7,8,9},
    xticklabels={50,100,150,200,250,300,350,400,450,500},
    ymin=53.278, ymax=62.618,  %
    tick style={draw=black},
    tick label style={font=\scriptsize, text=black, /pgf/number format/fixed, /pgf/number format/precision=0},
    axis y line*=right, axis x line=none,
    ylabel near ticks, y label style={font=\small, text=black},
    every outer y axis line/.append style={draw=black},
    every y tick/.append style={draw=black},
    ylabel={\small RMSE (mg\,m$^{-3}$)},
]
    \addplot[name path=u, draw=none, forget plot]
        coordinates {(0,60.83) (1,59.36) (2,59.06) (3,58.93) (4,58.89) (5,58.88) (6,58.89) (7,58.88) (8,58.92) (9,58.94)};
    \addplot[name path=l, draw=none, forget plot]
        coordinates {(0,59.38) (1,57.95) (2,57.67) (3,57.54) (4,57.5) (5,57.49) (6,57.5) (7,57.49) (8,57.53) (9,57.55)};
    \addplot[black, fill opacity=0.15, draw=none, forget plot]
        fill between[of=u and l];
    \addplot[black, line width=1.2pt, mark=square*, mark size=2.2pt,
        mark options={fill=black, draw=white, line width=0.5pt}]
        coordinates {(0,60.11) (1,58.65) (2,58.37) (3,58.24) (4,58.19) (5,58.18) (6,58.19) (7,58.19) (8,58.22) (9,58.25)};
    \draw[black, line width=1.2pt, dash pattern=on 4pt off 4pt, dash phase=4pt]
        (axis cs:-0.15,54.20) -- (axis cs:9.05,54.20);
\end{axis}
\end{tikzpicture}}
     \vspace{-5mm}
\caption{\textbf{Number of sampled curtains.} FDL test set; KID (left axis) and single-member IWC RMSE (right axis); dashed: oracle. Bands: $\pm$ one day-bootstrap standard error.}
    \label{fig:fm3d_vs_curtains}
\end{figure}

The rank histograms (\cref{fig:curtain_vs_steps}, right; $11$ bins, ties broken at random) show the calibration side: a high last bin means the observation often exceeds every member.
Over every pixel of the curtain, the histogram is already close to uniform at $10$ steps, and further calibration can be reached with more ODE steps.

\subsection{Number of curtains}
\label{sec:supp:chords}

We assess the impact of the number of sampled curtains by measuring RMSE and KID along observed tracks after full-volume reconstruction (\cref{fig:fm3d_vs_curtains}).
Unlike \cref{tab:results_main_full}, which scores the mean of $10$ members, this sweep reports the RMSE of a single member, which is higher (\cref{sec:supp:steps}).
Both metrics improve up to $200$ curtains, KID by a factor of almost three and RMSE by about $3\%$, mostly before $100$ curtains. Beyond $200$, RMSE plateaus, and KID stays within one standard error up to $350$ curtains, then slightly increases.
Both metrics stay above the oracle curtains, generated directly along the real tracks (KID $0.9$, RMSE $54.2$$\,\mathrm{mg\,m^{-3}}$), by a margin that more curtains do not reduce; the KID remains far below that of the best baseline (CCIC, $26.1$; \cref{tab:results_main_full}).

\begin{figure}[t]
    \centering
    \resizebox{\linewidth}{!}{\input{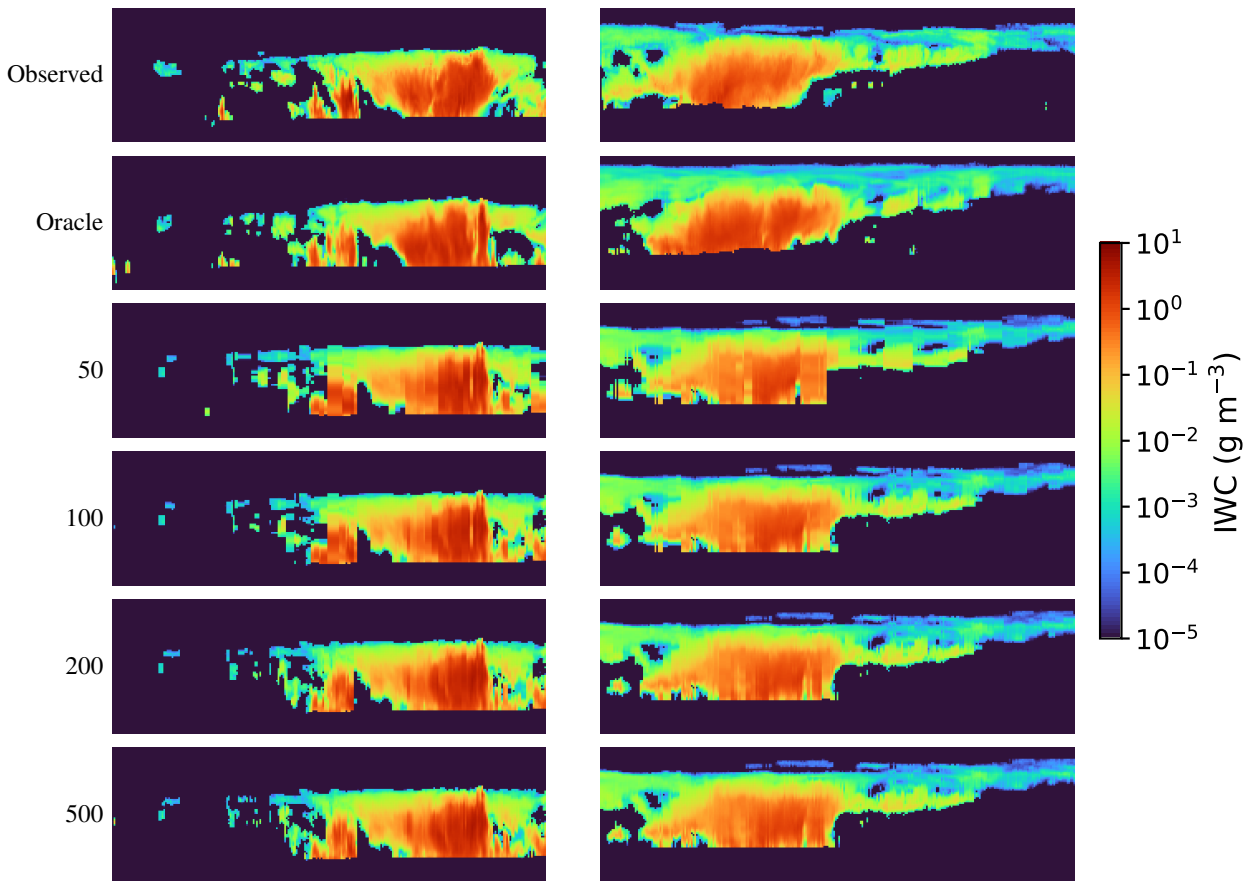}}
    \caption{\textbf{Curtain \vs number of curtains.} Two test curtains (columns). Rows: observed curtain, oracle, and the filled volume read back along the track with 50 to 500 curtains.}
    \label{fig:chords_curtain}
\end{figure}

\begin{figure}[t]
    \centering
    \input{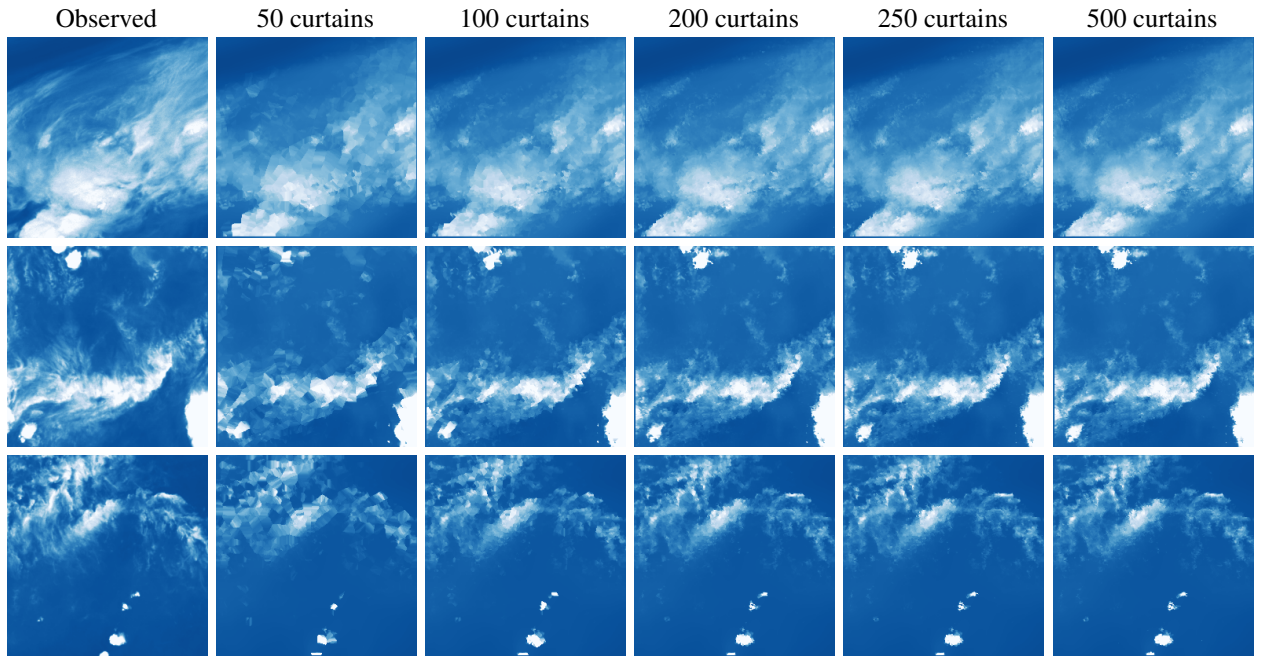}
    \caption{\textbf{Top view \vs number of curtains.} Observed SEVIRI 6.2\,\textmu m brightness temperature (210--250\,K, left) and RTTOV render of the filled volume built from 50 to 500 curtains; three test scenes (rows).}
    \label{fig:chords_top_view}
\end{figure}

Figures~\ref{fig:chords_curtain} and~\ref{fig:chords_top_view} show what the number of curtains does to the reconstructed volume, filled by nearest neighbour (10 Euler steps per curtain), on test scenes whose first is that of Fig.~\ref{fig:curtain_samples} (top views: 2010-11-29, 2019-04-29 and 2013-10-30).
Sliced along the observed track, the read-back curtain gains most of its structure between $50$ and $100$ curtains, sharpens further up to $200$, and changes little beyond, as the KID curve of \cref{fig:fm3d_vs_curtains} indicates.
The same holds for the 6.2\,\textmu m top view, where the missing columns appear as straight-edged Voronoi cells for few curtains and disappear as more are added.

\section{Additional qualitative results}
\label{sec:supp:qualitative}
\paragraph{Curtains.}
\Cref{fig:curtains_o3d} shows six more FDL test scenes from four cloud regimes: two oracle members (generated on the true track), two 3D members (each read back along the track from its own $200$-curtain sweep with nearest-neighbour completion) and the three baselines.

\Cref{fig:curtains_icn_iwc,fig:curtains_icn_nice} show the same comparison on six ICN test scenes, for IWC and $N_{\mathrm{ice}}$, which the model generates jointly: each 3D member is a single sweep read back for both.

\paragraph{Satellite views.}

\Cref{fig:qualitative_appendix} shows the renderings of \cref{fig:qualitative} on three more test scenes: ice clouds appear cyan; liquid clouds (white) are observed but not modeled.

\begin{figure*}[p]
    \centering
    \resizebox{0.86\textwidth}{!}{\input{figures/curtains_oracle_3d}}
    \caption{{\bf Oracle and 3D curtains on more test scenes.} Six FDL test scenes from different cloud regimes. Rows: observed curtain, two members of CloudWeaver (O), two members of CloudWeaver, and the FDL, ICN and CCIC predictions. $\log_{10}$ IWC, altitude 0--19\,km.}
    \label{fig:curtains_o3d}
    \vspace{0.8em}
    \resizebox{!}{0.35\textheight}{\input{figures/qualitative_top_view_appendix}}
    \caption{\textbf{Natural-colour renderings on more test scenes.} Observed SEVIRI natural colour, Mitsuba~3 renderings of the reconstructed ice clouds, and their ice water path, cloud-top height and thickness, as in \cref{fig:qualitative}; three test scenes (rows).}
    \label{fig:qualitative_appendix}
\end{figure*}

\begin{figure*}[p]
    \centering
    \resizebox{\textwidth}{!}{\input{figures/curtains_icn_o3d_iwc}}
    \caption{{\bf Oracle and 3D curtains on ICN test scenes, IWC.} Six ICN test scenes from different cloud regimes. Rows: observed curtain, two members of CloudWeaver (O), two members of CloudWeaver, and the FDL, ICN and CCIC predictions. $\log_{10}$ IWC, altitude 1.7--17\,km.}
    \label{fig:curtains_icn_iwc}
    \vspace{0.8em}
    \resizebox{\textwidth}{!}{\input{figures/curtains_icn_o3d_nice}}
    \caption{{\bf Oracle and 3D curtains on ICN test scenes, $N_{\mathrm{ice}}$.} The scenes, members and baselines of \cref{fig:curtains_icn_iwc}, for the ice-crystal number concentration. $\log_{10}$ $N_{\mathrm{ice}}$, altitude 1.7--17\,km.}
    \label{fig:curtains_icn_nice}
\end{figure*}

\end{document}